\documentclass[a4paper,fleqn]{cas-dc}

\usepackage[numbers]{natbib}

\usepackage{xcolor}
\usepackage[normalem]{ulem}

\def\tsc#1{\csdef{#1}{\textsc{\lowercase{#1}}\xspace}}
\tsc{WGM}
\tsc{QE}
\tsc{EP}
\tsc{PMS}
\tsc{BEC}
\tsc{DE}

\begin{document}
\let\WriteBookmarks\relax
\def\floatpagepagefraction{1}
\def\textpagefraction{.001}
\shorttitle{An Uncertainty-Aware Decision Framework for Academic Risk Prediction Using Conformal Prediction}
\shortauthors{A. Muresan, M. Cardei and I. Cardei}

\title [mode = title]{An Uncertainty-Aware Decision Framework for Academic Risk Prediction Using Conformal Prediction}                      



\author[]{Anca Muresan}[type=editor,
                        auid=000,bioid=1,
                        orcid=0009-0006-9085-895X
                        ]
\ead{amuresan2023@fau.edu}

\credit{Conceptualization of this study, Methodology, Data curation, Software}

\affiliation[]{organization={Department of Electrical Engineering and Computer Science,                   Florida Atlantic University},
                addressline={777 Glades Road}, 
                city={Boca Raton},
                postcode={33431}, 
                state={Florida},
                country={USA}}


\author[]{Mihaela Cardei}[%
   orcid=0000-0003-2359-6196
   ]
\cormark[1]

\ead{mcardei@fau.edu}

\credit{Conceptualization of the study, Methodology, Writing - Original draft preparation}


\author[]{Ionut Cardei}[
orcid=0009-0000-1050-768X
]
\ead{icardei@fau.edu}

\credit{Conceptualization of the study, Methodology}


\cortext[cor1]{Corresponding author}


\begin{abstract}
Early identification of students at risk is an important yet inherently uncertain decision-making support task. Standard machine learning (ML) models often produce overconfident predictions, which can lead to misallocated resources or missed opportunities for timely intervention. This paper presents an uncertainty-aware decision framework for academic risk prediction that integrates ML models, probability calibration, and Conformal Prediction (CP) to provide statistically reliable predictions with formal coverage guarantees. The framework is evaluated on the Open University Learning Analytics (OULA) dataset, formulating student performance as a temporal four-class classification problem (Inadequate, Deficient, Satisfactory, and Excellent) beginning at only 8\% of the semester duration. To improve the reliability of predictive probabilities, we investigate two post-hoc calibration techniques, Temperature Scaling and Dirichlet Calibration, prior to constructing conformal prediction sets. Experimental results demonstrate progressively improved predictive performance throughout the semester. At the earliest checkpoint of day 20 (8\% completion), the proposed framework achieves an F1-score of 0.573 for the Inadequate class, increasing to 0.910 by day 140 (54\% completion), while the Deficient class improves from 0.372 to 0.749. At a significance level of $\alpha = 0.1$, the framework maintains class-conditional coverage of at least 88\% across all performance categories from the very first checkpoint. As additional evidence becomes available, prediction sets transition from larger uncertainty sets to high-confidence singleton predictions, enabling calibrated, uncertainty-aware decision support and providing a principled foundation for human-in-the-loop academic interventions.



\end{abstract}




\maketitle

\section{Introduction}

Reliable decision making under uncertainty is a fundamental challenge in the deployment of artificial intelligence (AI) systems, particularly in applications where incorrect predictions may lead to delayed support, inefficient allocation of resources, or missed opportunities for intervention. 
Academic risk prediction represents one such high-impact application, where reliable early identification of students at risk can support timely interventions while reducing uncertainty in instructional decision making
 \cite{Alyahyan2020}. Early-semester prediction is especially challenging because only limited student information is available, increasing predictive uncertainty precisely during the period when intervention may be most beneficial.

Traditional machine learning (ML) classifiers typically produce a single predicted label together with confidence scores that may be poorly calibrated or overconfident, particularly when predictions are based on sparse or incomplete evidence \cite{lakshminarayanan2017simple,guo2017calibration}. In high-impact decision-making settings, overconfident predictions may create a false sense of certainty and lead decision makers to overlook students whose outcomes lie near a deterministic decision boundary. This limitation is particularly important in academic risk prediction, where a false negative, namely failing to identify a student who will ultimately perform poorly, may delay or prevent needed support.

Conformal Prediction (CP) provides a principled approach for uncertainty-aware classification by generating prediction sets with formal finite-sample coverage guarantees. Rather than returning only a single class label, CP produces a set of plausible outcomes whose size reflects the level of predictive ambiguity. Singleton sets indicate relatively high confidence, whereas multi-label sets indicate that the available evidence does not support a sufficiently precise conclusion. This additional information can improve the reliability and transparency of ML-based decision support by helping distinguish cases that may be handled automatically from those that require expert review.

In this work, student performance prediction is formulated as a temporal four-class classification problem consisting of two at-risk categories, one monitoring category, and one high-achieving category. The four outcome classes are Inadequate, Deficient, Satisfactory, and Excellent. Predictions begin after only 8\% of the semester duration and are progressively refined as additional evidence becomes available throughout the semester. The proposed framework integrates machine learning models with probability calibration and both classical and class-conditional CP. Post-hoc calibration methods, including Temperature Scaling and Dirichlet Calibration, are applied to improve the reliability of predicted class probabilities before constructing CP sets.

Beyond providing statistical coverage guarantees, the proposed framework supports uncertainty-aware human-in-the-loop decision making by translating CP outputs into tiered intervention strategies. High-confidence singleton sets associated with at-risk categories can serve as triggers for immediate support actions, whereas multi-label prediction sets indicate greater predictive ambiguity and can be routed for manual review by human decision makers, such as instructors or academic advisors. This design allows automated decision support when the model provides sufficiently precise evidence while preserving human oversight for uncertain or high-impact cases. It also enables experts to consider qualitative factors, including student well-being or external circumstances, that may not be represented in numerical learning analytics data. Consequently, the framework is designed not only to predict academic outcomes, but also to support the allocation of human attention toward the most ambiguous and consequential cases.

The key contributions of this study are summarized as follows:

\begin{enumerate}
    \item An uncertainty-aware framework for early multiclass academic risk prediction that integrates ML models, including Random Forest, Logistic Regression, and eXtreme Gradient Boosting, with graph neural network models, specifically the Heterogeneous Attention Network and Heterogeneous Graph Transformer.

    \item Integration of classical and class-conditional CP with the evaluated predictive models to generate statistically valid prediction sets with overall and per-class coverage guarantees at a user-defined confidence level.

    \item Evaluation of post-hoc probability calibration techniques, including Temperature Scaling and Dirichlet Calibration, to correct overconfidence or underconfidence in predicted class probabilities before CP is applied.

    \item A human-in-the-loop decision mechanism that uses the size and composition of CP sets to distinguish high-confidence cases suitable for automated support from ambiguous cases requiring expert review.
\end{enumerate}

The remainder of the paper is organized as follows. Section \ref{sec2} reviews related work. Section \ref{sec3} describes the dataset used in the study. Section \ref{sec4} presents the methodology, including the predictive models, Conformal Prediction, Temperature Scaling, Dirichlet Calibration, and the proposed uncertainty-aware decision framework. Section \ref{sec5} presents the experimental evaluation and discusses predictive performance, calibration quality, and conformal prediction results. Finally, Section \ref{sec6} concludes the study.





\section{Related Work}\label{sec2}

The deployment of machine learning (ML) models in decision-support applications requires not only accurate predictions but also reliable estimates of predictive uncertainty, particularly when model outputs directly influence human decisions. In such settings, decision makers must understand not only \emph{what} the model predicts, but also \emph{how confident} the model is in its prediction. Academic risk prediction represents one such application, where early identification of students at risk enables timely interventions while decisions must be made from limited and often incomplete evidence available during the early stages of a course. 
The research in educational data mining, learning analytics, and knowledge discovery has increasingly focused on developing machine learning models for early student performance prediction. A recent systematic review \cite{SLR} identifies Support Vector Machines and Random Forest as being frequently adopted for predicting student outcomes using learning management systems and institutional data. Although these models often achieve high predictive accuracy, the review also highlights several persistent challenges, including limited model interpretability, insufficient characterization of predictive uncertainty, and reduced confidence in model outputs. These observations motivate the development of uncertainty-aware decision frameworks that complement predictive accuracy with reliable measures of confidence.

Academic risk prediction has been extensively investigated using machine learning, deep learning, and graph-based learning techniques. Rich educational data, including demographic characteristics, assessment scores, course activities, and Virtual Learning Environment (VLE) interactions, have enabled increasingly accurate predictive models for identifying students at risk of academic failure. Among the publicly available educational datasets, the Open University Learning Analytics (OULA) dataset \cite{KuzilekHlostaZdrahal2017} has become one of the most widely adopted benchmarks for evaluating student performance prediction methods.

Traditional machine learning approaches, including Support Vector Machines, Random Forests, Logistic Regression, and eXtreme Gradient Boosting, have demonstrated competitive performance for both binary and multiclass prediction tasks on the OULA dataset. More recently, deep learning architectures have been proposed to capture increasingly complex temporal and behavioral patterns. For example, KANFormer \cite{Alnasyan2025} combines multi-head self-attention with Kolmogorov--Arnold Networks to improve both binary and multiclass student performance prediction, while MultiFAR \cite{Fazil2025MultiFAR} leverages temporal VLE interaction patterns throughout the semester to identify both high-performing and at-risk students. These studies demonstrate the continued evolution of deep learning techniques toward richer representations of student learning behavior.

Because timely intervention depends on identifying vulnerable students as early as possible, considerable research has focused on early-semester prediction. For instance, the work in \cite{rw3} evaluates a one-dimensional Convolutional Neural Network at multiple checkpoints throughout the semester, demonstrating that meaningful predictions can be obtained even during the earliest stages of a course. Other studies have shown that carefully designed feature engineering and feature selection techniques substantially improve predictive performance by identifying the most informative academic indicators \cite{SyedMustapha2023}.

Recent work has further advanced early prediction through temporal modeling and 
heterogeneous graph neural network models. By modeling relationships among students, courses, assessments, and historical academic information, graph-based approaches have outperformed traditional machine learning techniques for early prediction tasks \cite{ICoAILO, EDM}. These studies demonstrate that temporal representations and heterogeneous graph structures effectively capture the evolving learning process throughout the semester, leading to progressively improved predictive performance.

Despite the substantial progress achieved in predictive performance, most existing academic risk prediction systems remain fundamentally deterministic, producing a single predicted class together with an associated probability estimate. While these predictions are often sufficient for benchmarking classification performance, they provide limited information regarding the reliability of the model's decision, particularly during the early stages of a course when only sparse evidence is available. 
In educational settings, where interventions such as academic advising, tutoring, and retention programs require the allocation of limited institutional resources, predictive accuracy alone may be insufficient to support reliable decision making.

These limitations have motivated increasing interest in uncertainty-aware AI \cite{Gawlikowski2023}, where the objective extends beyond maximizing predictive accuracy to quantifying the reliability of model predictions. Rather than relying exclusively on point estimates, uncertainty-aware methods provide additional information regarding the confidence associated with each prediction, enabling decision makers to distinguish highly reliable predictions from cases requiring additional evidence or expert judgment.

Bayesian approaches represent one of the most extensively studied paradigms for uncertainty estimation by modeling predictions as probability distributions rather than deterministic outputs. Bayesian inference estimates posterior distributions over model parameters, allowing predictive uncertainty to be quantified through probabilistic reasoning \cite{gelman2003bayesian}. Within educational applications, Bayesian techniques have demonstrated the benefits of incorporating uncertainty into student performance prediction. Bayesian Additive Regression Trees (BART), for example, have been employed to predict student retention while providing uncertainty estimates associated with individual predictions \cite{BART}. Similarly, Bayesian inference has been applied to STEM education by combining traditional academic predictors with Learning Management System interactions to improve both predictive performance and interpretability \cite{BayesianSTEM}. These studies demonstrate that uncertainty estimation provides valuable information beyond point predictions. However, Bayesian methods generally rely on probabilistic modeling assumptions and posterior inference, motivating continued research into alternative uncertainty quantification techniques that provide reliable statistical guarantees while requiring fewer distributional assumptions.

An alternative uncertainty quantification method is Conformal Prediction (CP) \cite{Angelopoulos2023}, which provides statistically valid, distribution-free prediction sets under the assumption of exchangeability \cite{vovk2005algorithmic}. Unlike deterministic classifiers that return only a single predicted label, CP produces a set of plausible class labels whose size reflects the uncertainty associated with each prediction. This enables finite-sample coverage guarantees without requiring explicit probabilistic models, making CP applicable to a broad range of underlying predictive models.

Recent studies have demonstrated the applicability of CP across a variety of classification and regression problems. For example, \cite{Carlevaro2024Conformal} established connections between scalable classifiers, including Support Vector Machines, Logistic Regression, and Support Vector Data Description, by introducing conformal safety regions that bound the probability of misclassification. Within educational applications, CP has been employed to estimate student grades by augmenting point predictions with individualized prediction intervals using Inductive Confidence Machines and normalized nonconformity scores \cite{CP_studentgrades}. Similarly, Inductive and Cross-Conformal Prediction have been applied to course grade prediction, demonstrating that reliable uncertainty estimates can be obtained even for relatively small educational datasets \cite{valid_prediction}. Nevertheless, the application of CP to early multiclass academic risk prediction remains relatively limited, particularly for decision-support settings where uncertainty is greatest during the early stages of the semester. Furthermore, prior studies have generally focused on uncertainty quantification itself, rather than integrating CP into a broader uncertainty-aware decision framework capable of supporting human-in-the-loop interventions.

Reliable uncertainty estimation also depends on the quality of the predicted class probabilities. Modern machine learning and deep learning classifiers frequently produce overconfident probability estimates despite achieving high classification accuracy \cite{guo2017calibration,lakshminarayanan2017simple}. Consequently, probability calibration has become an essential component of reliable AI systems by aligning predicted probabilities with observed empirical outcomes. Unlike methods that require retraining the predictive model, post-hoc calibration techniques adjust model outputs after training while preserving the underlying classifier.

Among the most widely adopted post-hoc calibration approaches, Temperature Scaling applies a single temperature parameter to the softmax outputs of a trained classifier, providing a computationally efficient mechanism for improving probability calibration \cite{Gao2017}. Dirichlet Calibration extends this idea by learning a Dirichlet-based transformation of the predicted probability vector, enabling improved calibration for multiclass classification problems while maintaining computational efficiency \cite{dirichlet}. Well-calibrated probabilities provide a stronger foundation for uncertainty estimation, improve the reliability of confidence measures, and complement CP by producing prediction sets that more faithfully reflect the underlying predictive uncertainty.

The primary emphasis of existing studies remains the improvement of predictive accuracy, while comparatively less attention has been devoted to developing uncertainty-aware decision frameworks that explicitly quantify prediction reliability for instructional decision support. In particular, the integration of post-hoc probability calibration and CP within a unified uncertainty-aware decision framework for early multiclass academic risk prediction has received comparatively limited attention.

To address these limitations, this study proposes an uncertainty-aware decision framework that integrates machine learning with post-hoc probability calibration and both classical and class-conditional CP. Rather than relying exclusively on deterministic class predictions, the proposed framework generates statistically valid prediction sets that quantify predictive uncertainty while maintaining formal coverage guarantees. Furthermore, the framework translates predictive uncertainty into actionable decision support by distinguishing high-confidence predictions suitable for automated intervention from uncertain cases requiring human review. Accordingly, this work shifts the emphasis from deterministic academic risk prediction toward uncertainty-aware decision support by integrating probability calibration and CP within a unified human-in-the-loop framework.

\begin{table*}[h]
\centering
\caption{\textbf{Dataset Features}}
\label{tab:features}
\setlength{\tabcolsep}{3pt}
\begin{tabular}{|p{90pt}|p{210pt}|p{70pt}|}
\hline
Feature & Description & Feature Type \\
\hline
Student ID & Unique identifier of student & Numerical \\
Gender & Student gender & Categorical \\
IMD & Index of Multiple Deprivation & Categorical \\
Age Band & Student age band & Categorical \\
Disability & Student disability status & Categorical \\
Education Level & Student's highest education level & Categorical \\
Region & Student residence during course & Categorical \\
Previous Attempts & Number of attempts for the module & Numerical \\
Studied Credits & Total number of credits studied & Numerical \\
Code Module & Name of the course & Categorical \\
Code Presentation & Code of semester and year of enrollment & Categorical \\
Course Category & STEM or Social Science category & Categorical \\
Partial Grade* & Weighted average assessment grade & Numerical \\
Final Grade* & Final grade in the course – Target & Numerical \\

 * engineered feature &  & \\
\hline
\multicolumn{3}{|p{230pt}|}{Total: 12 Original Features + 2 Engineered Features} \\
\hline
\end{tabular}
\end{table*}

\section{The OULA Dataset} 
\label{sec3}

The Open University Learning Analytics (OULA) dataset  originates from Open University \cite{KuzilekHlostaZdrahal2017}.  
The dataset contains information from seven modules delivered across multiple module presentations, with records for 32,593 students.

The original OULA dataset comprises several interrelated files containing
different aspects of student and course information.
In this study, we use the following files:
\begin{enumerate}
     \item \textbf{Student information file:} provides details of the student cohort, 
     including enrollment (code module which is the name of the course and code presentation which is the semester and year of enrollment), demographics, disability status, historical data from previous courses, and final result (Distinction, Pass, Fail, or Withdrawn).
    \item \textbf{Assessments file:} outlines the evaluative framework for each course, specifying the term of delivery (semester and year) and the categorization of assessment tasks. These tasks include assessments administered throughout the semester, such as tutor-marked assessments, computer-marked assessments, and the final exam. In addition, it details the proportional weight assigned to each assessment within the grading schema.
    \item \textbf{Student assessment file:}
    links the anonymized student identifiers with the assessments and reports the grades awarded for each submitted assessment of the student.
\end{enumerate}

Table~\ref{tab:features} summarizes the features of the dataset, including both the original and engineered features. Due to the anonymized nature of the dataset, each student is identified by a unique ID. Additional student-level features include gender, age, and disability status. The region denotes the student’s place of residence at the time of course enrollment and the IMD (Index of Multiple Deprivation) represents the level of residential deprivation in the corresponding region. Finally, education level indicates the highest educational qualification that the student has achieved prior to the semester of enrollment.

Course features are characterized by code module, representing the course name, and code presentation, indicating the year and semester in which the course was offered (e.g., 2013B denotes a course conducted in Spring 2013). The previous attempts feature captures the number of prior attempts a student has made for the given code module, while studied credits corresponds to the cumulative number of credits completed by the student at the time of enrollment in the current course. Courses offered in the dataset are grouped in two disciplinary categories: STEM and Social Sciences.

\begin{table}[t]
\centering
\caption{\textbf{Partial-Grade Checkpoints Across Semester Progression}}
\label{tab:course_completion}
\setlength{\tabcolsep}{3pt}
\begin{tabular}{|p{45pt}|p{60pt}|p{80pt}|}
\hline
Checkpoint & Days Since \par Semester Start & Percentage of \par Course Duration (\%) \\
\hline
$C_1$  & 20  & 8   \\
$C_2$  & 40  & 15  \\
$C_3$  & 60  & 23  \\
$C_4$  & 80  & 31 \\
$C_5$  & 100 & 38  \\
$C_6$  & 120 & 46  \\
$C_7$  & 140 & 54  \\
$C_8$  & 160 & 62  \\
$C_9$  & 180 & 69 \\
$C_{10}$ & 200 & 77  \\
$C_{11}$ & 220 & 85  \\
$C_{12}$ & 240 & 92  \\
$C_{13}$ & 260 & 100 \\
\hline
\multicolumn{3}{p{190pt}}{} \\
\end{tabular}
\end{table}

The OULA data was cleaned by removing incomplete records and encoding categorical demographic features (e.g., IMD band, education level).
In the original dataset, the final result has four possible outcomes for student performance in each course: Distinction, Pass, Fail, and Withdrawn. 
The OULA dataset does not explicitly specify a grading scheme for each module presentation with the relative contribution of the final examination and assessments to the four possible outcomes. However, it does specify the use of a threshold of 40 as follows: a score of at least 40 corresponds to either Pass (successful course completion) or Distinction (successful completion with outstanding performance), whereas a score below 40 is classified as an unsuccessful outcome resulting in either Fail or Withdrawn.

We reconstruct the grading scheme for each module presentation using Linear Regression  \cite{LR} and the predefined score threshold of 40 for passing a class (i.e. Distinction and Pass). This preprocessing step reconstructs the grading scheme by estimating the relative contribution of the final examination and coursework to the Final Grade. The recovered coefficients are then fixed for each module presentation and used to compute the Final Grade for all subsequent experiments.
The Final Grade $g$ is an engineered feature computed using the following equation:
\[
g = \gamma \cdot u + \beta \cdot v
\label{eq:final_grade}
\]

The Final Grade $g$ ranges from $0$ to $100$ and is computed as a weighted combination of the coursework assessment grade $u$ and the final examination grade $v$. The coefficients $\gamma$ and $\beta$, estimated using linear regression, represent the relative contributions of the coursework assessments and final examination to the final grade. The estimated grading coefficients vary slightly across module presentations, since the grading scheme may be different. For module presentations that include a final examination, $\gamma$ ranges from $0.01$ to $0.30$, while $\beta$ ranges from $0.70$ to $0.99$. Module presentations without a final examination have $\gamma = 1$ and $\beta = 0$.

The second engineered feature, Partial Grade, represents a student’s weighted average based solely on the assessments completed up to a specific time in the semester, excluding the final exam. This feature provides a temporal snapshot of student performance as the course progresses.
Partial grades are calculated at thirteen predefined checkpoints (e.g., day 20, day 40, etc.), using only the assessments available from the start of the semester up to that particular checkpoint. 
For model training and prediction, the dataset at checkpoint $C_i$, $i > 1$, includes partial grade features from all preceding intervals $C_1, \dots, C_i$. For instance, the dataset for checkpoint $C_3$ integrates performance data from $C_1, C_2$, and $C_3$.

The early checkpoints ($C_1$ through $C_4$), which represent approximately the first 30\% of the course, capture the initial performance trends critical for early intervention. Subsequent checkpoints integrate a larger volume of assessment data, providing increasingly robust indicators of student performance as the semester progresses.
These checkpoints are summarized in Table~\ref{tab:course_completion}, facilitating a temporal analysis of student performance throughout the semester.

\begin{table}[t]
\centering
\caption{\textbf{Performance Class Definitions}}
\label{tab:label_definitions}
\setlength{\tabcolsep}{3pt}
\begin{tabular}{|p{55pt}|p{80pt}|p{80pt}|}
\hline
Class Label &
Final Grade Interval &
Academic Meaning \\
\hline
3 & (80-100] & Excellent \\
2 & (55-80] & Satisfactory \\
1 & (10-55] & Deficient \\
0 & [0-10] & Inadequate \\
\hline
\multicolumn{3}{p{230pt}}{} \\
\end{tabular}
\end{table}

In our multi-class classification setting, the Final Grade is used as the target variable. Based on its values, we define four performance classes, as summarized in Table~\ref{tab:label_definitions}, corresponding to four levels of academic performance: 

\begin{enumerate}
    \item Excellent - Meets or exceeds expectations. There is no academic risk. 
    \item Satisfactory - Meeting expectations. Monitor progress.
    \item Deficient - Student exhibits low or marginally satisfactory performance. Targeted, short-term intervention may be considered.  
    \item Inadequate - Student exhibits critically low academic performance. Mandatory, sustained intervention, or advising may be necessary.
\end{enumerate}


\begin{figure}
    \centering
    \includegraphics[width=0.4\textwidth]{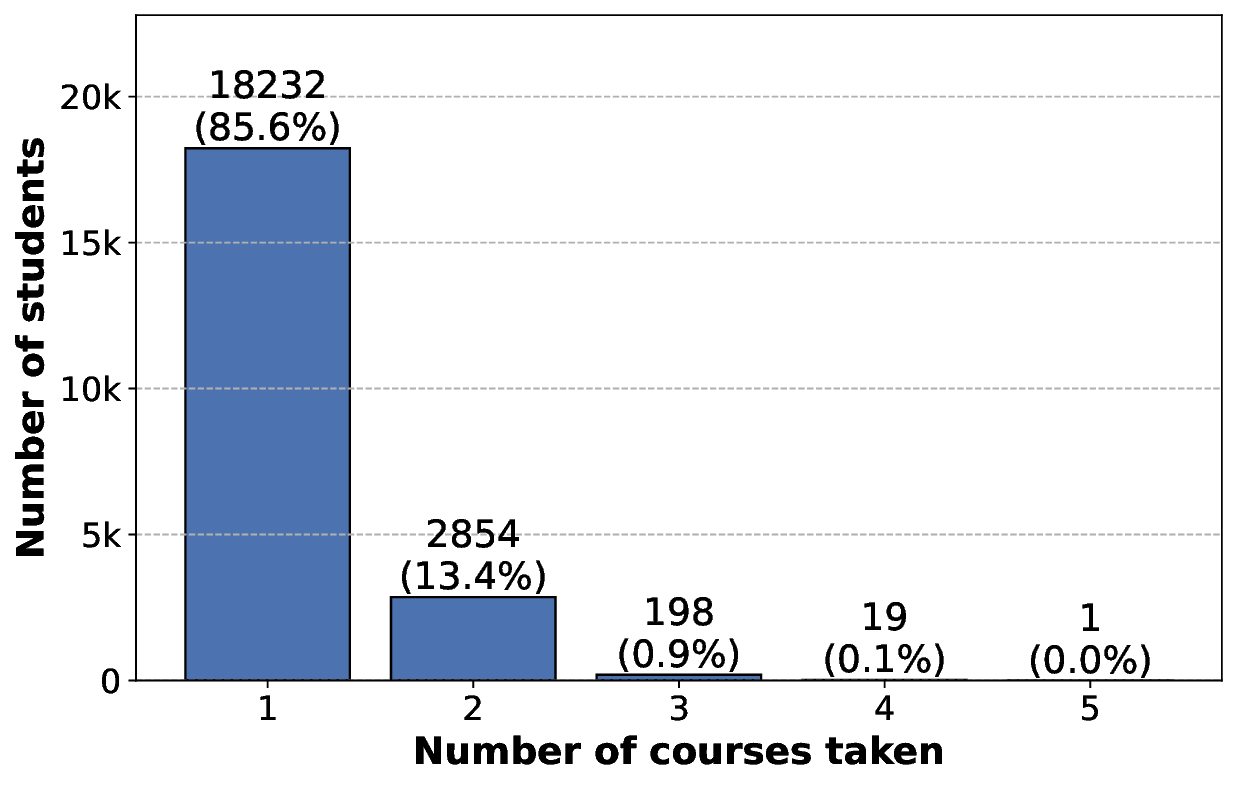}
    \caption{Distribution of the number of courses taken per student.}
    \label{fig:course-distribution}
\end{figure}

The proposed class boundaries are designed to support uncertainty-aware
instructional decision making rather than to reproduce the institutional
pass/fail policy. Although the OULA dataset defines a passing grade of
40, students performing only slightly above this threshold remain
academically vulnerable and may benefit from timely intervention before
their performance deteriorates. Consequently, the Deficient category
includes students with low or marginally satisfactory performance,
whereas the Inadequate category identifies students exhibiting
substantially lower achievement requiring more intensive support. In this
way, the proposed four-class formulation enables graduated intervention
strategies instead of a binary pass/fail decision.
It should be noted that the number of performance categories and their corresponding grade
boundaries are configurable framework parameters that may be adapted to the
grading policies and intervention strategies of individual educational
institutions.

An important observation is that the dataset includes students who have enrolled in more than one course. Figure~\ref{fig:course-distribution} shows the distribution of how many courses students take, including the number and percentage of students in each group. Approximately 14.4\% of students appear in multiple course records, indicating that the dataset entries are not fully independent at the student level. For students who enrolled in multiple courses, the preprocessed dataset contains a separate entry for each course taken across the available semesters.
To prevent data leakage and ensure that the proposed framework generalizes to previously unseen learners, we implemented a student-level data partitioning strategy. Specifically, all records belonging to a given student were assigned exclusively to a single data partition. Consequently, no student appears simultaneously in the model training, probability calibration, conformal calibration, or test sets.

During the preprocessing phase of the OULA dataset, the original source files are consolidated into a unified dataset.
As part of this procedure, we exclude records that lack grade information and remove students who officially withdrew from the course within the allowed withdrawal period (before the start of the semester or in the first week of the semester).
The resulting processed dataset contains 24,615 student-course entries, each represented as a pair \((x_i, y_i)\), where \(x_i \in \mathbb{R}^d\) is the feature vector representing the student features described in Table \ref{tab:features}, and \(y_i \in \{0,1,2,3\}\) is the target value denoting the student's corresponding performance in the course (see Table ~\ref{tab:label_definitions} for the label definitions).

\section{Methodology}\label{sec4}

This section presents the proposed uncertainty-aware decision framework for academic risk prediction. We begin by motivating the need for reliable decision support under predictive uncertainty in educational settings (Section \ref{subsection:motivation}). Section \ref{subsection:GNN} describes the predictive models, including the construction of the heterogeneous graph and semantic metapaths used by the graph neural network architectures. Section \ref{subsection:CP} introduces the mathematical foundation of Conformal Prediction (CP), including both classical and class-conditional variants used to generate statistically valid prediction sets. Section \ref{subsection:temp/dirichlet} presents the post-hoc probability calibration techniques, namely Temperature Scaling and Dirichlet Calibration, employed to improve the reliability of the predicted probabilities prior to conformal prediction. Finally, Section \ref{subsection:framework} integrates these components into the proposed uncertainty-aware decision framework.

\subsection{Motivation}
\label{subsection:motivation}

Early identification of students at risk enables higher education institutions to provide timely instructional support, improve student success, and allocate limited academic resources more effectively. Although modern machine learning and deep learning models often achieve strong predictive performance, their predictions are inherently uncertain. Relying exclusively on deterministic predictions may therefore lead to unnecessary interventions for some students while delaying support for others who are genuinely at risk.

Reliable AI systems require not only accurate predictions but also reliable estimates of predictive uncertainty. In the context of academic risk prediction, uncertainty information enables instructors and academic advisors to distinguish between predictions supported by strong evidence and those requiring additional review before intervention decisions are made. Accordingly, the objective of the proposed framework is not only to predict student performance, but also to provide uncertainty-aware decision support through statistically reliable confidence estimates.

Conformal Prediction (CP) addresses this objective by augmenting conventional classifiers with prediction sets that satisfy user-defined coverage guarantees. Rather than returning only a single predicted class, CP produces a set of plausible outcome classes whose size reflects the uncertainty associated with each prediction. High-confidence singleton prediction sets indicate that the available evidence strongly supports a single outcome, whereas larger prediction sets indicate greater predictive ambiguity. Furthermore, the use of class-conditional CP improves coverage reliability for individual performance categories, making the framework particularly suitable for multiclass problems with heterogeneous or imbalanced class distributions.

The quality of conformal prediction sets depends on the reliability of the underlying class probabilities. Modern classifiers are frequently overconfident despite achieving high predictive accuracy, motivating the use of post-hoc probability calibration prior to conformal prediction. Therefore, we investigate two complementary calibration techniques: Temperature Scaling \cite{Gao2017}, which learns a single temperature parameter to recalibrate the model logits, and Dirichlet Calibration \cite{dirichlet}, which learns a multiclass transformation of the predicted probability vector. Better calibrated probabilities generally produce more informative conformal prediction sets while preserving the desired statistical coverage guarantees.

Collectively, machine learning, probability calibration, and conformal prediction form the basis of the proposed uncertainty-aware decision framework. The predictive models generate class probabilities, post-hoc calibration improves their reliability, and CP transforms these probabilities into statistically valid prediction sets that quantify predictive uncertainty. These uncertainty estimates subsequently support the decision mechanism described in Section \ref{subsection:framework}, enabling high-confidence predictions to be distinguished from cases that warrant human review before educational interventions are initiated.

\subsection{Heterogeneous Graph Construction and Metapath Definition}
\label{subsection:GNN}

The proposed uncertainty-aware framework is model agnostic and may be integrated with different predictive models. In this study, traditional machine learning models -- Random Forest (RF) \cite{RF}, Logistic Regression (LR) \cite{LR}, and eXtreme Gradient Boosting (XGB) \cite{XGBoost} -- are complemented by Heterogeneous Graph Neural Network (HGNN) models to capture the relational and temporal structure of student academic records. The HGNN models constitute the graph-based predictive component of the framework, whose probabilistic outputs are subsequently refined through probability calibration and CP.

Based on the multi-node architectural framework established in our previous work \cite{ ICoAILO, EDM}, the HGNN models, including the Heterogeneous Graph Attention Network (HAN) \cite{HAN} and the Heterogeneous Graph Transformer (HGT) \cite{HGT}, were constructed using three primary node types: student ($s$), course ($c$), and registration ($r$).
Student nodes were initialized with demographic features, while course nodes captured the categorization (STEM/non-STEM).  
The registration nodes ($r$) serve as central entities, encoding academic performance metrics, specifically partial grades accumulated up to a given semester cutoff day (e.g., day 20, day 40), along with the number of previous course attempts.

These nodes were interconnected via logical bidirectional edges inferred from the OULA dataset, specifically linking registrations to students ($r \leftrightarrow s$) and connecting registrations to their respective courses ($r \leftrightarrow c$). To capture semantic and structural relationships, two primary metapaths were defined: a student-based metapath ($r \rightarrow s \rightarrow r$) and a course-based metapath ($r \rightarrow c \rightarrow r$). These metapaths enable the model to aggregate information by indirectly connecting present registration nodes through shared student identities or shared course modules, ensuring that the predicted class label is informed by both student-level and course-level contextual information.

\subsection{Conformal Prediction}\label{subsection:CP}

To establish the theoretical foundation of the proposed uncertainty-aware decision framework, this section introduces the principles of Conformal Prediction (CP) \cite{Angelopoulos2023} and its class-conditional variant \cite{angelCP_classconditional}. These methods transform probabilistic model outputs into statistically valid prediction sets that quantify predictive uncertainty while providing formal coverage guarantees.

CP provides a statistically rigorous framework for quantifying the uncertainty of ML predictions \cite{Angelopoulos2023}. Rather than returning a single predicted class, CP produces a prediction set of all labels that are plausible for a given instance with a user defined significance level (or error rate), $\alpha\in[0,1]$. This error rate determines the acceptable significance level for the true label to be contained within the prediction set with probability $1-\alpha$.
The theoretical coverage guarantees of CP rely on the foundational assumption of exchangeability between calibration and test instances. Under this condition, the CP method provides exact marginal coverage guarantees for any finite sample size without requiring parametric distribution assumptions.

The size of these sets varies depending on how confident the model is in its predictions. 
The average prediction set size serves as an intuitive measure of predictive uncertainty: smaller sets indicate higher confidence, whereas larger sets reflect greater uncertainty in the model's prediction. In CP, coverage denotes the proportion of evaluation instances for which the true label is contained within the model’s prediction set. 

In our multi-class classification setting, the ML model converts the
feature vector $x_i$ to a logits vector
$\mathbf{z}_i=(z_{i,0},z_{i,1},z_{i,2},z_{i,3})$.
The softmax function maps these logits to the probability vector
$\mathbf{p}_i=(p_{i,0},p_{i,1},p_{i,2},p_{i,3})$, where $p_{i,j}$
denotes the predicted probability that sample $x_i$ belongs to class
$j$, for $j\in\{0,1,2,3\}$. This process is represented by:
\[
\hat f(x_i) = \mathbf{p}_i = (p_{i,0},p_{i,1},p_{i,2},p_{i,3}).
\]
Note that $\hat f(x_i)_j=p_{i,j}$, and $\hat f(x_i)_{y_i}=p_{i,y_i}$ denotes the probability assigned to the true class.

\paragraph{CP Calibration Step:} 
Following model training, a separate calibration dataset $D_{\mathrm{cal}}$, not used during model training,
is employed to construct the conformal prediction sets. Using the predictive function $\hat f$, each calibration
sample is converted into a conformity score 
$s_i = 1-\hat f(x_i)_{y_i}$, yielding the scores
$s_0,s_1,\ldots,s_{n_{\mathrm{cal}}}$,
where $n_{\mathrm{cal}}+1$ denotes the number of calibration samples in $D_{\text{cal}}$. 

The quantile of $s_{0}, s_{1}\ldots, s_{n_{\text{cal}}}$ is defined as:
\[\hat{q}=\text{quantile}_\frac{\lceil (n_{\text{cal}}+2)(1-\alpha)\rceil}{n_{\text{cal}}+1}\{s_{0},s_{1},\ldots, s_{n_{\text{cal}}}\}\]
The resulting quantile \(\hat q\) defines the threshold used to construct the conformal prediction set. 

The coverage per class represents the empirical fraction of samples belonging to a given class whose true label lies inside the corresponding conformal prediction set. This metric quantifies how well the conformal predictor maintains the nominal confidence level across different outcome classes. 

One limitation of classical CP is the use of a global $\hat{q}$ for all classes regardless of the size of each class. To compensate for imbalances in the size of subsets of $D_{\text{cal}}$ with $y_{i}=j$ for $j\in\{0,1,2,3\}$, \cite{angelCP_classconditional} proposes class-conditional CP, which computes a quantile $\hat{q}_j$ for each class $j$. Let $D_{\text{cal},j}$ be the subset of $D_{\text{cal}}$ where $y_{i}=j$ and $n_{\text{cal},j}$ be the number of samples in $D_{\text{cal},j}$. 
To account for differences in class distributions, the class-specific quantiles are computed as:
        \[
            \hat{q}_j = \text{quantile}_{\frac{\lceil (n_{\text{cal},j}+1)(1-\alpha) \rceil}{n_{\text{cal},j}}} \{ s_i : y_i = j \}, \quad j \in \{0,1,2,3\}.
        \]

The conformal prediction set for a sample $x_i$, denoted $C(x_i)$, consists of all candidate classes whose predicted probabilities exceed the conformal threshold defined by either $\hat q$ or $\hat q_y$ for classical and class-conditional CP, respectively.
\[
C(x_i)=
\begin{cases}
\{\,y : \hat f(x_i)_y\ge 1-\hat q\,\},
&
\text{classical CP}
\\[2mm]
\{\,y : \hat f(x_i)_y\ge 1-\hat q_y\,\},
&
\text{class-conditional CP}
\end{cases}
\]

where $\hat q_y$ denotes the class-specific quantile associated with candidate
class $y$. The classical CP method uses a global $\hat{q}$ for all data in the calibration set, irrespective of their class labels, while the class-conditional CP partitions the calibration set by class and computes an individual $\hat{q}_{j}$ for each class.

The resulting prediction sets provide the uncertainty representation used by the proposed decision framework 
to distinguish high-confidence predictions suitable for automated decision support from uncertain cases requiring additional human review.

\subsection{Temperature/Dirichlet Calibration}
\label{subsection:temp/dirichlet}

Reliable uncertainty estimation depends on the quality of the predicted class probabilities produced by the underlying classifier. Although modern machine learning models often achieve high predictive accuracy, they frequently produce overconfident probability estimates. 
Since the reliability of the underlying probability estimates can affect
the efficiency of the resulting conformal prediction sets, our framework
incorporates post-hoc probability calibration prior to constructing these
sets.
 Specifically, we investigate two calibration methods, \textbf{Temperature Scaling} and \textbf{Dirichlet Calibration}, which are applied after model training to improve probability calibration without modifying the underlying predictive model.

 Temperature scaling \cite{Gao2017} adapts commonly used methods from knowledge distillation and statistical mechanics for calibrating probabilistic models. Dirichlet calibration \cite{dirichlet} is a multiclass calibration method derived from Dirichlet distributions to improve probabilistic predictions. 
Temperature scaling adjusts the predicted class probabilities without modifying the underlying classifier or its classification accuracy, whereas Dirichlet calibration applies a regression-based transformation to correct probability miscalibration across multiple classes.
Both calibration methods utilize an independent calibration dataset
$D_{\mathrm{temp}}=\{(x_i,y_i)\}_{i=0}^{N_{\mathrm{temp}}}$,
which is not used during model training.
Next, we summarize the Uncalibrated Baseline (None), Temperature Scaling, and Dirichlet Calibration procedures.

\begin{figure*}[t!]
    \centering
    \includegraphics[width=\textwidth]{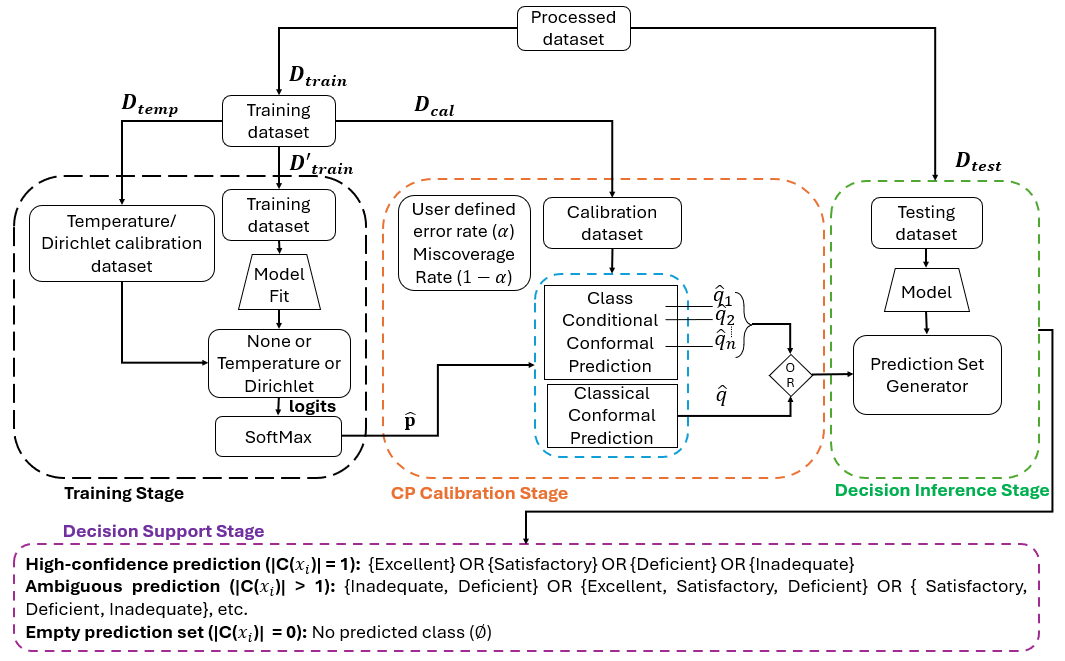}
     \caption{Proposed uncertainty-aware decision framework.}
    \label{fig:framework_cp}
\end{figure*}

Given a sample $x_i$, let
$\mathbf{z}_i=(z_{i,0},z_{i,1},z_{i,2},z_{i,3})$
denote the logits produced by the four-class classifier. The softmax
function maps $\mathbf{z}_i$ to the probability vector
$\mathbf{p}_i=(p_{i,0},p_{i,1},p_{i,2},p_{i,3})$.
For each of the following strategies, these probabilities are either used
directly or recalibrated to improve their reliability:

\begin{itemize}
    \item \textbf{Uncalibrated Baseline (None)}: Raw model probabilities are used directly. No calibration is applied and the softmax function yields a vector where the $j^{\text{th}}$ component is determined by:
\[
p_{i,j}
=
\frac{\exp(z_{i,j})}
{\sum_{k=0}^{3}\exp(z_{i,k})},
\qquad j\in\{0,1,2,3\}.
\]

    and the probability vector is:
\[
\hat{\mathbf p}_i
=
\mathbf p_i
=
(p_{i,0},p_{i,1},p_{i,2},p_{i,3}).
\]

    \item \textbf{Temperature Scaling}: A single scalar temperature $T > 0$ is learned on $D_{\text{temp}}$ to rescale the logits. 
    Given the logits vector $\mathbf{z}_i$ of a sample $x_i$, the calibrated probabilities $\mathbf{p}_i(T)$ are determined component-wise by:
    \[
p_{i,j}(T)
=
\frac{\exp(z_{i,j}/T)}
{\sum_{k=0}^{3}\exp(z_{i,k}/T)},
\qquad j\in\{0,1,2,3\}.
\]

    An optimal temperature $T^{*}$ is learned \cite{Gao2017} by minimizing the negative log-likelihood (NLL) over $D_{\text{temp}}$ given by the formula:
\[
T^* = \arg\min_{T>0}
\left\{ -\frac{1}{N_{\mathrm{temp}}+1}
\sum_{i=0}^{N_{\mathrm{temp}}}
\log p_{i,y_i}(T) \right\}, 
\]
where $p_{i,y_i}(T)$ denotes the temperature-scaled probability assigned to the true class $y_i$ of sample $x_i$.
  
    The calibrated probabilities are then determined by:
\[
\hat{\mathbf{p}}_{i} = \mathbf{p}_{i}(T^{*}).
\]

    \item \textbf{Dirichlet Calibration}: Dirichlet calibration \cite{dirichlet} is a multiclass probability calibration method that uses regression on log-probabilities to improve the predicted probabilities produced by the softmax function. While the authors of \cite{dirichlet} established three equivalent parameterizations for calibration maps within the Dirichlet family, we adopt the linear parameterization to outline the construction of our Dirichlet calibration.

    Let $\mathbf{z}_{i}$ be the uncalibrated logits vector obtained from $x_{i}$ in $D_{\text{temp}}$. The process begins by obtaining the uncalibrated probability vector $\mathbf{p}_{i}$. The component-wise natural logarithm is applied to $\mathbf{p}_{i}$, denoted $\ln(\mathbf{p}_{i})$, to construct the calibrated logits for sample $x_{i}$:
    \[\mathbf{\hat{z}}_{i}=\mathbf{W}\ln(\mathbf{p}_{i})+\mathbf{b}\]
    where $\mathbf{W}\in \mathbb{R}^{4\times 4}$ and $\mathbf{b}\in\mathbb{R}^{4}$ are initialized as the identity matrix and zero vector. 
    A new probability vector $\mathbf{\bar{p}}_{i}$ for the sample $x_{i}$ is obtained by applying the standard softmax function to the calibrated logits:
\[
\bar{\mathbf p}_i = \operatorname{softmax}
\left( \hat{\mathbf z}_i \right).
\]
    Let $\bar{p}_{i,y_i}$ denote the calibrated probability assigned to the
true class $y_i$ for sample $x_i$.
    By applying the Newton-Raphson method to the NLL function with L2 (Frobenius norm $||\mathbf{W}||_{F}^{2}=\sum\limits_{j}\sum\limits_{k}\mathbf{W}_{j,k}^{2}$) regularization \cite{dirichlet}, the optimal $(\mathbf{W}^{*},\mathbf{b}^{*})$ over $D_{\text{temp}}$ is computed as:
\[
(\mathbf{W}^{*},\mathbf{b}^{*})
=
\arg\min_{\mathbf{W},\mathbf{b}}
\left\{
-\frac{1}{N_{\mathrm{temp}}+1}
\sum_{i=0}^{N_{\mathrm{temp}}}
\ln\!\left(\bar{p}_{i,y_i}\right)
+
\lambda \lVert\mathbf{W}\rVert_{F}^{2}
\right\}.
\]
Here, $\lambda$ denotes the regularization coefficient. Finally, the
calibrated probability vector for sample $x_i$ is given by:
\[
\hat{\mathbf{p}}_{i} = \operatorname{softmax} \left(
\mathbf{W}^{*}\ln(\mathbf{p}_{i})+\mathbf{b}^{*}
\right).
\]
\end{itemize}

Each calibration method produces a calibrated probability vector
$\hat{\mathbf p}_i$ for sample $x_i$, which is subsequently used by the
Conformal Prediction module to construct statistically valid prediction
sets. The resulting prediction sets constitute the uncertainty
representation used by the proposed decision framework to support
confidence-aware, human-in-the-loop educational decision making.

\subsection{Proposed Uncertainty-Aware Decision Framework}
\label{subsection:framework}

Figure~\ref{fig:framework_cp} presents the proposed uncertainty-aware decision framework for academic risk prediction consisting of four sequential stages. The framework integrates machine learning, probability calibration, Conformal Prediction, and confidence-aware decision support into a unified pipeline that produces reliable predictions together with statistically valid measures of predictive uncertainty.

The dataset is first partitioned into a training set $D_{\text{train}}$ and a test set $D_{\text{test}}$. The training set $D_{\text{train}}$ is further partitioned into three disjoint subsets: $1,000$ data points are reserved for Temperature/Dirichlet calibration ($D_{\text{temp}}$), $1,000$ data points are allocated for CP calibration ($D_{\text{cal}}$), and the remaining samples constitute the model training set ($D_{\text{train}}'$).

During the \emph{Training Stage}, machine learning and heterogeneous graph neural network models are trained using the training dataset $D_{\text{train}}'$. Prior to deployment, the framework applies one of three probability calibration strategies: Uncalibrated Baseline (None), Temperature Scaling, or Dirichlet Calibration. When the Temperature Scaling or Dirichlet Calibration method is selected, the calibration dataset $D_{\mathrm{temp}}$ is used to learn the corresponding calibration parameters, producing calibrated probability estimates while leaving the underlying classifier unchanged.

The resulting probability vectors are subsequently provided to the \emph{CP Calibration Stage}. The calibration dataset $D_{\mathrm{cal}}$ is used to compute the conformal thresholds required for either classical or class-conditional Conformal Prediction. Given a user-defined significance level $\alpha$, this stage determines either a global threshold $\hat q$ or class-specific thresholds $\hat q_j$, which guarantee the desired coverage level under the assumptions of conformal prediction.

During the \emph{Decision Inference Stage}, the trained classifier generates probability vectors for previously unseen students in $D_{\mathrm{test}}$. These probabilities, together with the conformal thresholds computed during calibration, are passed to the Prediction Set Generator, which constructs prediction sets representing all plausible student outcome categories.

Unlike conventional classifiers that return a single deterministic prediction, the proposed \emph{Decision Support Stage} explicitly utilizes the size and composition of the prediction sets to guide educational decision making. Singleton prediction sets correspond to high-confidence predictions and may be used to support automated intervention policies when appropriate. Prediction sets containing multiple classes indicate increased predictive uncertainty and are referred for review by instructors or academic advisors before intervention decisions are made. This human-in-the-loop paradigm ensures that expert judgment is incorporated whenever predictive uncertainty is high, while allowing high-confidence predictions to support timely educational interventions. Consequently, the proposed framework transforms predictive uncertainty into actionable decision support while preserving the statistical coverage guarantees provided by Conformal Prediction.

\begin{table*}[t] 
\centering
\caption{\textbf{Overview of Evaluation Metrics}}
\label{tab4}
\setlength{\tabcolsep}{3pt}  
\begin{tabular*}{\textwidth}{@{\extracolsep\fill}|l|c|c|c|c|c|c|}
\hline
& \multicolumn{1}{c|}{ML} 
& \multicolumn{3}{c|}{Conformal Prediction} 
& \multicolumn{2}{c|}{ML Calibration} \\
\hline
Metrics & F1/Acc & Average Set Size & Coverage & Singleton Rate & Brier Score & ECE \\
\hline
Better  & $\uparrow$ & $\downarrow$ & $\uparrow$ & $\uparrow$ & $\downarrow$ & $\downarrow$ \\
\hline
\end{tabular*}
\end{table*}

\begin{table*}[t]
\centering
\caption{\textbf{Models Hyperparameter Configuration}}
\label{tab:model_hyperparameters}
\begin{tabular*}{\textwidth}{@{\extracolsep\fill}|p{0.15\textwidth}|p{0.80\textwidth}|}
\hline
\textbf{Model} & \textbf{Hyperparameter Details} \\
\hline
LR  & max\_iter=2000, multi\_class=multinomial, class\_weight=balanced \\
\hline
RF  & n\_estimators=500, max\_depth=None, min\_samples\_leaf=5, class\_weight=balanced \\
\hline
XGB & n\_estimators=500, learning\_rate=0.05, max\_depth=6, subsample=0.8, colsample\_bytree=0.8, eval\_metric=mlogloss \\
\hline
HAN & hidden\_channels=64, heads=4, num\_layers=1, dropout=0.25, lr=0.001, epochs=500, patience=50 \\
\hline
HGT & hidden\_channels=64, heads=4, num\_layers=1, dropout=0.25, lr=0.001, epochs=500, patience=50 \\
\hline
\end{tabular*}
\end{table*}

\begin{figure*}[!tp]
    \centering
    \begin{minipage}{0.48\textwidth}
        \centering
        \includegraphics[width=\linewidth]{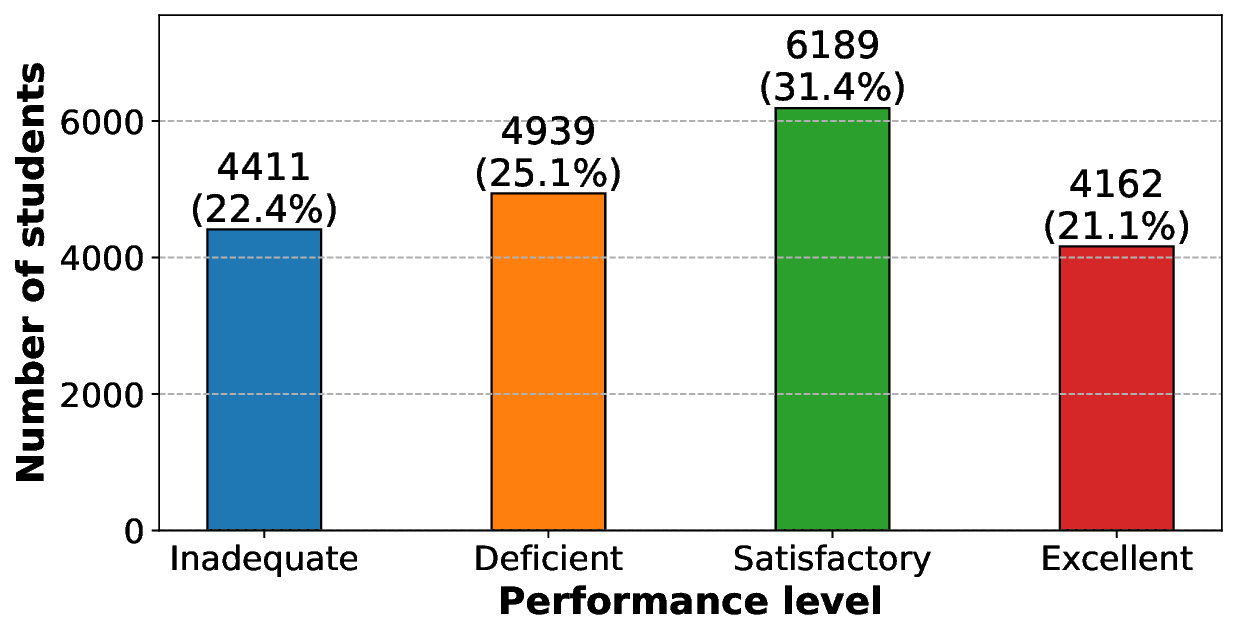}
        \\ \small (a)
    \end{minipage}
    \hfill
    \begin{minipage}{0.48\textwidth}
        \centering
        \includegraphics[width=\linewidth]{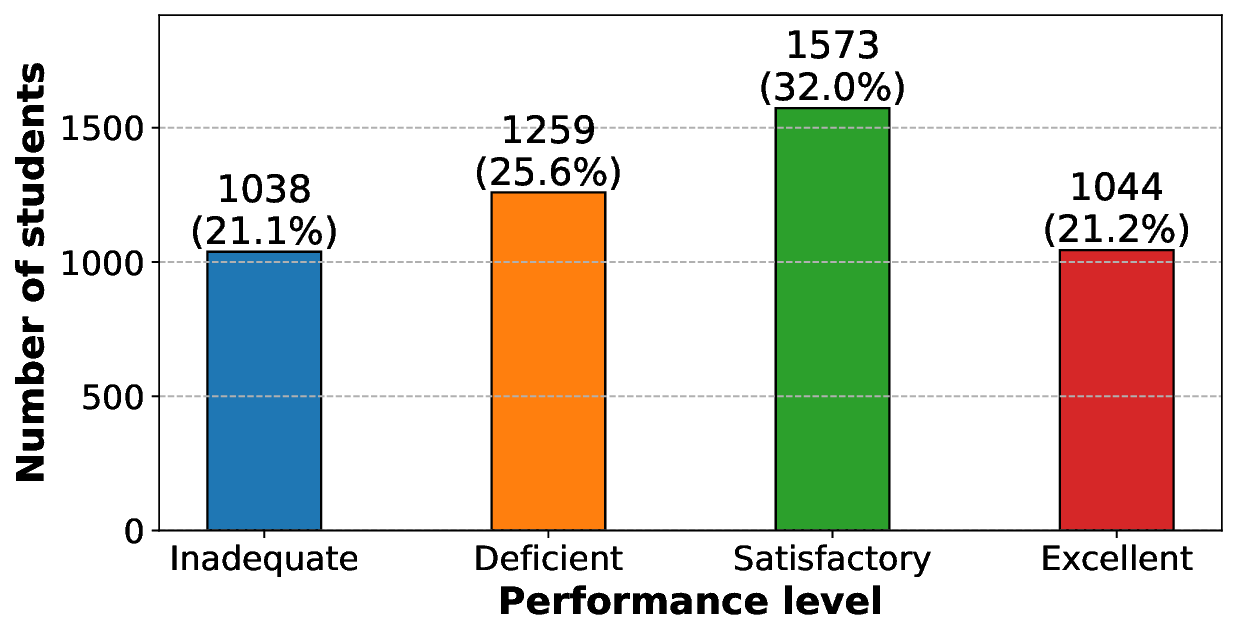}
        \\ \small (b)
    \end{minipage}

    \caption{\centering Performance-level class distribution: (a) Training set; (b) Test set.}
    \label{fig:ClassDistribution}
\end{figure*}


\section{Performance Evaluation}\label{sec5}

This section presents the experimental setup, evaluation metrics, and analysis of the main results. Subsection~\ref{subsec:performance-metrics} introduces the metrics used to evaluate predictive performance, probability calibration, and Conformal Prediction, and summarizes the experimental settings. Subsections~\ref{exp1}--\ref{exp4} present and analyze the results of the four experiments using these evaluation criteria.

\subsection{Performance Metrics}\label{subsec:performance-metrics}
We organize performance metrics in three groups according to the performance aspect being measured: ML performance, Conformal Prediction performance, and ML calibration (post-hoc calibration technique) performance.  
Table \ref{tab4} provides an overview of the performance dimension evaluated by each metric, while indicating whether higher or lower scores yield better results. Each metric is briefly explained as follows:

\begin{enumerate}
\item \textbf{F1-score and Accuracy (ML Performance):} Standard metrics used to evaluate predictive performance. Overall accuracy represents the proportion of all test observations correctly classified by the model. Class-wise accuracy represents the proportion of test observations actually belonging to a given class that are correctly assigned to that class.
\item \textbf{Singleton Rate (Conformal Prediction):} The proportion of test instances for which the conformal prediction set contains exactly one label, indicating a high-confidence prediction.
\item \textbf{Average Set Size (Conformal Prediction):} The mean number of labels included in the conformal sets across all test samples; smaller sizes signify higher predictive confidence.
\item \textbf{Empirical Coverage (Conformal Prediction):} The proportion of prediction sets that contain the true class label. An empirical coverage near the nominal confidence level $1-\alpha$ indicates that the conformal predictor satisfies the desired coverage guarantee.
\item \textbf{Brier Score (ML Calibration):} A measure of the mean squared difference between the predicted probabilities and the actual outcomes. Originally introduced in \cite{Brier}, a score closer to 0 indicates superior calibration of the probabilistic predictions.
\item \textbf{Expected Calibration Error (ECE) (ML Calibration):} A metric that quantifies miscalibration by calculating the weighted average difference between accuracy and confidence across equally partitioned bins. A detailed formulation is available in \cite{Gao2017}.
\end{enumerate}

To assess the performance of the proposed methodology, the following empirical settings and independent variables are utilized:
\begin{enumerate}
\item \textbf{Machine Learning Models:} We evaluate three ML models (LR \cite{LR}, RF \cite{RF}, and XGB \cite{XGBoost}) and two DL models (HAN \cite{HAN} and HGT \cite{HGT}). Table \ref{tab:model_hyperparameters} details the hyperparameters used for each model; for reproducibility, a random state of 42 is applied to all ML models.
\item \textbf{Post-hoc Calibration:} The probabilities generated by the softmax function are adjusted using the techniques described in Subsection \ref{subsection:temp/dirichlet}. We compare three settings: "None" (Uncalibrated Baseline), "Temperature" (Temperature Scaling), and "Dirichlet" (Dirichlet Calibration).
\item \textbf{Number of Days:} Predictions are made at predefined semester checkpoints (or number of days) representing course progression. A comprehensive list of these checkpoints, including their corresponding completion days and percentage of course duration, is provided in Table \ref{tab:course_completion}.
\item \textbf{Error Rate ($\alpha$):} The user-defined parameter $\alpha$ represents the error rate, which defines the target confidence level ($1-\alpha$) for the prediction sets. Our experiments consider $\alpha$ values in the set $\{0.025$, $0.050$, $0.075$, $0.100$, $0.125$, $0.150$, $0.175$, $0.200\}$.
\end{enumerate}

\begin{figure*}[t!]
    \centering
    \begin{minipage}{0.48\textwidth}
        \centering
        \includegraphics[width=\linewidth]{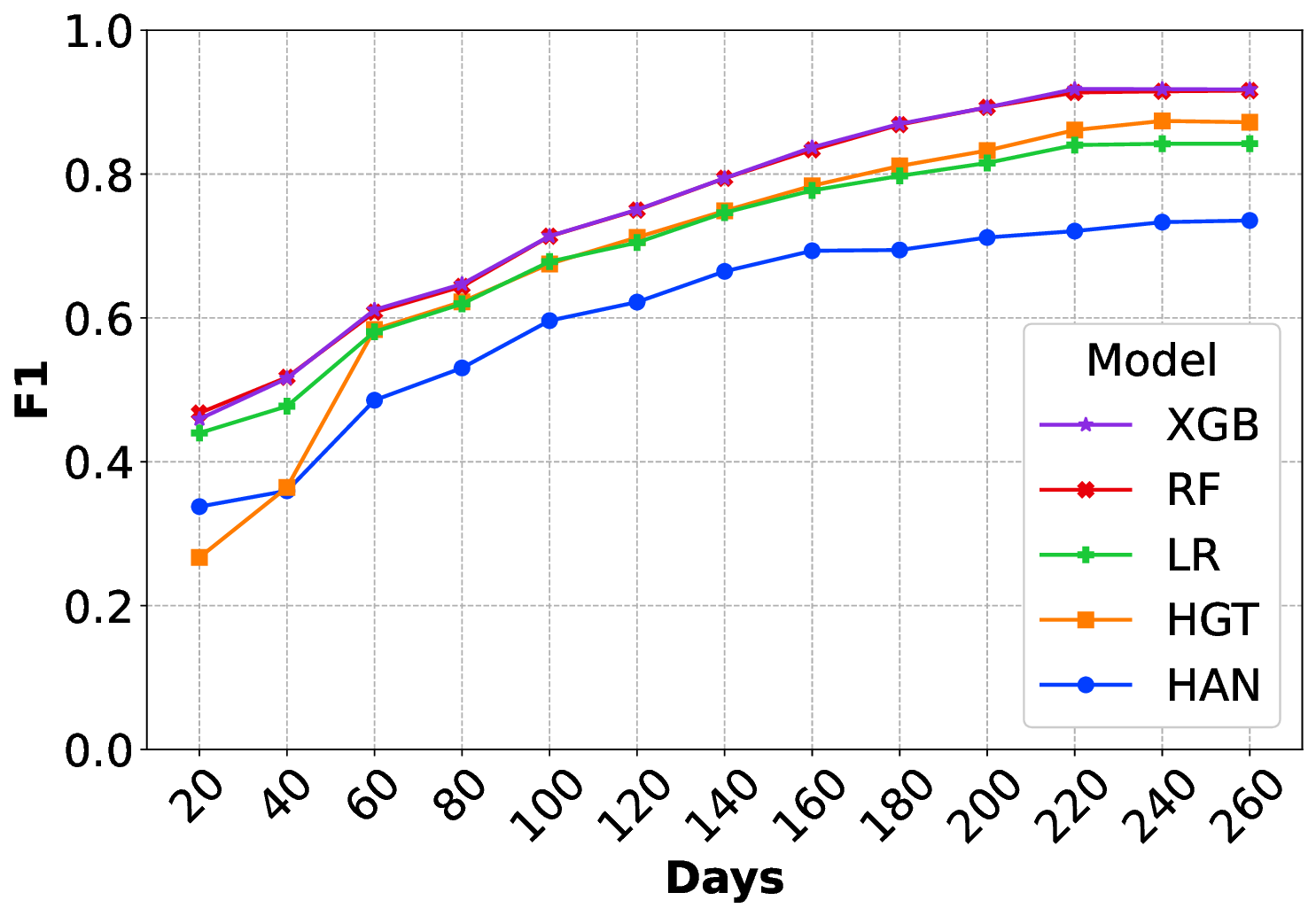}
        \\ \small (a)
    \end{minipage}
    \hfill
    \begin{minipage}{0.48\textwidth}
        \centering
        \includegraphics[width=\linewidth]{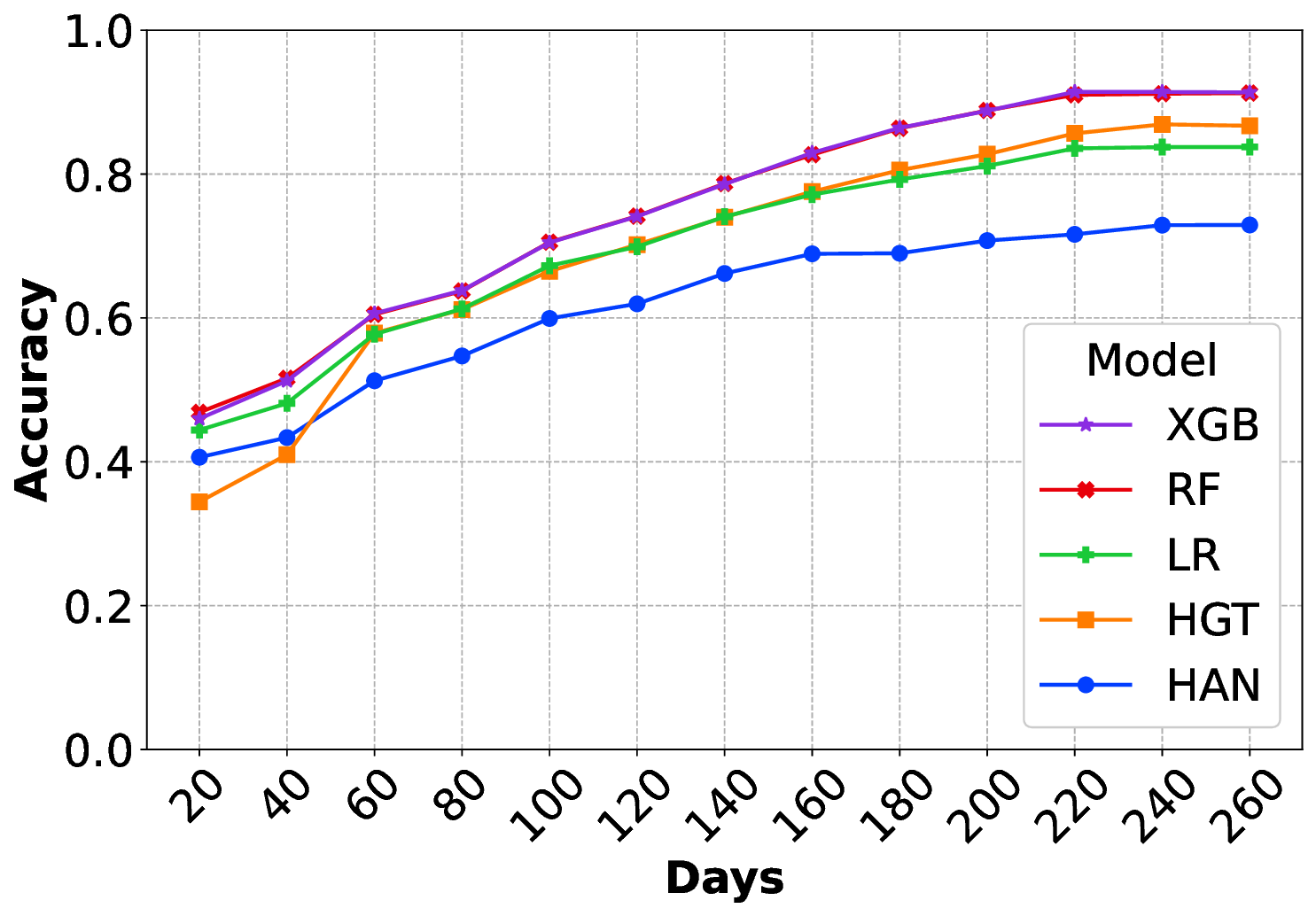}
        \\ \small (b)
    \end{minipage}

    \caption{\centering ML model performance: (a) Average F1 score across checkpoints; (b) Average Accuracy across checkpoints.}
    \label{Experiment_1_F1_Accuracy}
\end{figure*}


\begin{figure*}[t!]
    \centering
    \begin{minipage}{0.48\textwidth}
        \centering
        \includegraphics[width=\linewidth]{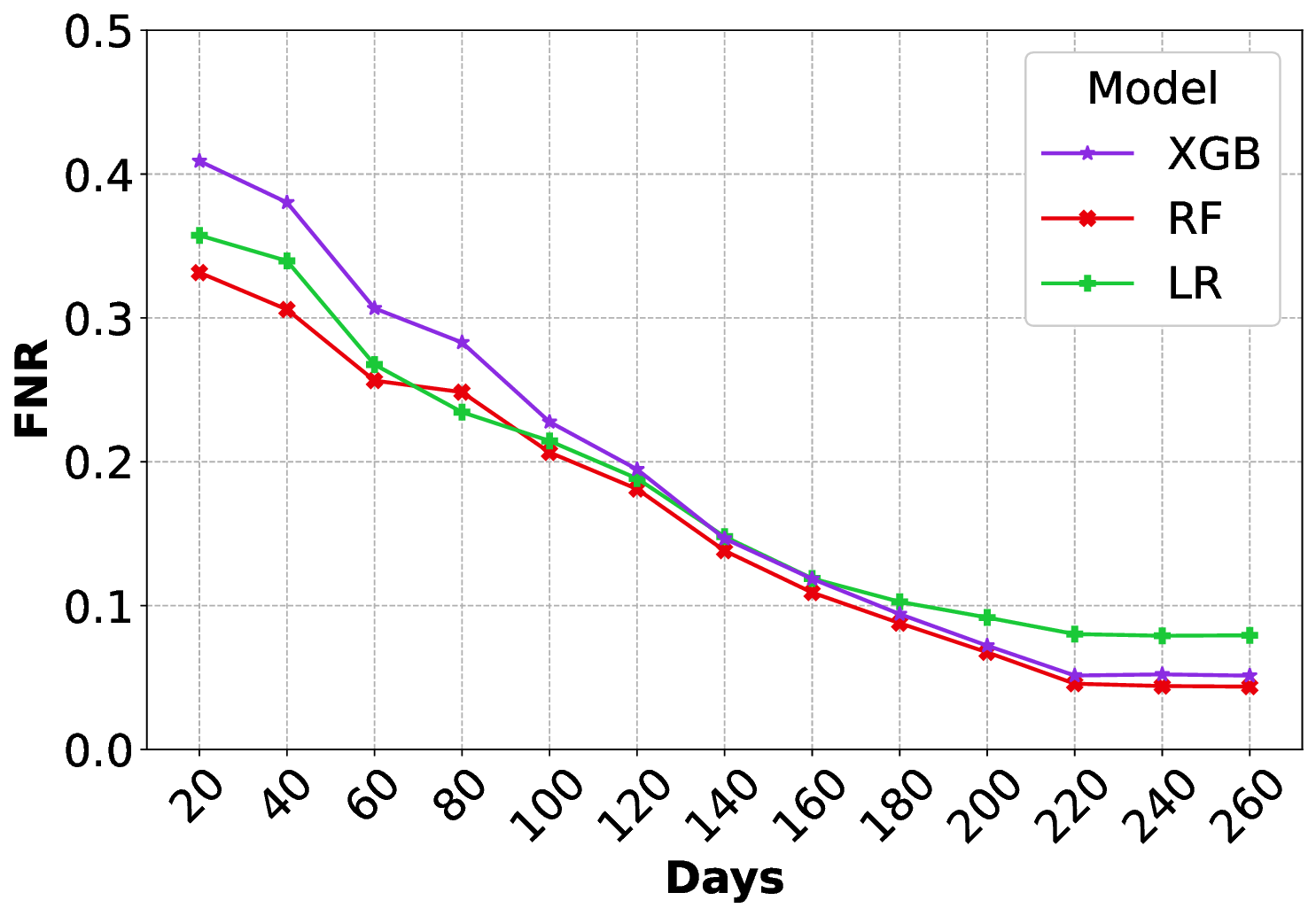}
        \\ \small (a)
    \end{minipage}
    \hfill
    \begin{minipage}{0.48\textwidth}
        \centering
        \includegraphics[width=\linewidth]{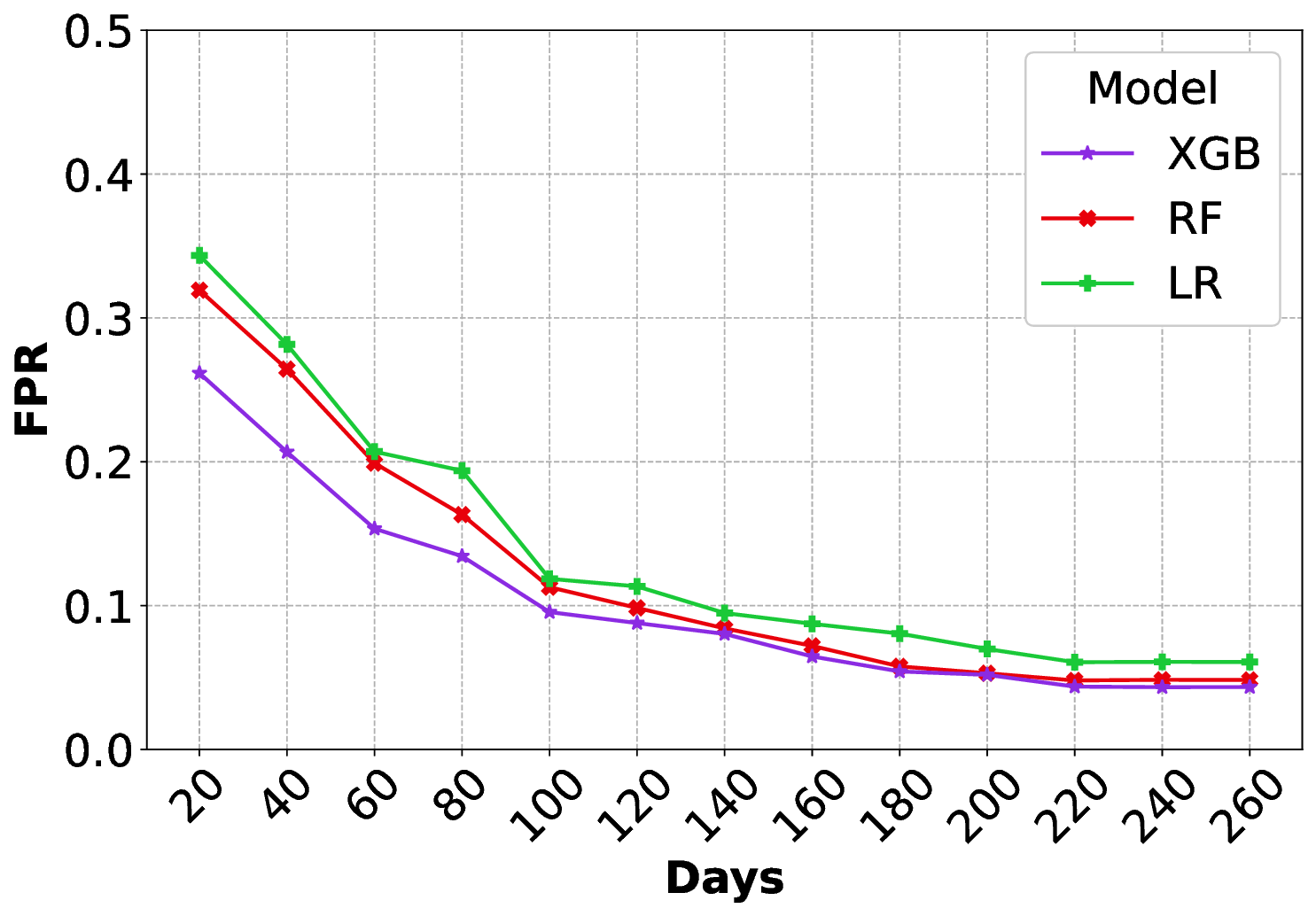}
        \\ \small (b)
    \end{minipage}

    \caption{\centering ML model performance: (a) Average FNR across validation folds; (b) Average FPR across validation folds.}
    \label{Experiment_1_FNR_FPR}
\end{figure*}


\begin{figure*}[htbp]
    \centering
    \begin{minipage}{0.48\textwidth}
        \centering
        \includegraphics[width=\linewidth]{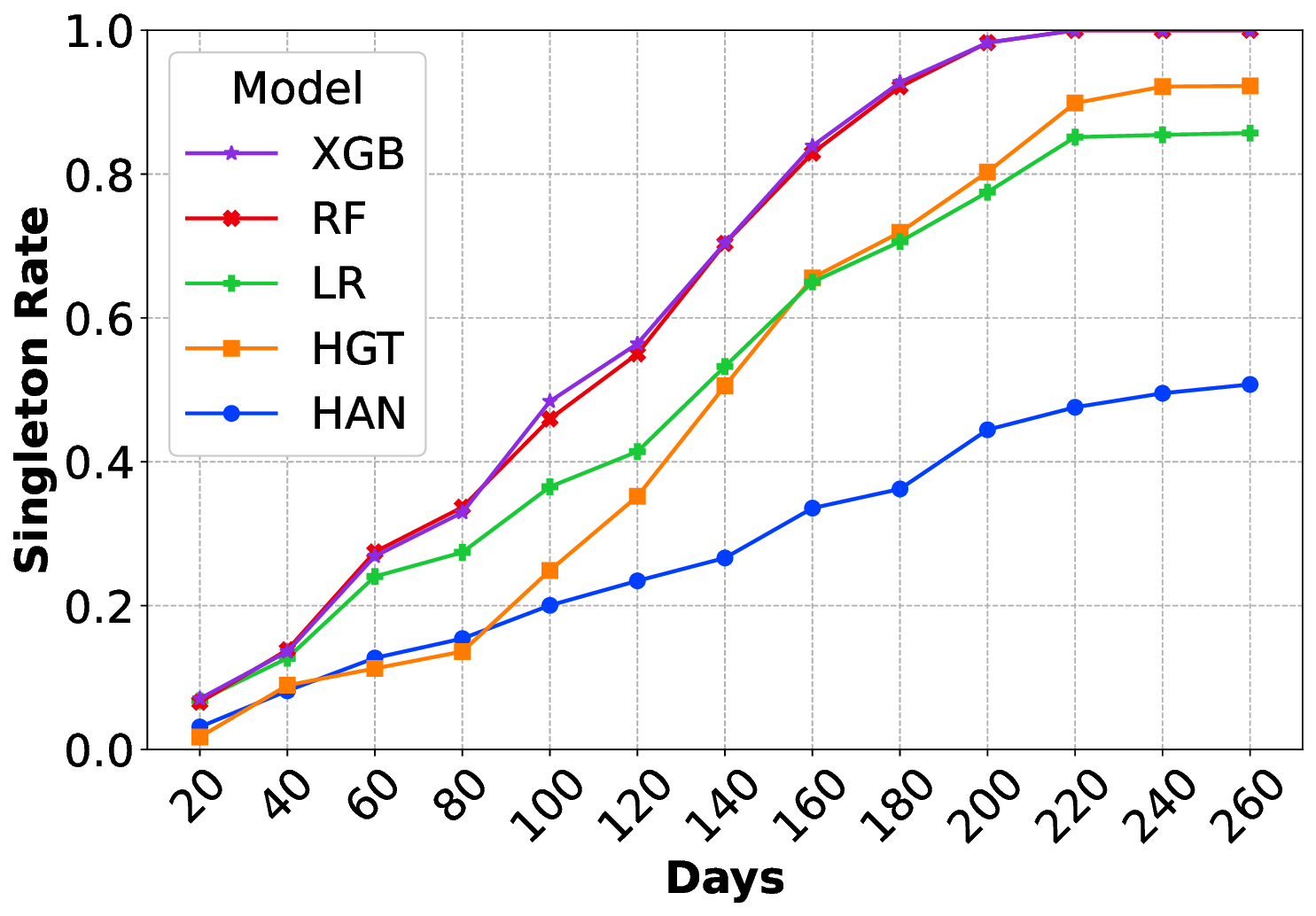}
        \\ \small (a) Singleton Rate
    \end{minipage}
    \hfill
    \begin{minipage}{0.48\textwidth}
        \centering
        \includegraphics[width=\linewidth]{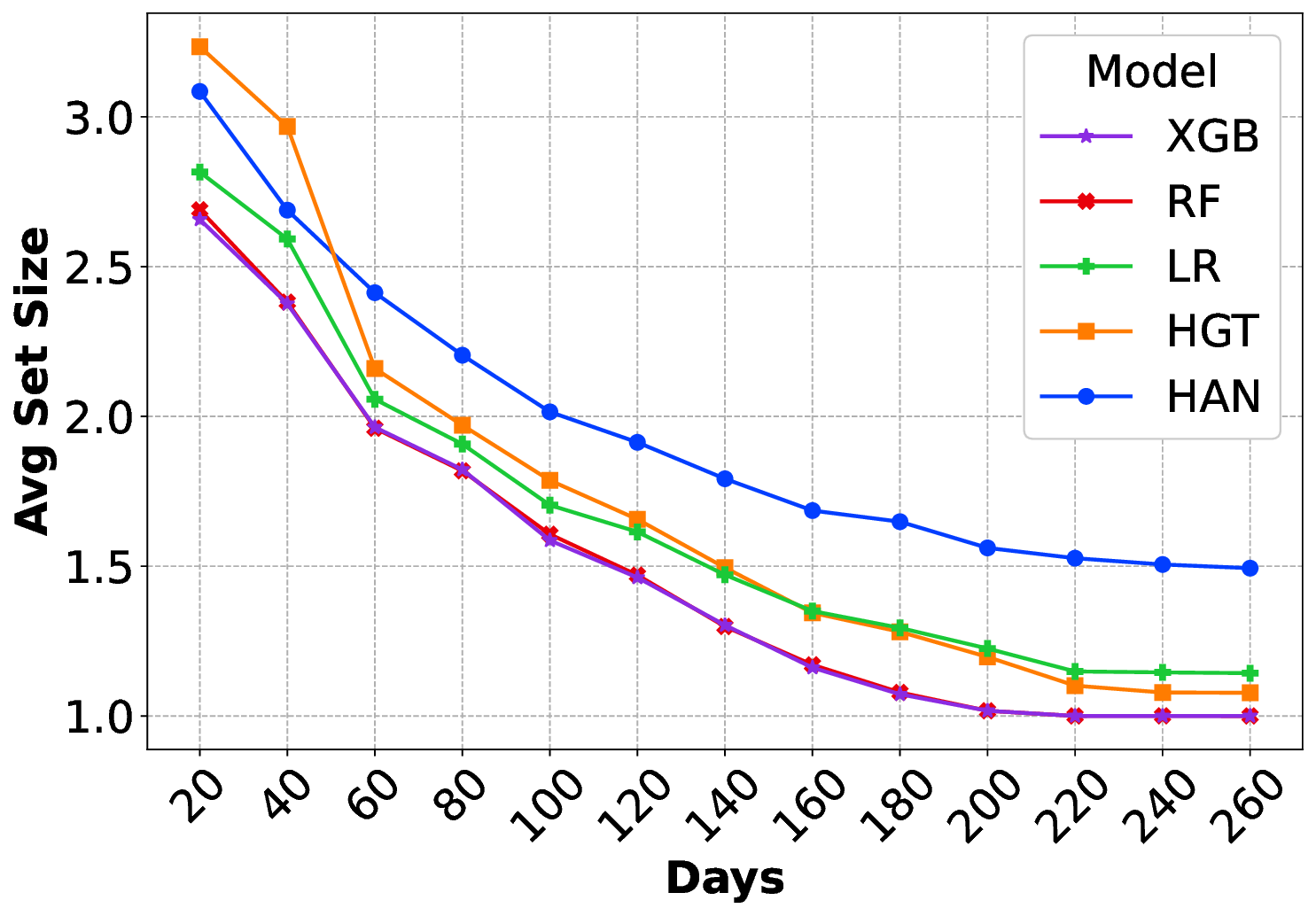}
        \\ \small (b) Average Set Size
    \end{minipage}

    \caption{\centering Classical CP metrics with the number of days for $\alpha$ = 0.1 and no post-hoc calibration.}
    \label{fig:CP_none_SRate_AVGsetSize}
\end{figure*}

\begin{figure*}[H]
    \centering
    \begin{minipage}{0.48\textwidth}
        \centering
        \includegraphics[width=\linewidth]{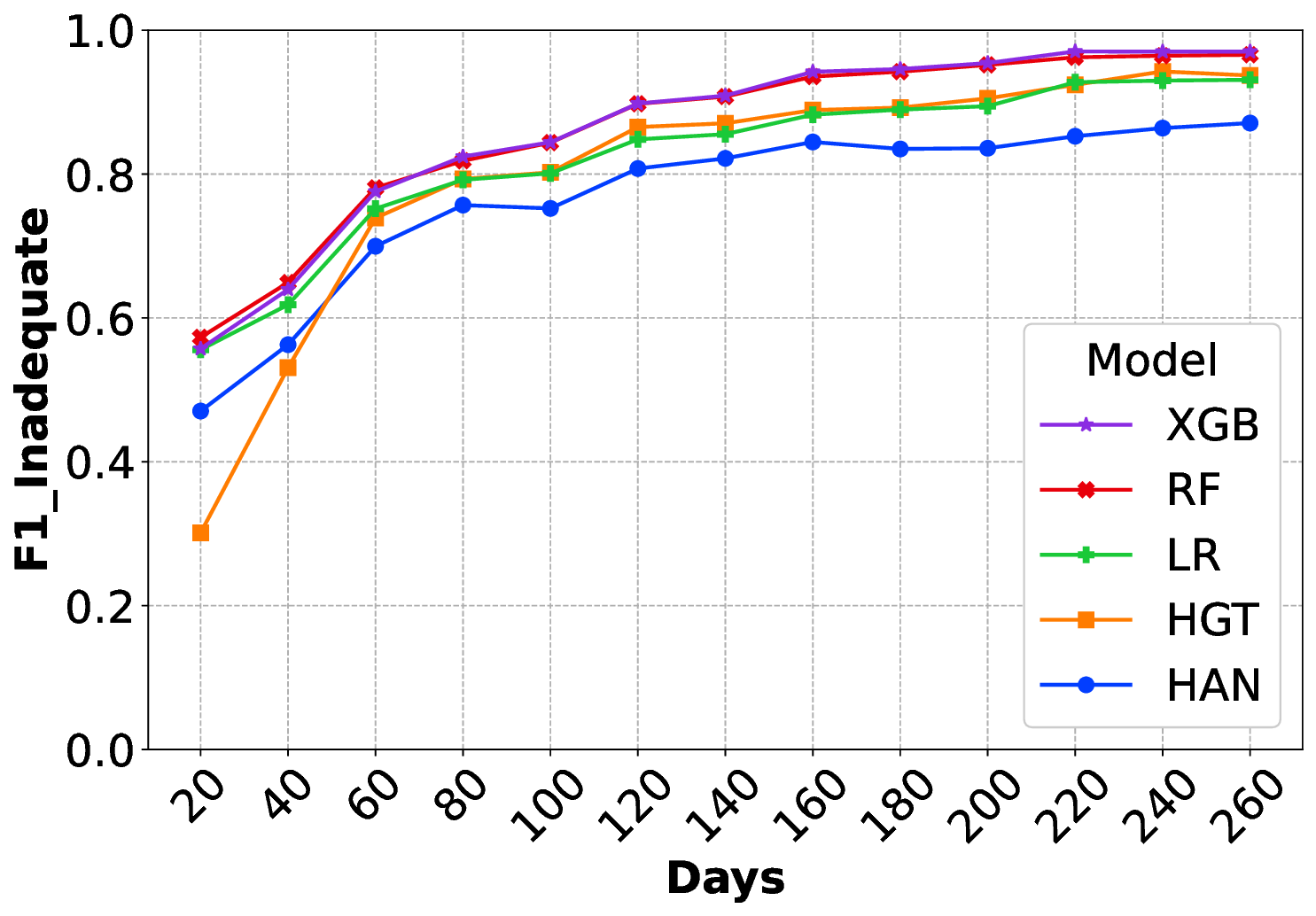}
        \\ \small (a)
    \end{minipage}
    \hfill
    \begin{minipage}{0.48\textwidth}
        \centering
        \includegraphics[width=\linewidth]{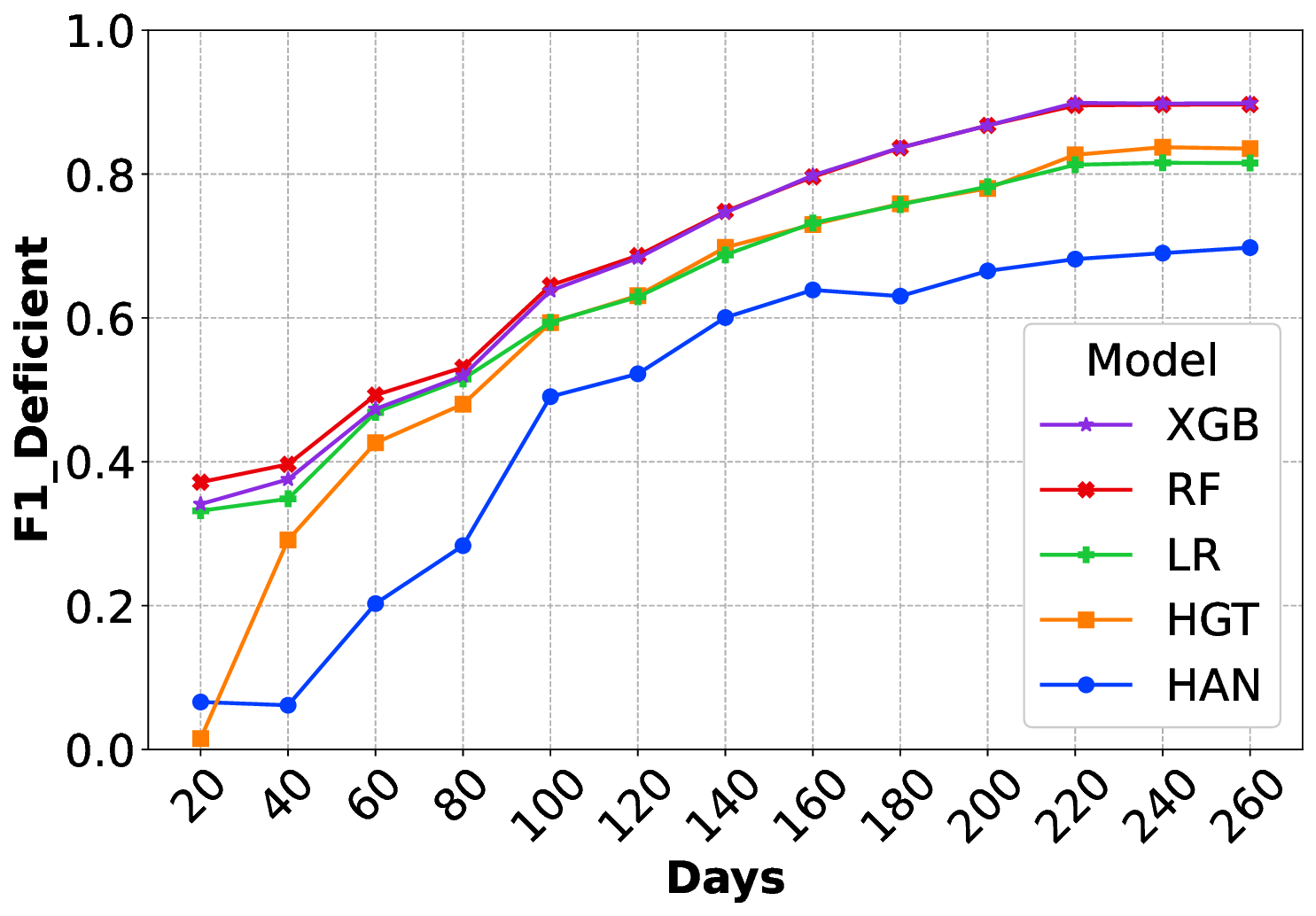}
        \\ \small (b)
    \end{minipage}

    \vspace{0.5cm}

    \begin{minipage}{0.48\textwidth}
        \centering
        \includegraphics[width=\linewidth]{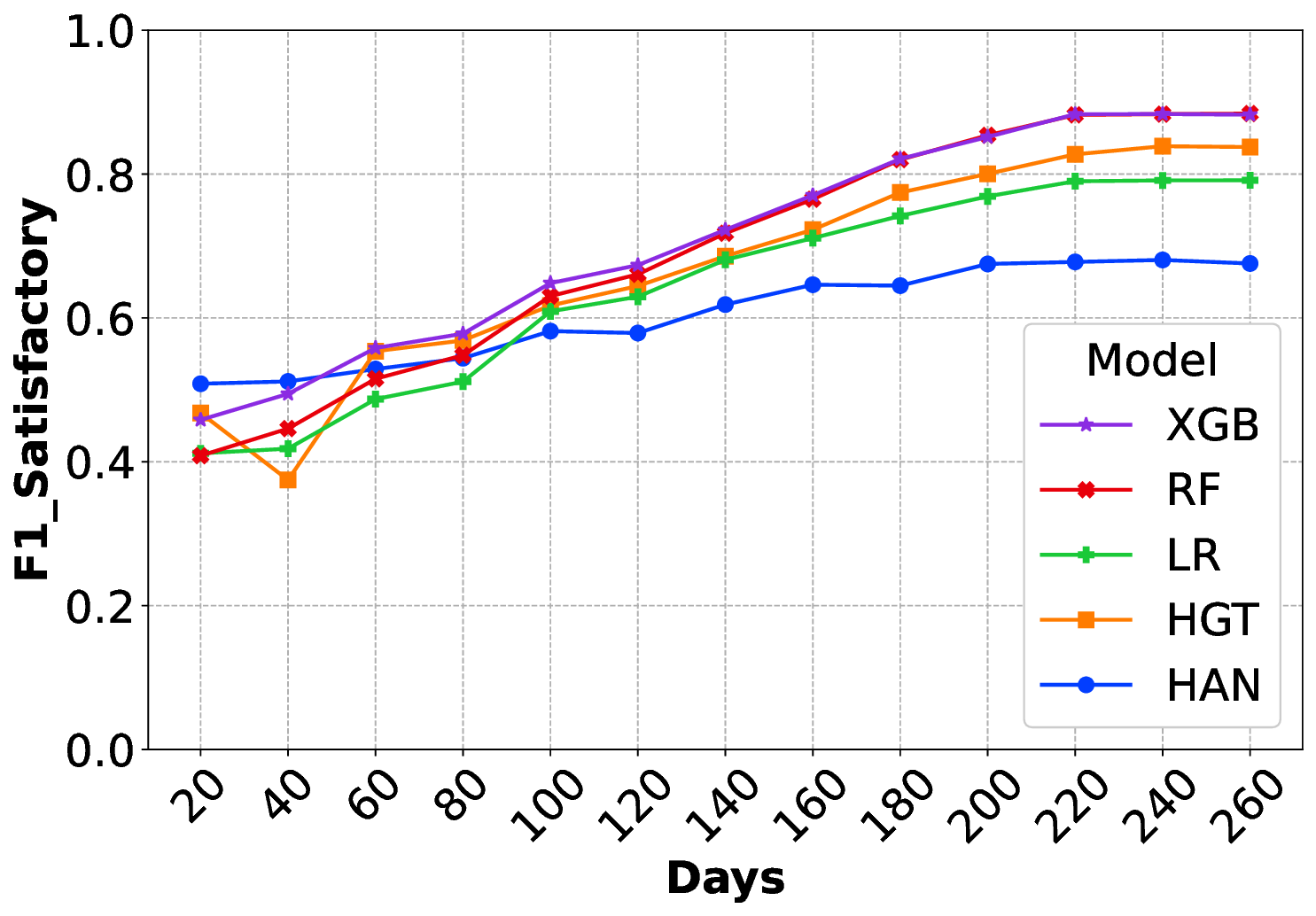}
        \\ \small (c)
    \end{minipage}
    \hfill
    \begin{minipage}{0.48\textwidth}
        \centering
        \includegraphics[width=\linewidth]{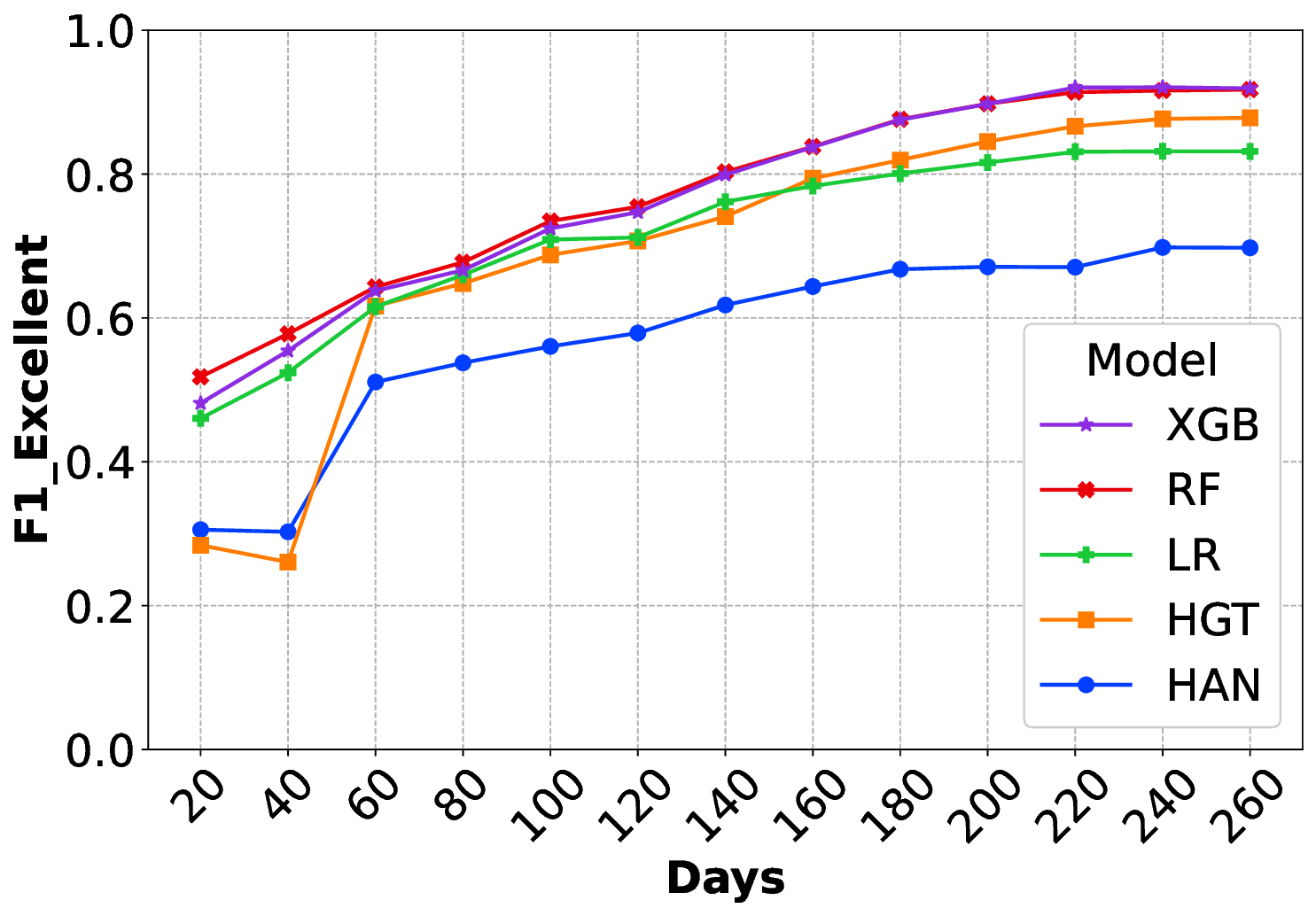}
        \\ \small (d)
    \end{minipage}

    \caption{\centering Comparison of class-wise F1 performance across checkpoints for the four classes: (a) Inadequate, (b) Deficient, (c) Satisfactory, (d) Excellent.}
    \label{Experiment 1:f1_classwise_per_model}
\end{figure*}

The dataset consists of $24,615$ samples, partitioned into a training set $D_{\text{train}}$ of $19,692$ samples (80\%) and a test set $D_{\text{test}}$ of $4,923$ samples (20\%). Figure \ref{fig:ClassDistribution} illustrates the distribution of these samples across the four performance levels defined in Table \ref{tab:label_definitions}. The visualization shows that the training and test sets maintain consistent class distributions and that the dataset remains relatively balanced across the performance categories.

\begin{table*}[htbp]
\centering
\caption{\textbf{Class-wise performance evaluation – F1 score}}
\label{tab:exp1f1}
\setlength{\tabcolsep}{3pt}

\resizebox{\textwidth}{!}{%
\begin{tabular}{|l|*{13}{c|}}
\hline
& \multicolumn{13}{c|}{\textbf{Days}} \\ \cline{1-14}

Class/Model & 20 & 40 & 60 & 80 & 100 & 120 & 140 & 160 & 180 & 200 & 220 & 240 & 260 \\
\hline

\textbf{Inadequate} &  &  &  &  &  &  &  &  &  &  &  &  &  \\
XGB & 0.558 & 0.640 & 0.776 & \textbf{0.825} & \textbf{0.845} & \textbf{0.899} & \textbf{0.910} & \textbf{0.943} & \textbf{0.947} & \textbf{0.955} & \textbf{0.971} & \textbf{0.971} & \textbf{0.971} \\
RF & \textbf{0.573} & \textbf{0.650} & \textbf{0.781} & 0.819 & 0.844 & 0.898 & 0.908 & 0.936 & 0.943 & 0.952 & 0.963 & 0.965 & 0.966 \\
LR & 0.556 & 0.619 & 0.752 & 0.793 & 0.802 & 0.849 & 0.856 & 0.883 & 0.890 & 0.895 & 0.928 & 0.930 & 0.932 \\
HGT & 0.304 & 0.594 & 0.745 & 0.788 & 0.800 & 0.868 & 0.865 & 0.888 & 0.893 & 0.907 & 0.935 & 0.943 & 0.943 \\
HAN & 0.471 & 0.563 & 0.700 & 0.757 & 0.753 & 0.808 & 0.822 & 0.845 & 0.835 & 0.836 & 0.853 & 0.864 & 0.871 \\
\hline

\textbf{Deficient} &  &  &  &  &  &  &  &  &  &  &  &  &  \\
XGB & 0.342 & 0.376 & 0.474 & 0.520 & 0.638 & 0.684 & 0.747 & \textbf{0.799} & \textbf{0.837} & \textbf{0.868} & \textbf{0.899} & \textbf{0.899} & \textbf{0.899} \\
RF & \textbf{0.372} & \textbf{0.397} & \textbf{0.493} & \textbf{0.532} & \textbf{0.646} & \textbf{0.687} & \textbf{0.749} & 0.797 & \textbf{0.837} & \textbf{0.868} & 0.896 & 0.897 & 0.897 \\
LR & 0.332 & 0.349 & 0.469 & 0.516 & 0.594 & 0.630 & 0.688 & 0.732 & 0.758 & 0.783 & 0.813 & 0.816 & 0.816 \\
HGT & 0.073 & 0.283 & 0.442 & 0.469 & 0.594 & 0.634 & 0.691 & 0.731 & 0.757 & 0.793 & 0.836 & 0.832 & 0.842 \\
HAN & 0.066 & 0.062 & 0.203 & 0.284 & 0.491 & 0.523 & 0.601 & 0.639 & 0.631 & 0.666 & 0.682 & 0.691 & 0.698 \\
\hline

\textbf{Satisfactory} &  &  &  &  &  &  &  &  &  &  &  &  &  \\
XGB & 0.459 & 0.495 & \textbf{0.559} & \textbf{0.579} & \textbf{0.649} & \textbf{0.674} & \textbf{0.723} & \textbf{0.771} & \textbf{0.822} & 0.852 & \textbf{0.884} & \textbf{0.884} & 0.883 \\
RF & 0.409 & 0.447 & 0.516 & 0.549 & 0.631 & 0.661 & 0.718 & 0.766 & 0.821 & \textbf{0.854} & 0.883 & \textbf{0.884} & \textbf{0.885} \\
LR & 0.412 & 0.419 & 0.488 & 0.512 & 0.610 & 0.630 & 0.681 & 0.711 & 0.742 & 0.770 & 0.791 & 0.792 & 0.792 \\
HGT & 0.471 & 0.502 & 0.554 & 0.568 & 0.619 & 0.646 & 0.684 & 0.732 & 0.759 & 0.807 & 0.831 & 0.834 & 0.839 \\
HAN & \textbf{0.509} & \textbf{0.512} & 0.529 & 0.544 & 0.582 & 0.579 & 0.619 & 0.647 & 0.645 & 0.676 & 0.678 & 0.681 & 0.676 \\
\hline

\textbf{Excellent} &  &  &  &  &  &  &  &  &  &  &  &  &  \\
XGB & 0.482 & 0.555 & 0.638 & 0.667 & 0.725 & 0.747 & 0.800 & 0.838 & 0.876 & \textbf{0.898} & \textbf{0.921} & \textbf{0.921} & \textbf{0.920} \\
RF & \textbf{0.519} & \textbf{0.578} & \textbf{0.644} & \textbf{0.678} & \textbf{0.735} & \textbf{0.755} & \textbf{0.804} & \textbf{0.839} & \textbf{0.877} & \textbf{0.898} & 0.914 & 0.917 & 0.918 \\
LR & 0.461 & 0.524 & 0.616 & 0.660 & 0.709 & 0.712 & 0.762 & 0.784 & 0.801 & 0.816 & 0.832 & 0.832 & 0.832 \\
HGT & 0.279 & 0.527 & 0.613 & 0.644 & 0.689 & 0.710 & 0.751 & 0.798 & 0.795 & 0.857 & 0.873 & 0.877 & 0.873 \\
HAN & 0.306 & 0.303 & 0.511 & 0.538 & 0.561 & 0.580 & 0.618 & 0.644 & 0.668 & 0.672 & 0.671 & 0.699 & 0.698 \\

\hline
\end{tabular}
}
\end{table*}

Our experiments answer the following Research Questions (RQ):
\begin{enumerate}
\item \textbf{RQ1 (Predictive Performance across Semester Progression)}: How effectively do traditional machine learning models and heterogeneous graph neural network (HGNN) models perform in early multiclass student academic risk prediction, and how does predictive performance evolve over time across key semester checkpoints?   
\item \textbf{RQ2 (Reliability and Efficiency of Conformal Prediction)}: How do Classical Conformal Prediction and Class-Conditional Conformal Prediction compare in maintaining user-defined statistical coverage guarantees across individual academic risk classes, set sizes, and singleton rates throughout the semester?   
\item \textbf{RQ3 (Impact of Post-hoc Probability Calibration)}: To what extent do post-hoc probability calibration techniques (Temperature Scaling and Dirichlet Calibration) reduce model miscalibration (ECE, Brier Score) and influence the quality and efficiency of the downstream conformal prediction sets?   
\item \textbf{RQ4 (Trade-off between Error Rate and Decisiveness)}: How does varying the user-defined significance level ($\alpha$) impact the trade-off between statistical coverage, average prediction set size, and singleton prediction rates across different temporal stages of the semester? 
\end{enumerate}
To evaluate these questions, Experiments 1 through 4 correspond directly to RQ1 through RQ4, respectively.

\subsection{Experiment 1: F1 and Accuracy Scores}
\label{exp1}
The first experiment evaluates the performance of the ML models on a four-class classification task by assessing F1-scores and accuracy at the key temporal checkpoints defined in Table \ref{tab:course_completion}. Figure \ref{Experiment_1_F1_Accuracy} illustrates the average testing F1-scores and accuracy for each of the five models across these checkpoints. We observe that predictive performance improves as the semester progresses and more assessment data become available, allowing the models to more accurately predict academic performance.

Figure \ref{Experiment_1_FNR_FPR} illustrates the temporal evolution of the False Negative Rate (FNR) and the False Positive Rate (FPR) across the semester. To compute these metrics, we binarized the four performance classes to align with practical intervention goals: the "at-risk" category (comprising the Inadequate and Deficient classes) is designated as the Positive class, while the "not-at-risk" category (Satisfactory and Excellent) serves as the Negative class.

In this educational context, the FNR represents the percentage of at-risk students whom the model fails to identify. This is a critical metric for academic success, as a high FNR indicates that students requiring support are slipping through the system undetected. As shown in Figure \ref{Experiment_1_FNR_FPR}(a), the FNR decreases consistently as more assessment data becomes available throughout the semester. For the Random Forest (RF) model, the FNR drops from 33.2\% at the first checkpoint (day 20) to 18.1\% at mid-semester (day 120), eventually reaching 4.4\% by the final checkpoint (day 260).

Conversely, the FPR denotes the percentage of not-at-risk students who are incorrectly flagged as being at risk. A high FPR leads to the inefficient allocation of university resources (such as unnecessary tutoring hours or counselor time) on students who do not require them, ultimately leading to intervention fatigue among support staff who must manage these unnecessary alerts. As illustrated in Figure \ref{Experiment_1_FNR_FPR}(b), the FPR also follows a downward trend as the semester progresses. For the XGBoost (XGB) model, the FPR decreases from 26.2\% at day 20 to 8.8\% at day 120, further declining to 4.3\% by day 260.

The decrease in FNR and FPR across the temporal checkpoints highlights a critical intervention trade-off for academic administrators. While the rapid decline in FNR ensures that fewer at-risk students are missed as the semester progresses, the initial higher FPR at day 20 (26.2\%) suggests that early interventions may be over-inclusive. However, in the context of student retention, this conservative bias is preferable, as the cost of a missed intervention for an Inadequate student far outweighs the marginal resource cost of providing unnecessary support to a Satisfactory student. It should be noted that this binarization is used exclusively for the FNR and FPR analysis in Figure \ref{Experiment_1_FNR_FPR}. All other experiments and figures maintain the original four-class classification framework.

Figure \ref{fig:CP_none_SRate_AVGsetSize} presents the singleton rate and average set size used to evaluate the performance of classical CP for the four-class classification task at a significance level of $\alpha = 0.1$, without the application of post-hoc calibration. The singleton rate, which represents the proportion of predictions where the conformal set contains exactly one label, increases as the number of observed days grows. This trend indicates increasingly confident conformal predictions as more temporal information is integrated. Conversely, the average set size, a metric reflecting predictive uncertainty, decreases over time. For the highest-performing models in this category (XGB and RF), the average set size approaches one as the semester progresses. In contrast, the HAN model exhibits slower convergence, maintaining larger set sizes and lower singleton rates, which suggests a higher degree of uncertainty in its early-to-mid semester predictions.


\begin{figure*}[t]
    \centering
    \begin{minipage}{0.48\textwidth}
        \centering
        \includegraphics[width=\linewidth]{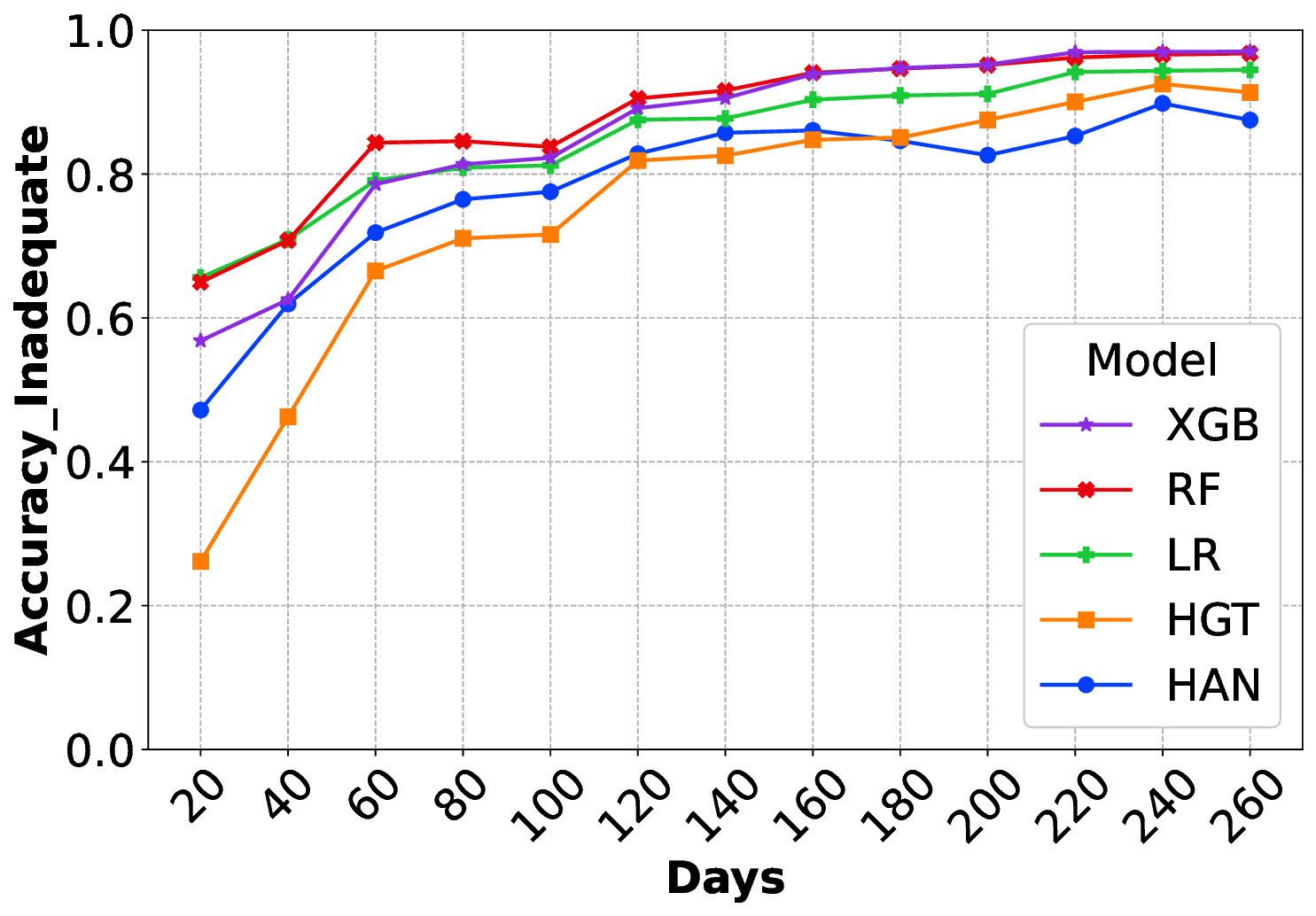}
        \\ \small (a)
    \end{minipage}
    \hfill
    \begin{minipage}{0.48\textwidth}
        \centering
        \includegraphics[width=\linewidth]{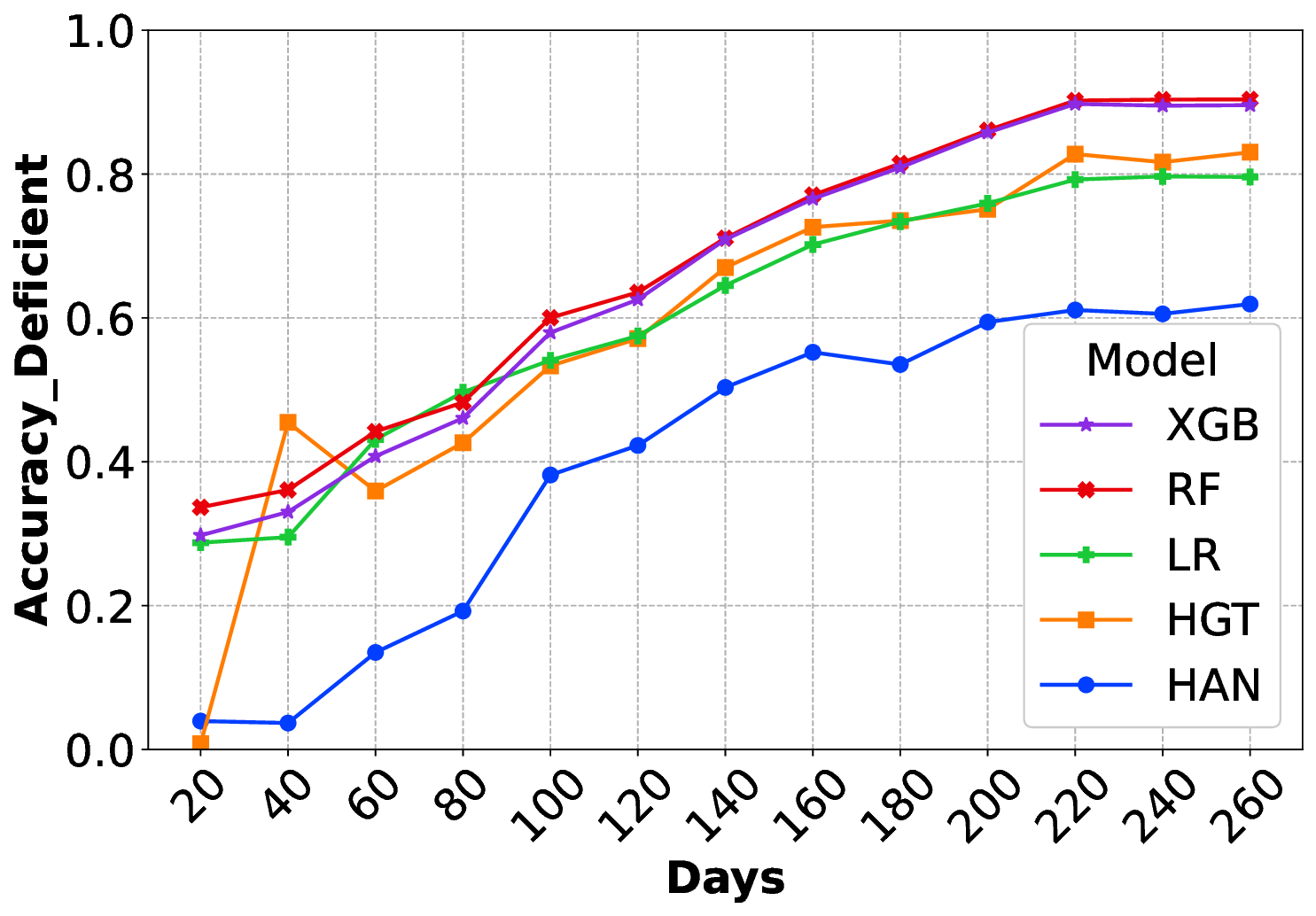}
        \\ \small (b)
    \end{minipage}

    \vspace{0.5cm}

    \begin{minipage}{0.48\textwidth}
        \centering
        \includegraphics[width=\linewidth]{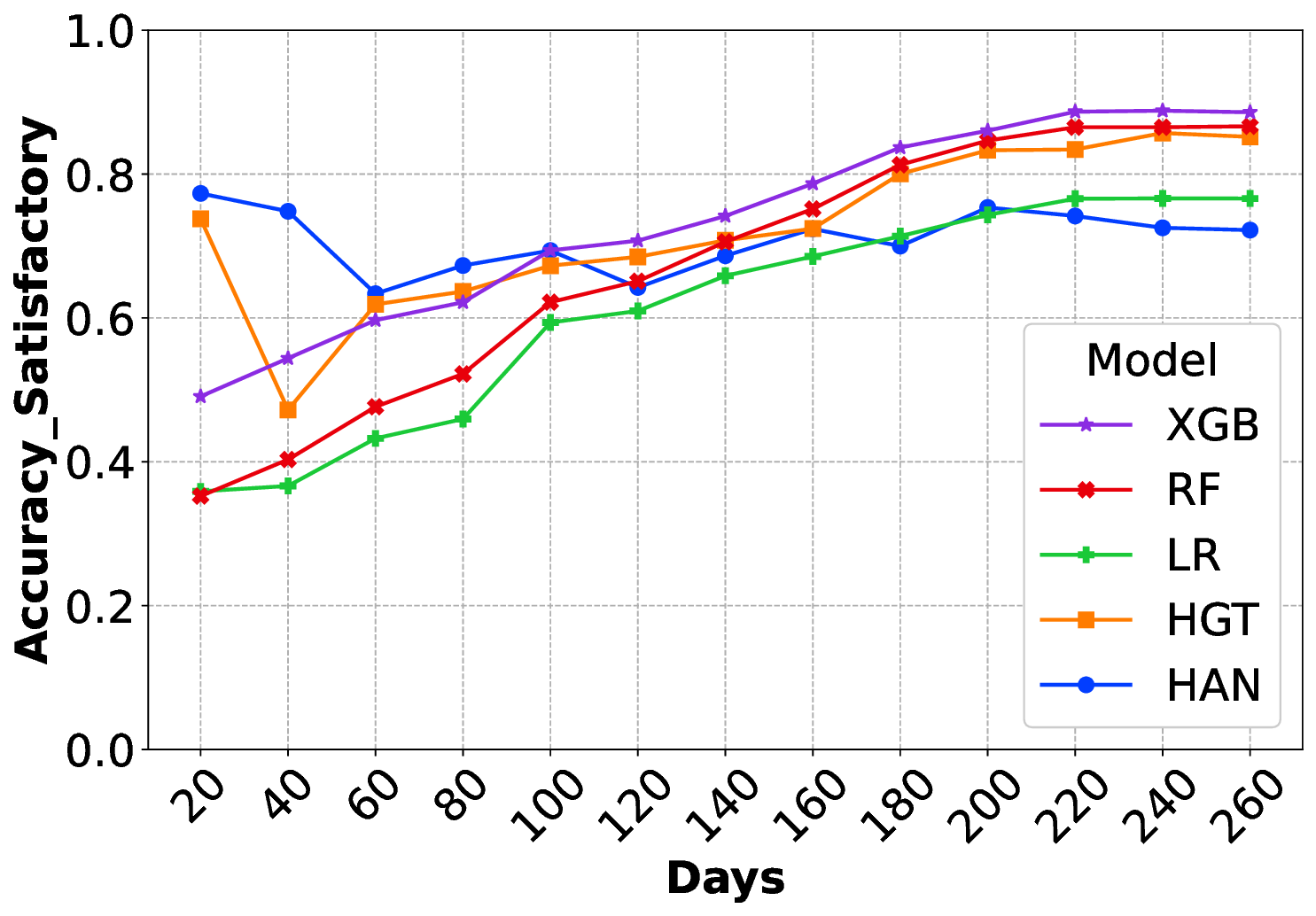}
        \\ \small (c)
    \end{minipage}
    \hfill
    \begin{minipage}{0.48\textwidth}
        \centering
        \includegraphics[width=\linewidth]{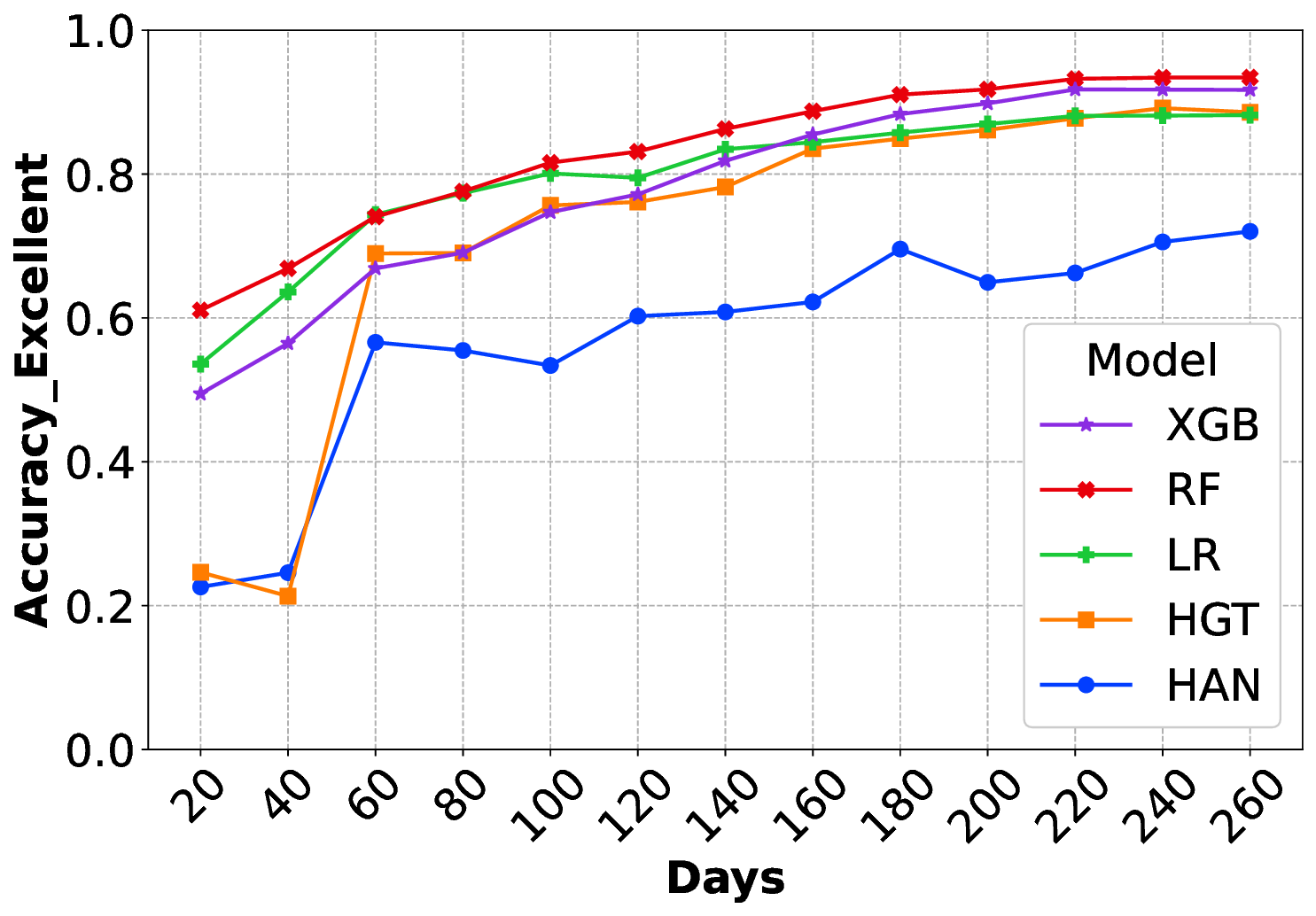}
        \\ \small (d)
    \end{minipage}

    \caption{\centering Comparison of class-wise accuracy performance across checkpoints for the four classes (inadequate, deficient, satisfactory, excellent).}
    \label{Experiment 1: accuracy per class}
\end{figure*}

\begin{table*}[htbp]
\centering
\caption{\textbf{Class-wise performance evaluation – Accuracy}}
\label{tab:exp1_accuracy}
\setlength{\tabcolsep}{3pt}

\resizebox{\textwidth}{!}{%
\begin{tabular}{|l|*{13}{c|}}
\hline
& \multicolumn{13}{c|}{\textbf{Days}} \\ \cline{1-14}

Class/Model & 20 & 40 & 60 & 80 & 100 & 120 & 140 & 160 & 180 & 200 & 220 & 240 & 260 \\
\hline

\textbf{Inadequate} &  &  &  &  &  &  &  &  &  &  &  &  &  \\
XGB & 0.569 & 0.626 & 0.786 & 0.814 & 0.823 & 0.892 & 0.906 & 0.940 & \textbf{0.948} & \textbf{0.953} & \textbf{0.970} & \textbf{0.970} & \textbf{0.971} \\
RF & 0.650 & 0.708 & \textbf{0.844} & \textbf{0.846} & \textbf{0.838} & \textbf{0.906} & \textbf{0.917} & \textbf{0.941} & 0.947 & 0.952 & 0.963 & 0.967 & 0.968 \\
LR & \textbf{0.657} & \textbf{0.710} & 0.792 & 0.809 & 0.813 & 0.876 & 0.878 & 0.904 & 0.910 & 0.912 & 0.942 & 0.944 & 0.945 \\
HGT & 0.268 & 0.529 & 0.671 & 0.708 & 0.705 & 0.828 & 0.813 & 0.838 & 0.858 & 0.872 & 0.933 & 0.925 & 0.934 \\
HAN & 0.472 & 0.620 & 0.719 & 0.765 & 0.776 & 0.829 & 0.858 & 0.861 & 0.847 & 0.827 & 0.853 & 0.899 & 0.876 \\
\hline

\textbf{Deficient} &  &  &  &  &  &  &  &  &  &  &  &  &  \\
XGB & 0.298 & 0.331 & 0.408 & 0.461 & 0.580 & 0.626 & 0.710 & 0.766 & 0.810 & 0.858 & 0.898 & 0.896 & 0.896 \\
RF & \textbf{0.337} & \textbf{0.361} & \textbf{0.442} & 0.483 & \textbf{0.601} & \textbf{0.636} & \textbf{0.711} & \textbf{0.771} & \textbf{0.815} & \textbf{0.861} & \textbf{0.903} & \textbf{0.904} & \textbf{0.904} \\
LR & 0.288 & 0.296 & 0.432 & \textbf{0.497} & 0.542 & 0.576 & 0.646 & 0.702 & 0.734 & 0.760 & 0.793 & 0.797 & 0.796 \\
HGT & 0.049 & 0.227 & 0.381 & 0.408 & 0.541 & 0.576 & 0.654 & 0.711 & 0.762 & 0.788 & 0.820 & 0.818 & 0.829 \\
HAN & 0.040 & 0.037 & 0.135 & 0.193 & 0.382 & 0.423 & 0.504 & 0.553 & 0.536 & 0.595 & 0.612 & 0.606 & 0.620 \\
\hline

\textbf{Satisfactory} &  &  &  &  &  &  &  &  &  &  &  &  &  \\
XGB & 0.491 & 0.544 & 0.597 & 0.622 & \textbf{0.694} & \textbf{0.708} & \textbf{0.742} & \textbf{0.787} & \textbf{0.837} & \textbf{0.861} & \textbf{0.887} & \textbf{0.889} & \textbf{0.886} \\
RF & 0.353 & 0.404 & 0.477 & 0.523 & 0.622 & 0.652 & 0.706 & 0.752 & 0.813 & 0.847 & 0.866 & 0.866 & 0.867 \\
LR & 0.359 & 0.367 & 0.433 & 0.460 & 0.594 & 0.610 & 0.659 & 0.686 & 0.714 & 0.744 & 0.766 & 0.767 & 0.767 \\
HGT & 0.719 & 0.615 & 0.616 & 0.644 & 0.678 & 0.678 & 0.700 & 0.742 & 0.787 & 0.810 & 0.836 & 0.852 & 0.852 \\
HAN & \textbf{0.774} & \textbf{0.749} & \textbf{0.634} & \textbf{0.673} & \textbf{0.694} & 0.643 & 0.687 & 0.724 & 0.700 & 0.754 & 0.742 & 0.726 & 0.723 \\

\hline

\textbf{Excellent} &  &  &  &  &  &  &  &  &  &  &  &  &  \\
XGB & 0.495 & 0.565 & 0.669 & 0.691 & 0.748 & 0.772 & 0.819 & 0.855 & 0.884 & 0.899 & 0.918 & 0.918 & 0.918 \\
RF & \textbf{0.611} & \textbf{0.669} & 0.741 & \textbf{0.776} & \textbf{0.816} & \textbf{0.832} & \textbf{0.863} & \textbf{0.888} & \textbf{0.911} & \textbf{0.918} & \textbf{0.933} & \textbf{0.935} & \textbf{0.935} \\
LR & 0.536 & 0.637 & \textbf{0.744} & 0.774 & 0.801 & 0.795 & 0.835 & 0.845 & 0.858 & 0.870 & 0.881 & 0.882 & 0.883 \\
HGT & 0.234 & 0.556 & 0.674 & 0.686 & 0.751 & 0.770 & 0.820 & 0.855 & 0.779 & 0.894 & 0.888 & 0.886 & 0.877 \\
HAN & 0.226 & 0.246 & 0.567 & 0.555 & 0.534 & 0.603 & 0.609 & 0.623 & 0.696 & 0.650 & 0.663 & 0.706 & 0.721 \\

\hline
\end{tabular}
}
\end{table*}

\begin{figure*}[t!]
    \centering
    \begin{minipage}{0.48\textwidth}
        \centering
        \includegraphics[width=\linewidth]{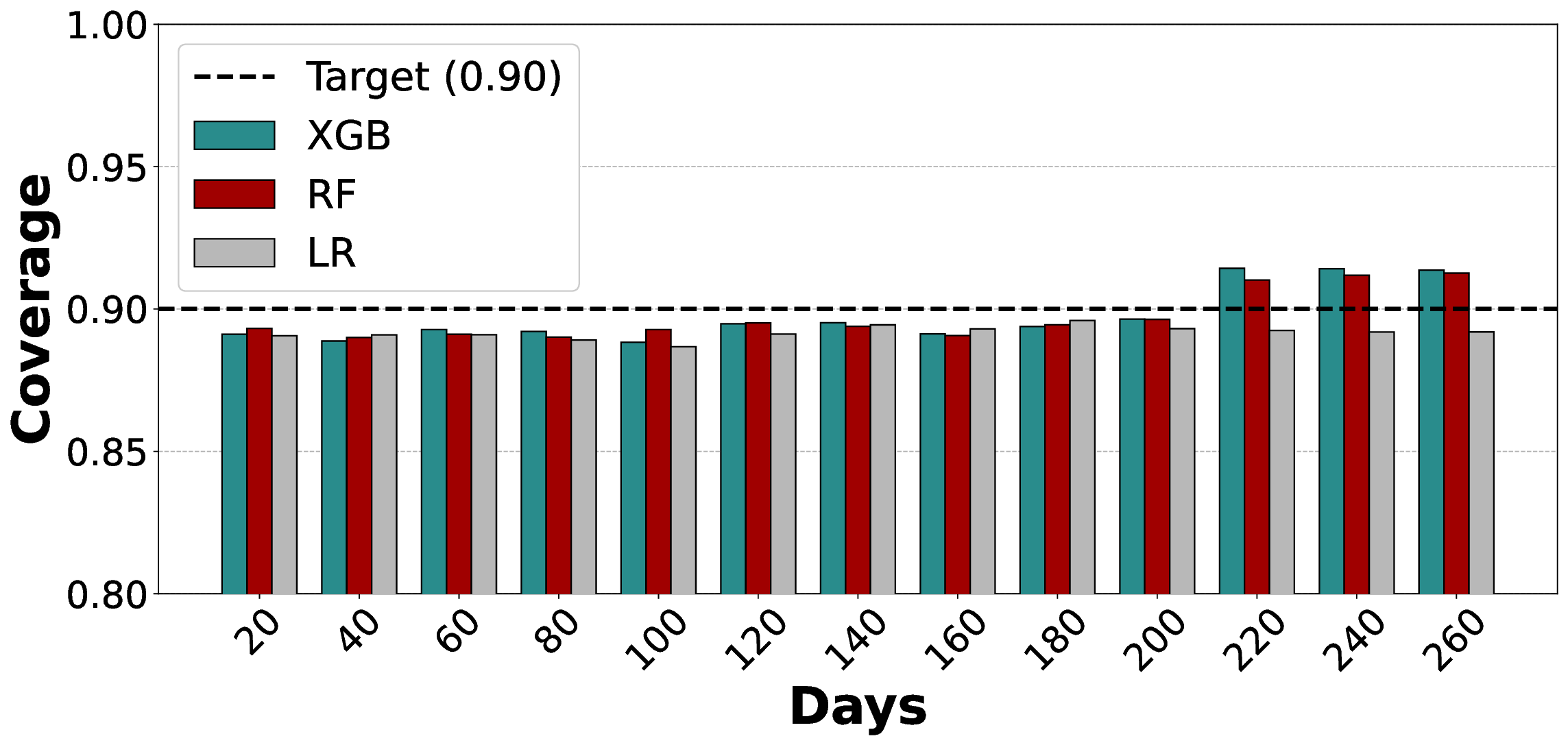}
        \\ \small (a) $\alpha$ = 0.1
    \end{minipage}
    \hfill
    \begin{minipage}{0.48\textwidth}
        \centering
        \includegraphics[width=\linewidth]{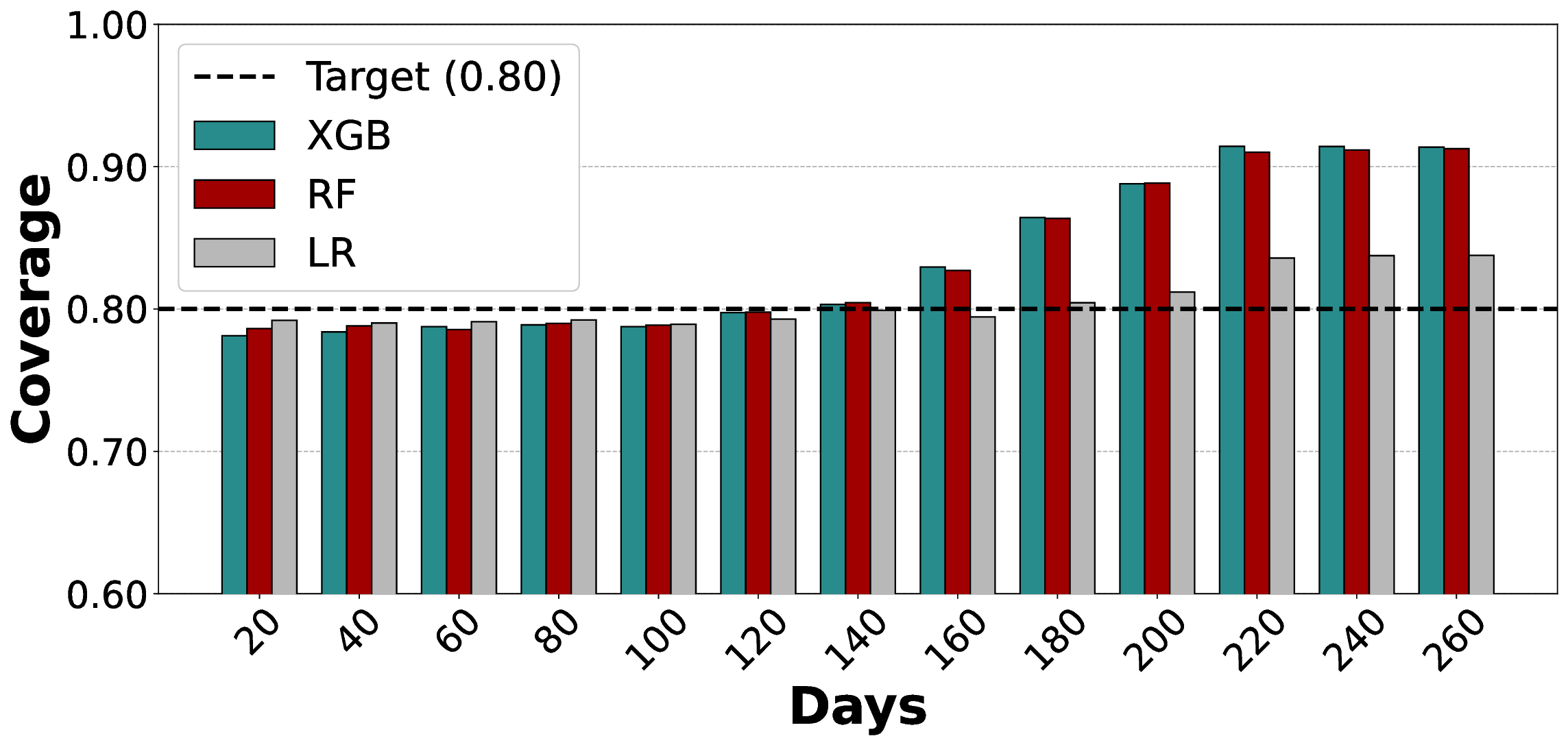}
        \\ \small (b) $\alpha$ = 0.2
    \end{minipage}

    \caption{\centering Classical CP average coverage over time without post-hoc calibration.}
    \label{fig:C_CP_none_AvgCoverage}
\end{figure*}

In this experiment, we also evaluate class-wise performance through F1-scores (Figure \ref{Experiment 1:f1_classwise_per_model} and Table \ref{tab:exp1f1}) and accuracy values (Figure \ref{Experiment 1: accuracy per class} and Table \ref{tab:exp1_accuracy}). Across all models and classes, both metrics increase consistently as the observation window expands. This trend confirms that the incorporation of cumulative temporal information, facilitated by a longer sequence of partial grades, significantly enhances predictive performance.

Table \ref{tab:exp1f1} details the class-wise F1-scores for each model, with the best-performing results for each class and checkpoint highlighted in bold. Table \ref{tab:exp1_accuracy} presents the corresponding accuracy results. For all four classes, the XGB, RF, and LR models demonstrate superior performance and rapid convergence across both metrics.

Students classified as Inadequate or Deficient are identified as students at academic risk requiring early intervention. Given the critical nature of early identification, we observed that F1-scores for the Inadequate class increased steadily, reaching approximately 0.65 by day 40 (15\% of semester completion), 0.82 by day 80, and surpassing 0.90 by day 140. Accuracy followed a comparable trajectory, exceeding 0.70 at day 40, rising to 0.81 at day 80, and approaching 0.90 by day 140. The consistency between F1 and accuracy scores underscores the robustness of these models across evaluation checkpoints.

The Deficient class presents a more challenging prediction task due to its intermediate nature between satisfactory performance and severe under-performance. At early checkpoints (up to 60 days), both F1-scores and accuracy remain modest across all models; however, XGB, RF, and LR again emerge as the strongest performers. Their F1-scores reach 0.75 with 0.71 accuracy at 140 days, with accuracy further improving toward 0.90 at later checkpoints. For the Satisfactory and Excellent classes, performance gains are also observed as the number of checkpoints increases, though these improvements are generally more gradual. 
HGT exhibits a slight performance drop between 20 and 40 days for the Satisfactory and Excellent classes. This temporary decrease may be attributed to initial gradient instability and noisy edge aggregation within HGT's relation-specific attention mechanism as temporal interaction density begins to scale, prior to stabilizing over longer time horizons.

The combination of high singleton rates and low average set sizes observed for the top three models (XGB, RF, and LR) in Figure \ref{fig:CP_none_SRate_AVGsetSize} suggests that these models produce increasingly confident predictions. This pattern reflects a significant reduction in predictive uncertainty over time, as conformal sets converge toward singleton outputs for the majority of samples. This behavior is particularly valuable for early academic intervention, as it identifies models capable of generating low-ambiguity predictions at earlier stages, thereby enabling timely, data-driven decisions to support at-risk students.

While the DL models (HAN and HGT) are competitive in specific instances, XGB, RF, and LR remain the most stable and consistent. Consequently, these three models are selected for the subsequent experiments in this study.

\begin{figure*}[htbp]
    \centering
    \includegraphics[width=\textwidth]{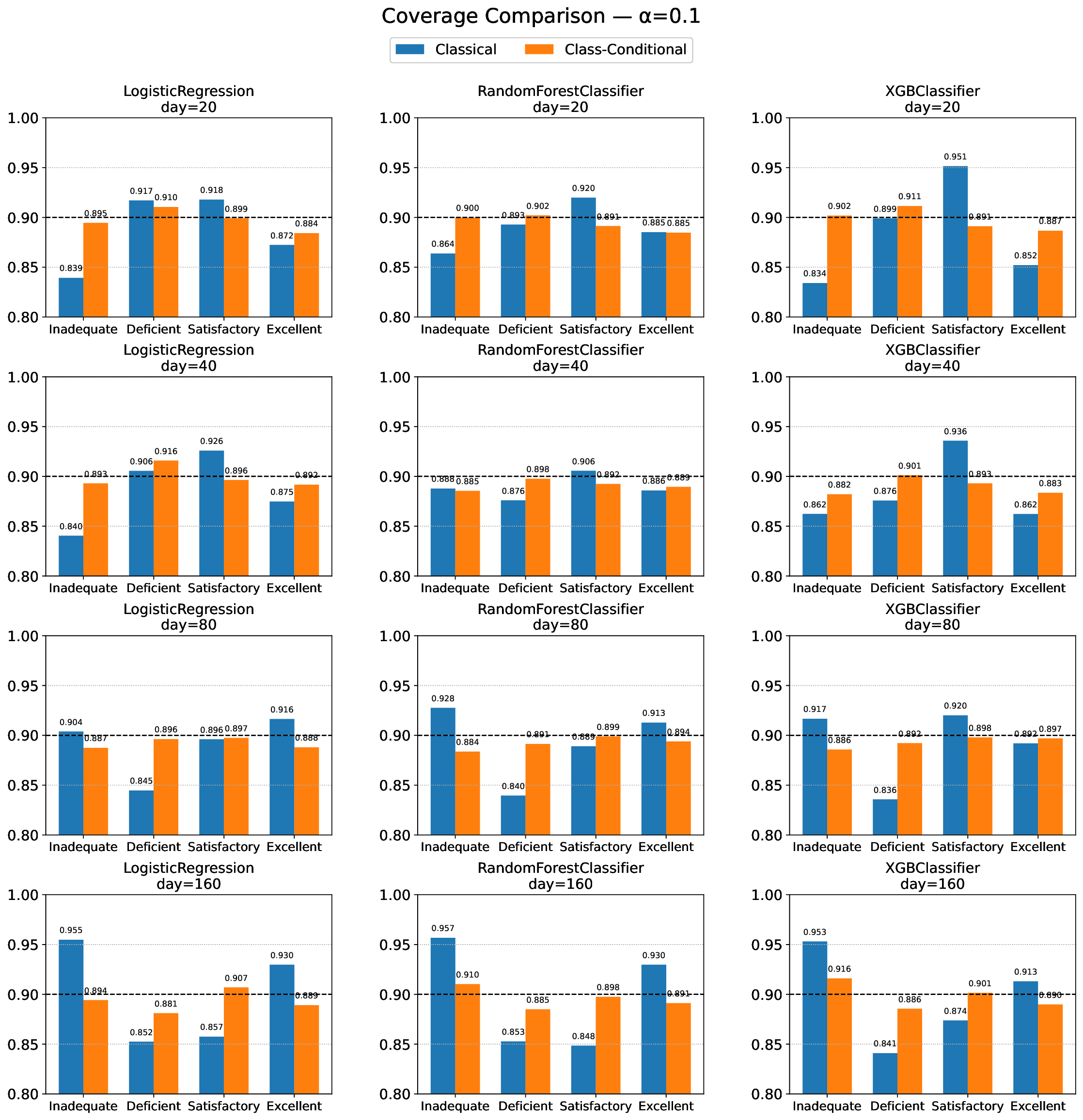}
   \caption{Class-wise coverage comparison between Classical and Class-Conditional CP ($\alpha=0.1$). Dashed line indicates $1-\alpha=0.9$.}
    \label{fig:comparison_coverage1}
\end{figure*}


\begin{figure*}[htbp]
    \centering
    \includegraphics[width=\textwidth]{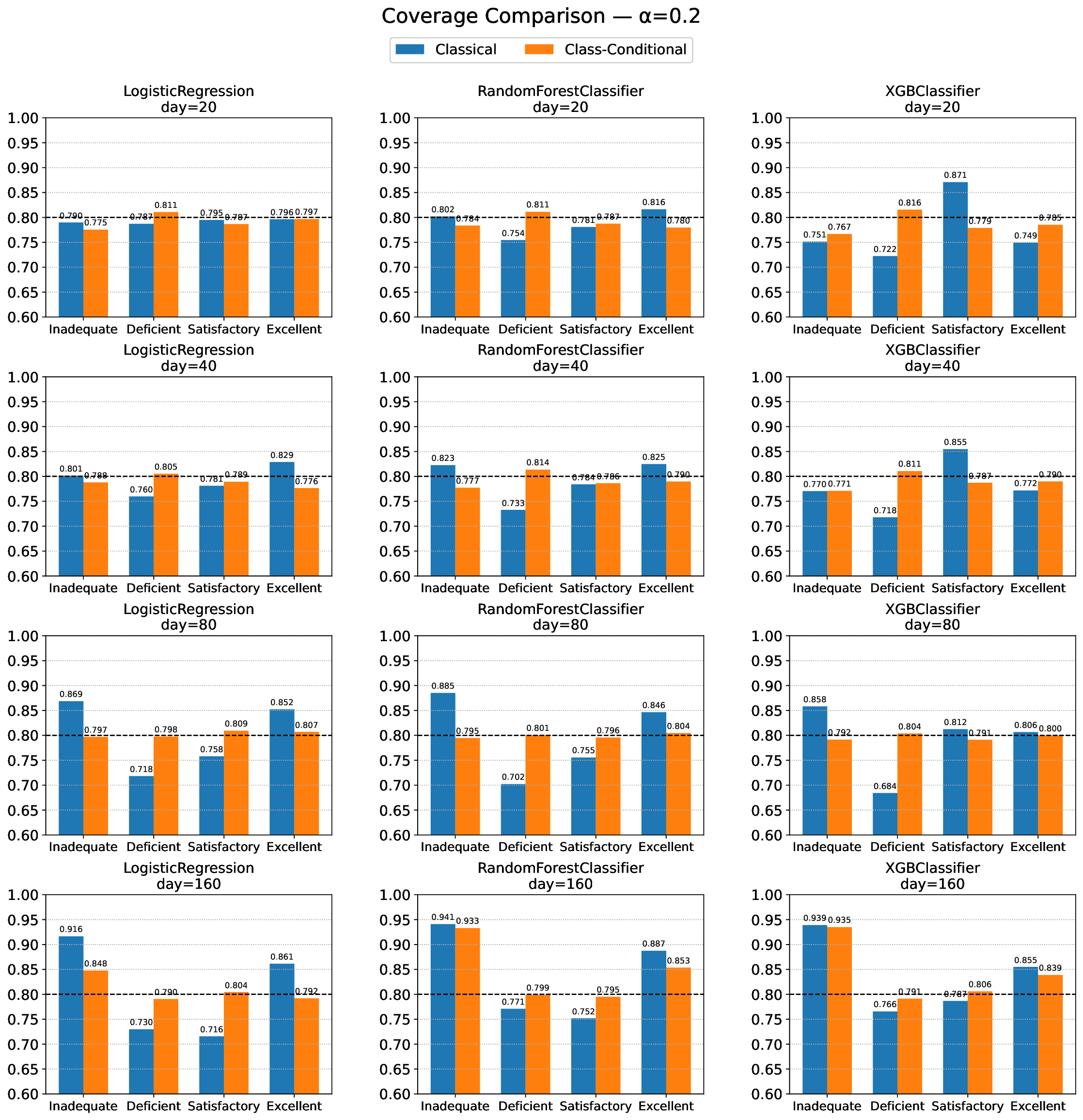}
    \caption{Class-wise coverage comparison between Classical and Class-Conditional CP ($\alpha=0.2$). Dashed line indicates $1-\alpha=0.8$.}
    \label{fig:comparison_coverage2}
\end{figure*}

\subsection{Experiment 2: Conformal Prediction (CP)}
The second experiment evaluates the coverage performance of classical and class-conditional Conformal Prediction (CP). Both methods are evaluated without post-hoc probability calibration, i.e. Uncalibrated Baseline ("None"), for two user-defined error rates, $\alpha=0.1$ and $\alpha=0.2$.
We set $\alpha = 0.1$, following the empirical convention in \cite{Angelopoulos2023,angelCP_classconditional}. We additionally evaluated $\alpha = 0.2$ to examine the efficiency gains, such as smaller set sizes and higher singleton rates, achieved when a slightly higher error tolerance is acceptable.
Figure \ref{fig:C_CP_none_AvgCoverage} illustrates the average coverage results for classical CP across all temporal checkpoints for the XGB, RF, and LR models. 
Overall, the empirical coverage closely matches the nominal target coverage ($1-\alpha$).
 Specifically, for $\alpha = 0.1$, the minimum coverage of 88.67\% is obtained by the LR model at day 100. For $\alpha = 0.2$, the minimum coverage of 78.12\% occurs with the XGB model at day 20. We also observe that coverage generally improves as the semester progresses, a trend that is more pronounced for $\alpha = 0.2$. While classical CP maintains strong average coverage, its per-class coverage is less consistent. For educational interventions, it is critical that the model provides reliable coverage for each individual class. To address this limitation, we employ class-conditional CP, which provides theoretical coverage guarantees per class.

Figure~\ref{fig:comparison_coverage1} presents the coverage comparison for $\alpha=0.1$ at four key checkpoints: 20, 40, 80, and 160 days. We focus on the early checkpoints and on the Inadequate and Deficient classes because limited assessment information is available during the initial phase of the semester and these students represent the population most in need of timely intervention.

\begin{figure*}[t]
    \centering
    \begin{minipage}{0.48\textwidth}
        \centering
        \includegraphics[width=\linewidth]{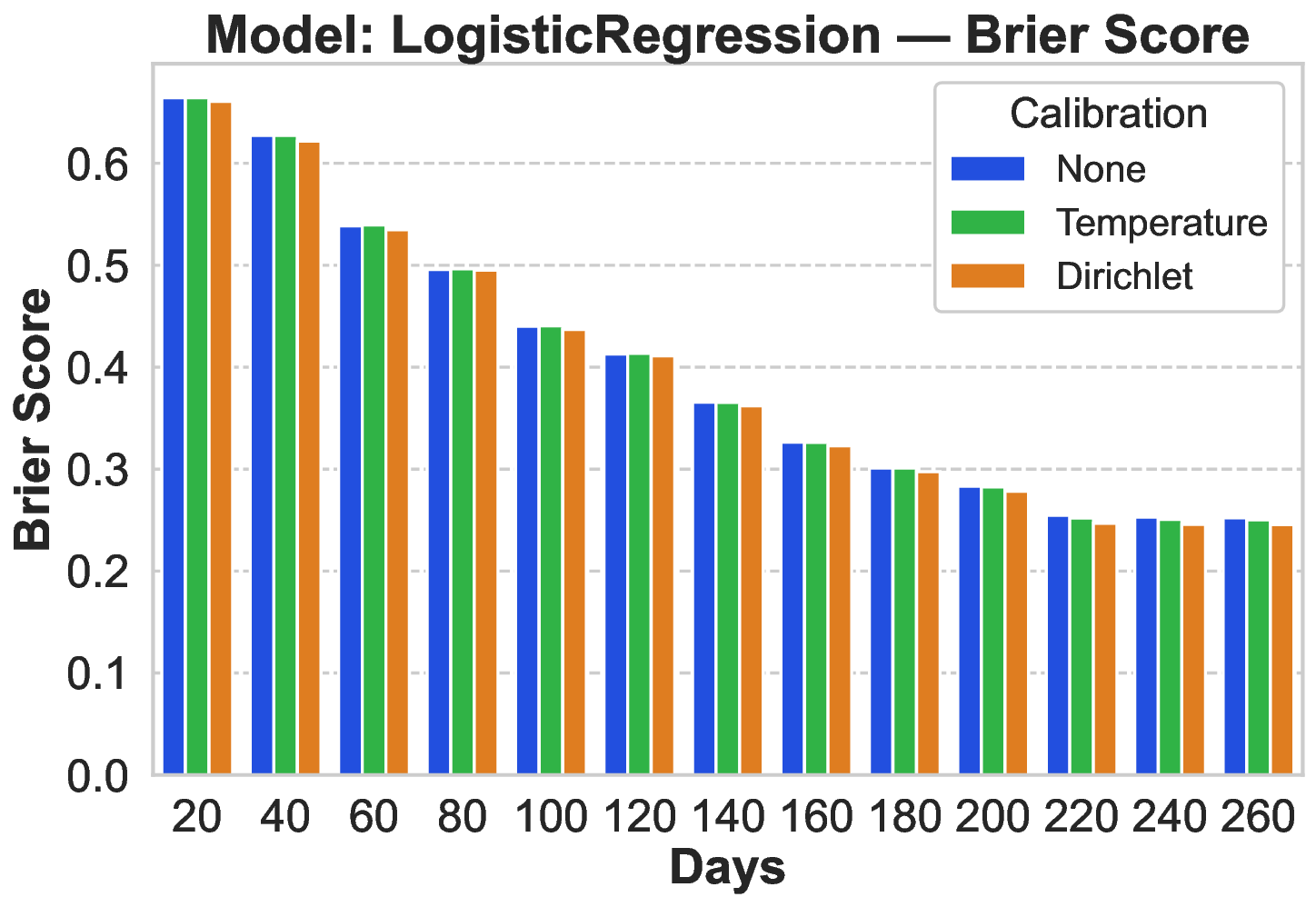}
        \\ \small (a)
    \end{minipage}
    \hfill
    \begin{minipage}{0.48\textwidth}
        \centering
        \includegraphics[width=\linewidth]{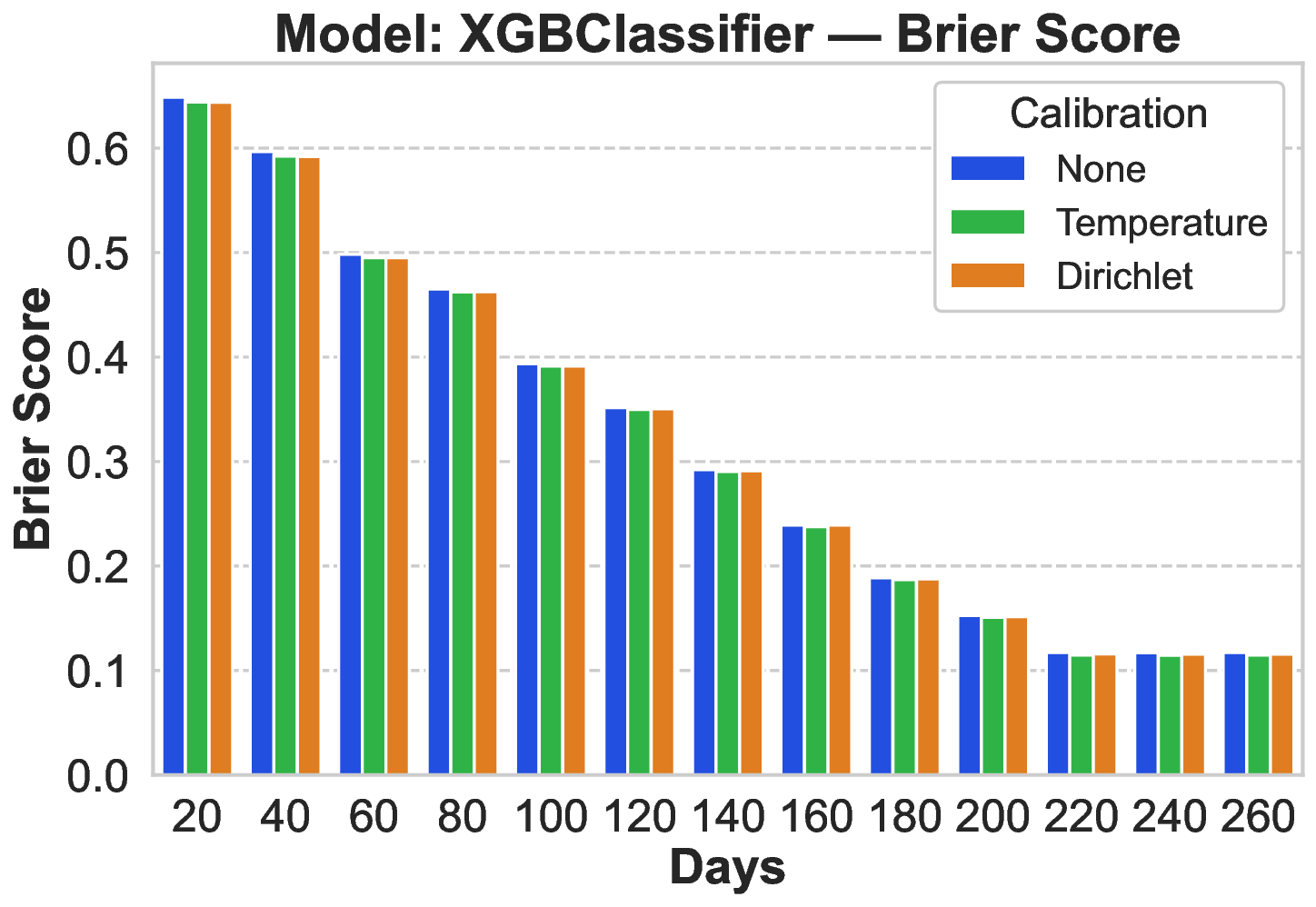}
        \\ \small (b)
    \end{minipage}

    \vspace{0.5cm}

    \begin{minipage}{0.48\textwidth}
        \centering
        \includegraphics[width=\linewidth]{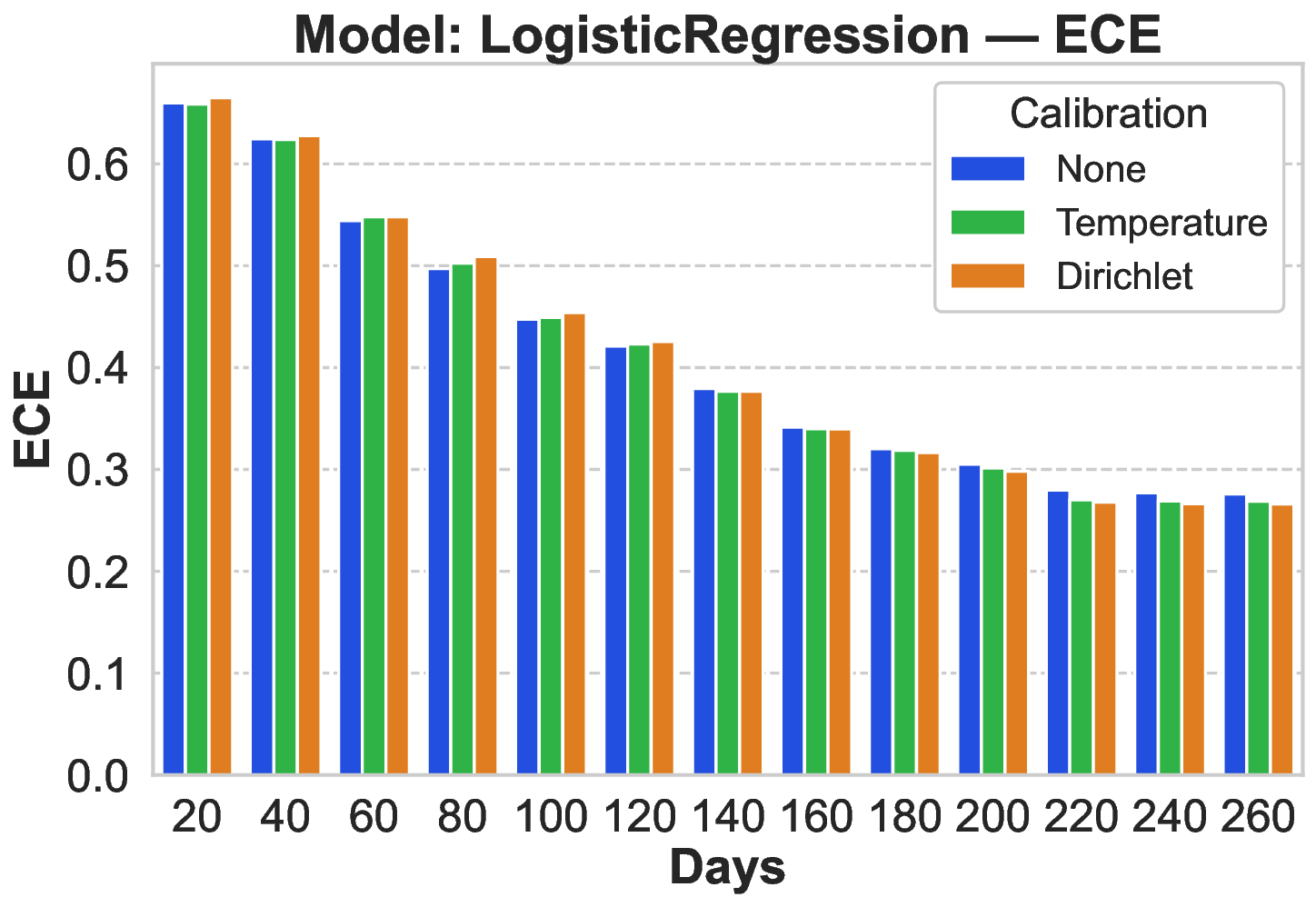}
        \\ \small (c)
    \end{minipage}
    \hfill
    \begin{minipage}{0.48\textwidth}
        \centering
        \includegraphics[width=\linewidth]{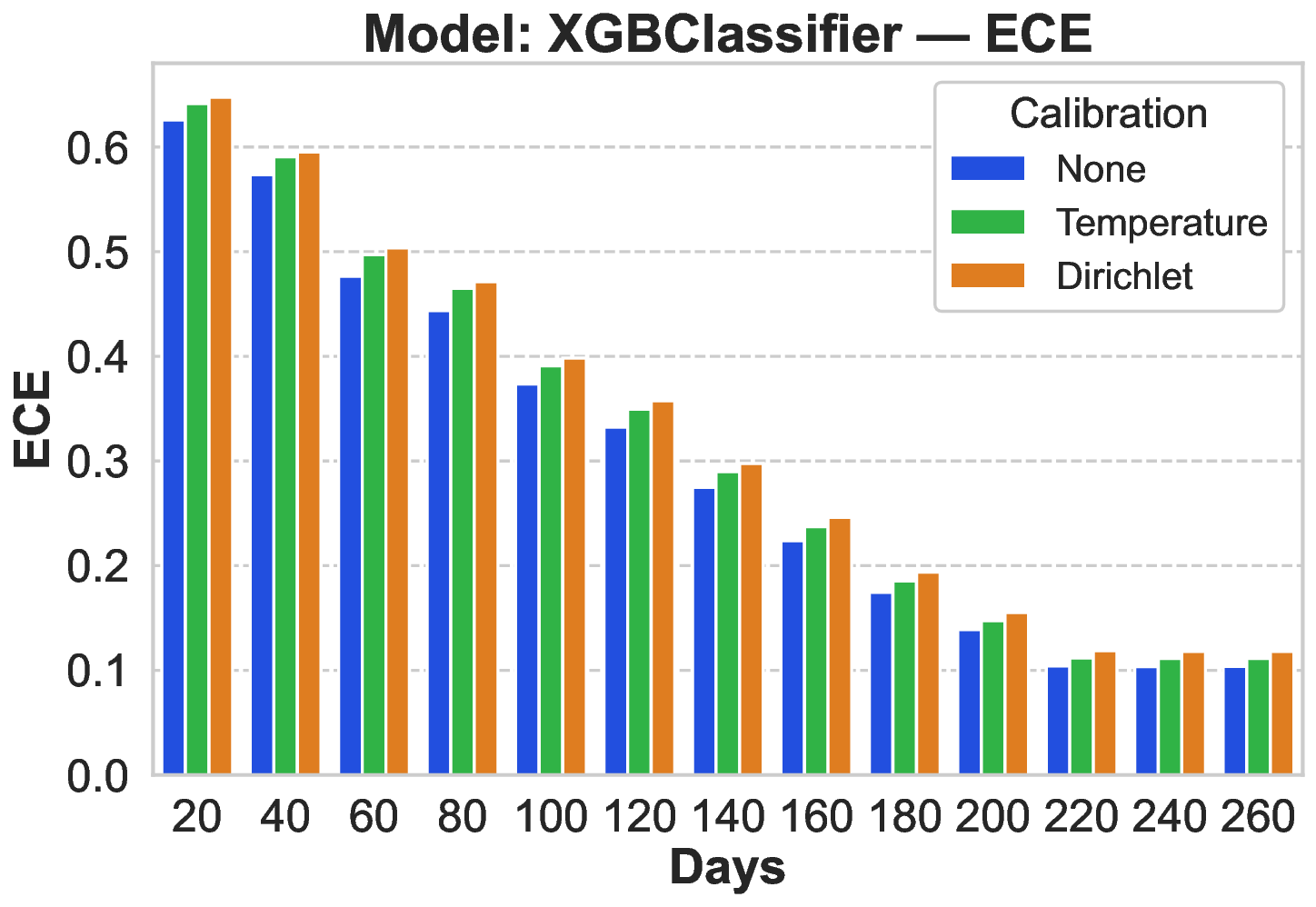}
        \\ \small (d)
    \end{minipage}

    \caption{\centering Calibration evaluation across selected days for LR and XGB models, using Brier score $\downarrow$ and Expected Calibration Error (ECE) $\downarrow$.}
    \label{fig:ECE}
\end{figure*}

At the first two checkpoints (20 and 40 days), corresponding to a target coverage of $1-\alpha = 0.9$, the class-conditional CP approach achieves coverage values that are close to or exceed the target coverage of 90\% across all models for the at-risk categories. This performance is superior to classical CP for the Inadequate class. Furthermore, the tree-based models (RF and XGB) demonstrate better coverage for the Deficient class. At later checkpoints (80 and 160 days), the Deficient and Satisfactory classes achieve improved coverage with the LR and RF models under the class-conditional approach, while the XGB model delivers noticeably higher coverage for the Deficient class.

These results demonstrate that class-conditional CP yields superior per-class coverage, thereby motivating its adoption. Across all three ML models, class-conditional coverage remains at least 88\% for all classes starting from the initial checkpoint. This performance gain is attributable to the application of a separate quantile ($\hat q_j$) for each class $j$. By utilizing class-specific quantiles, the model better accounts for inherent variability and class imbalance, resulting in a more accurate coverage for each class. In contrast, the classical CP framework relies on a global quantile that is influenced by the overall class distribution. Consequently, this can lead to under- or over-coverage for minority or more complex, harder-to-predict classes.

Figure \ref{fig:comparison_coverage2} illustrates the class-wise empirical coverage for $\alpha=0.2$. The coverage values for class-conditional CP are consistently closer to the target level of 80\% across all models, maintaining a minimum of 76.7\% at all checkpoints. Notably, the Deficient and Satisfactory classes show improved coverage with class-conditional CP compared to the classical approach during both early and late stages of the semester, with the exception of the XGB model in certain instances. These results suggest that conditioning CP on class labels provides a more robust tool for uncertainty control.

Based on the empirical coverage results observed in Figures \ref{fig:comparison_coverage1} and \ref{fig:comparison_coverage2}, class-conditional CP 
demonstrates a superior ability to control coverage for minority classes and academically at-risk categories. Consequently, class-conditional CP is adopted for all subsequent experiments and analyses.

\begin{figure*}[t!]
    \centering
    \begin{minipage}{0.48\textwidth}
        \centering
        \includegraphics[width=\linewidth]{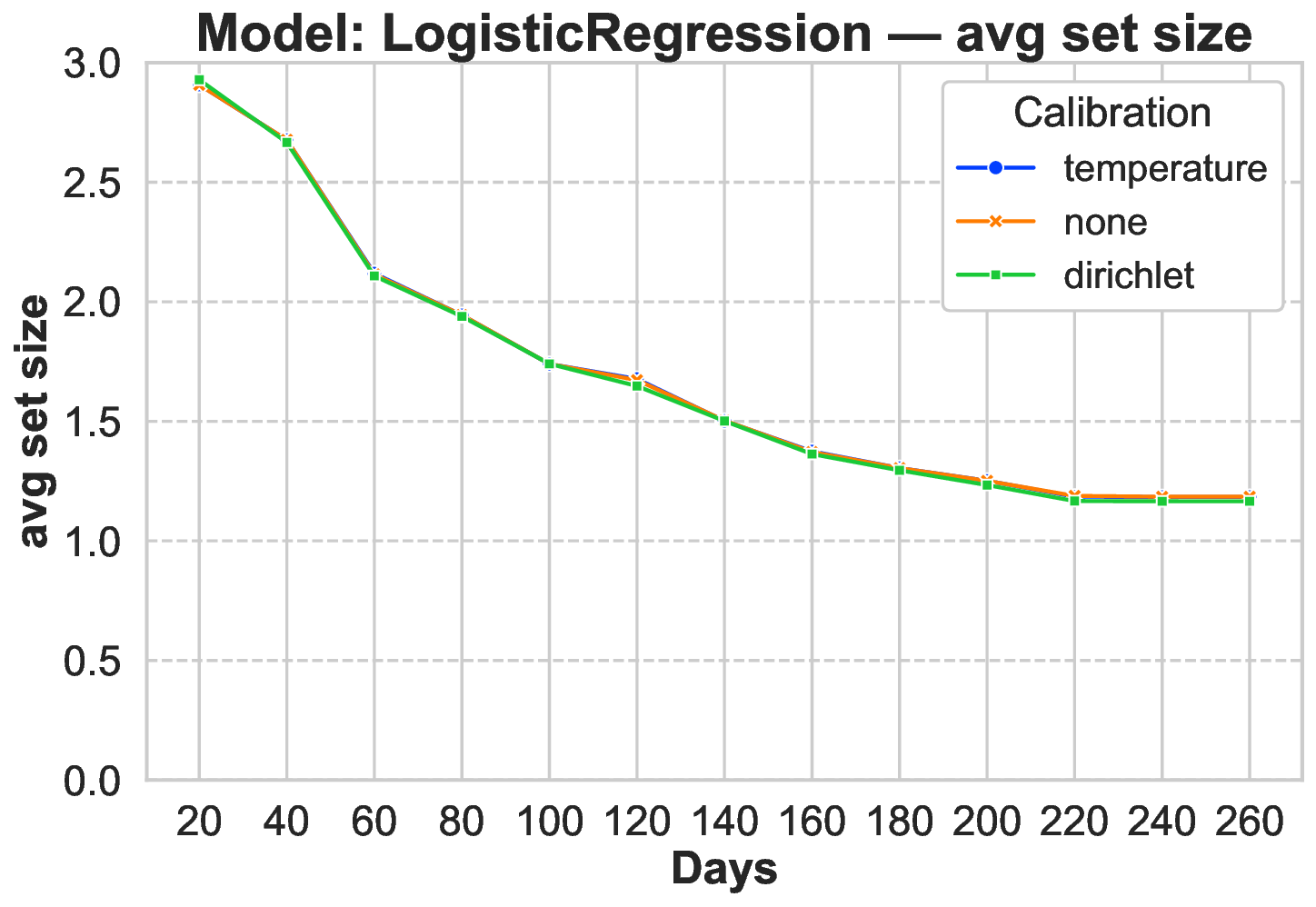}
        \\ \small (a)
    \end{minipage}
    \hfill
    \begin{minipage}{0.48\textwidth}
        \centering
        \includegraphics[width=\linewidth]{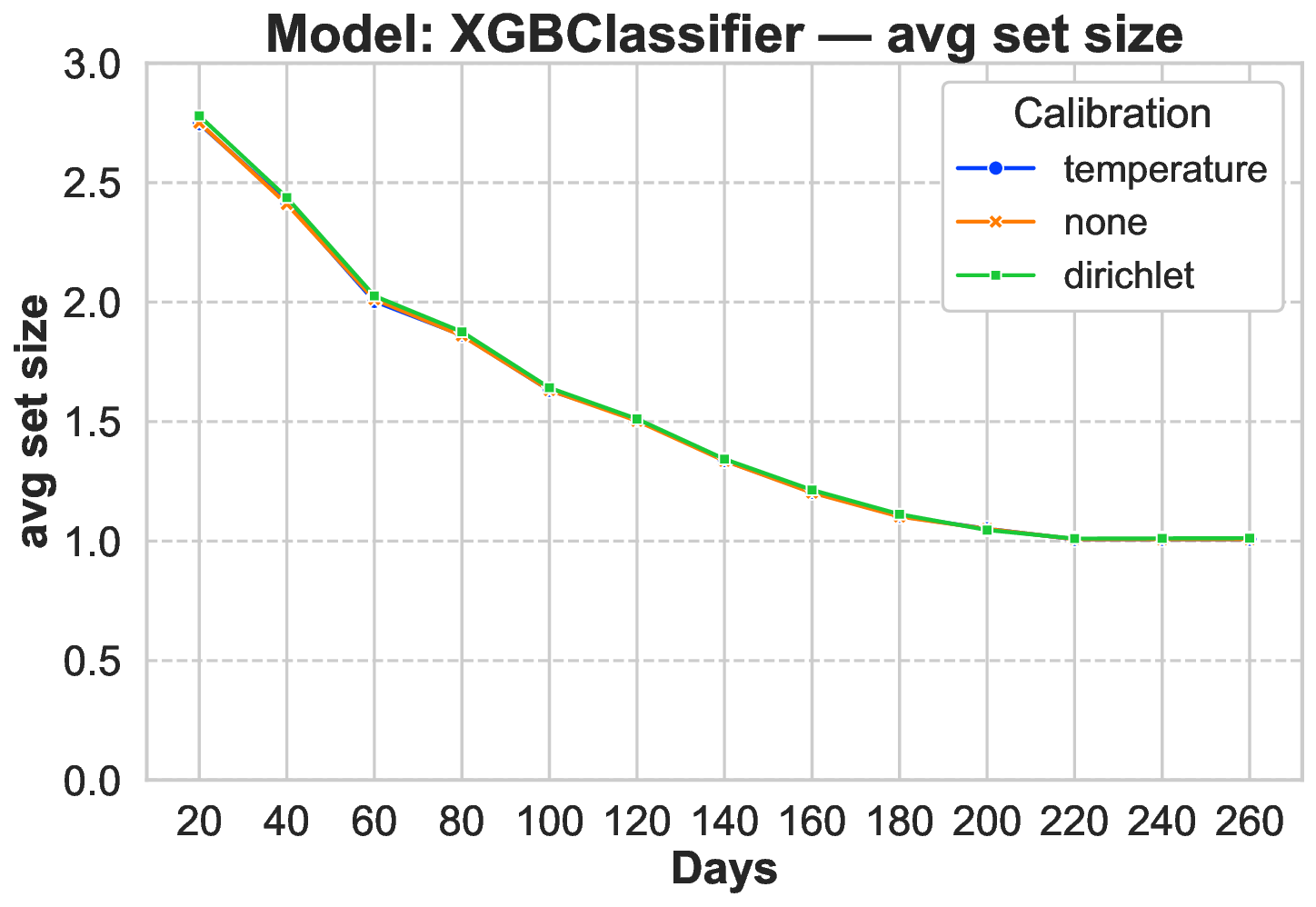}
        \\ \small (b)
    \end{minipage}

    \vspace{0.5cm}

    \begin{minipage}{0.48\textwidth}
        \centering
        \includegraphics[width=\linewidth]{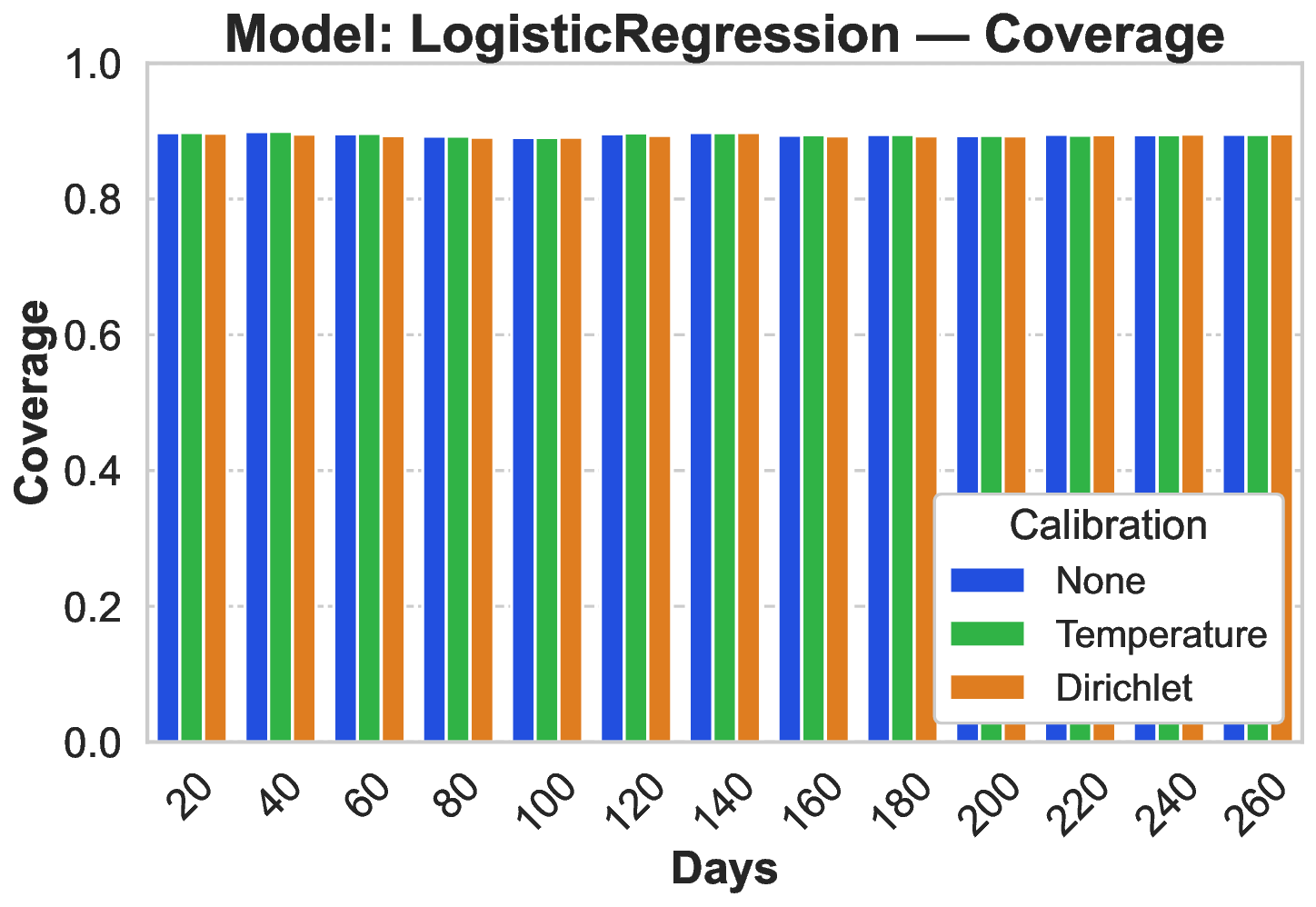}
        \\ \small (c)
    \end{minipage}
    \hfill
    \begin{minipage}{0.48\textwidth}
        \centering
        \includegraphics[width=\linewidth]{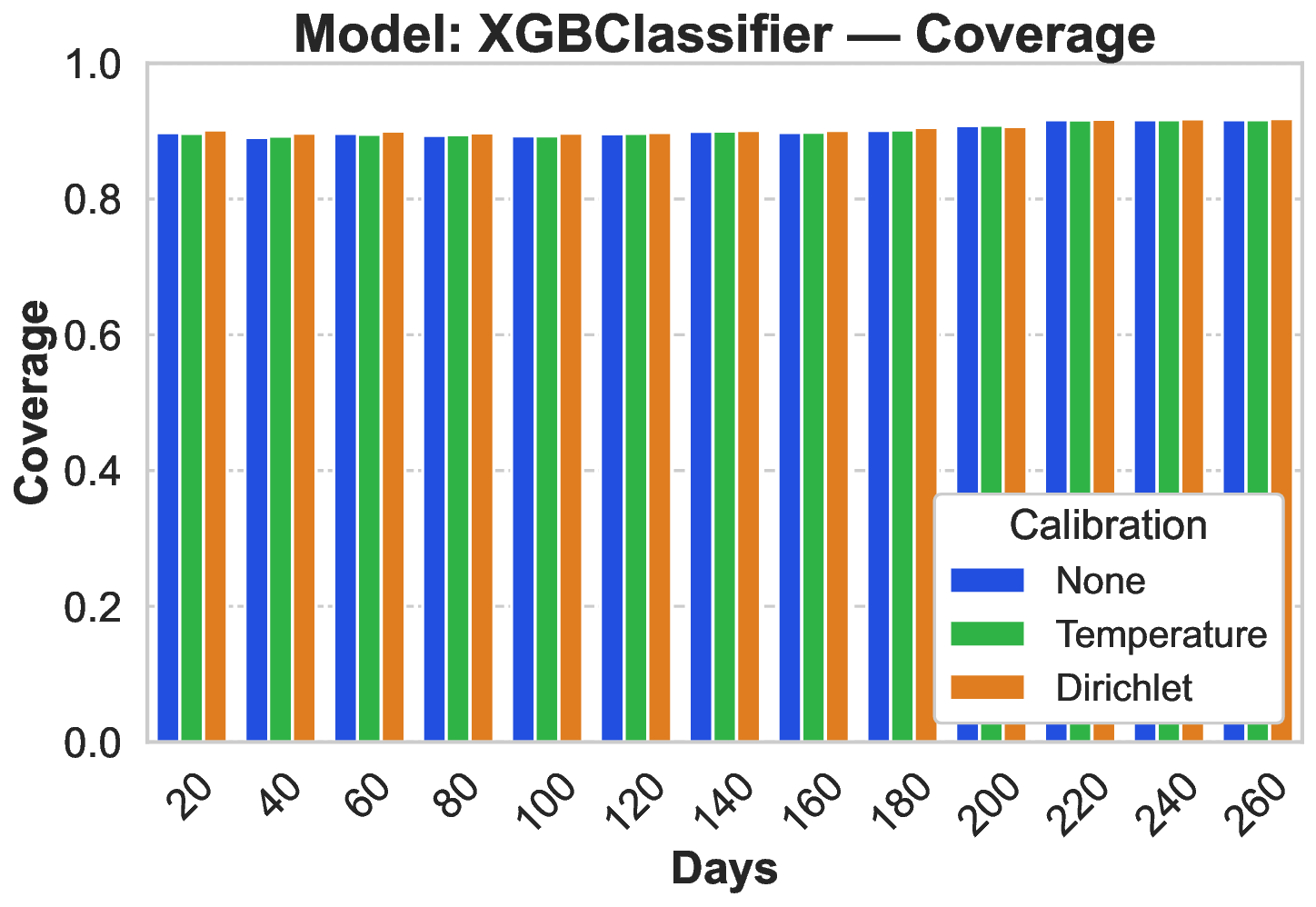}
        \\ \small (d)
    \end{minipage}

    \vspace{0.5cm}

    \begin{minipage}{0.48\textwidth}
        \centering
        \includegraphics[width=\linewidth]{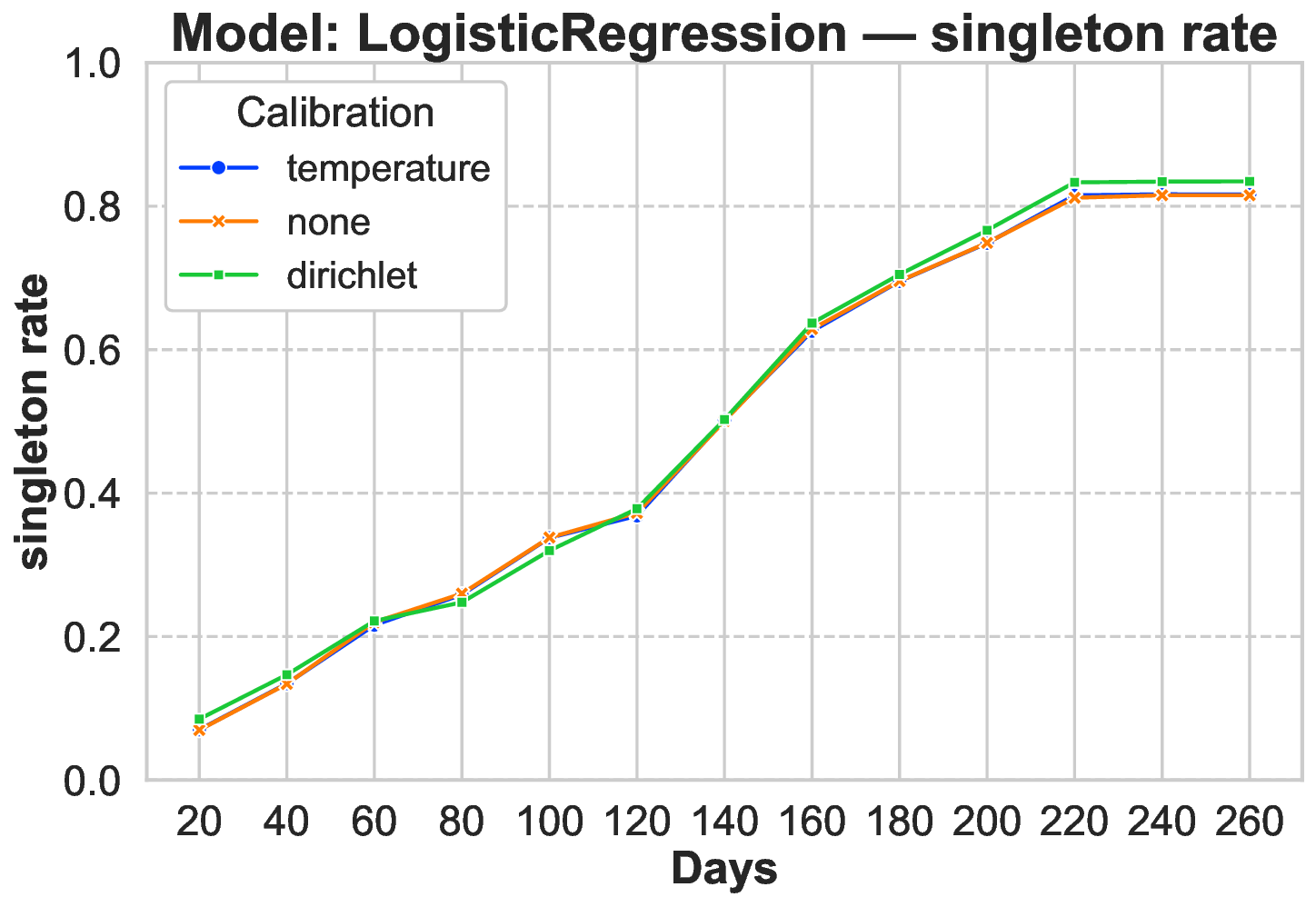}
        \\ \small (e)
    \end{minipage}
    \hfill
    \begin{minipage}{0.48\textwidth}
        \centering
        \includegraphics[width=\linewidth]{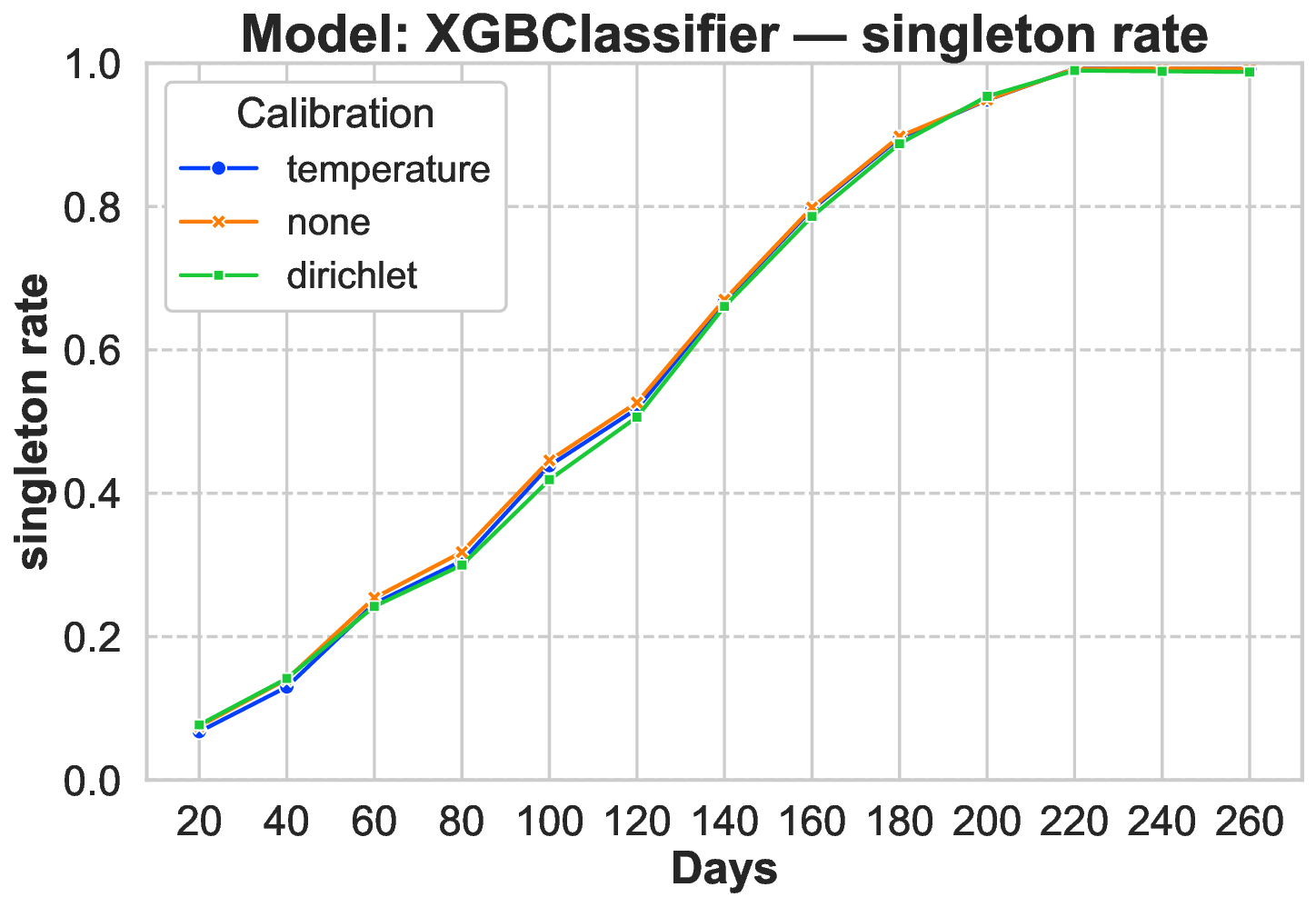}
        \\ \small (f)
    \end{minipage}

    \caption{\centering
        Comparison of calibration behavior over time for LR and XGB models}
    \label{fig:lineplots_calibration_lr_xgb}
\end{figure*}

\subsection{Experiment 3: Post-hoc Temperature/Dirichlet Calibration}

In this experiment, we evaluate class-conditional CP with $\alpha=0.1$, focusing on the LR and XGB models. These models were selected because they were among the top-performing models and provide direct access to uncalibrated logits, which is a prerequisite for applying temperature and Dirichlet calibration, as described in Subsection \ref{subsection:temp/dirichlet}. Figures \ref{fig:ECE} and \ref{fig:lineplots_calibration_lr_xgb} present the results of these post-hoc calibration methods ("None", "Temperature", and "Dirichlet") assessed using probability calibration metrics such as the Brier Score and the Expected Calibration Error (ECE). Furthermore, CP-specific metrics (empirical coverage, average set size, and singleton rate) are represented in Figure \ref{fig:lineplots_calibration_lr_xgb} to evaluate predictive uncertainty and efficiency.

\begin{figure*}[t!]
    \centering
    \begin{minipage}{0.48\textwidth}
        \centering
        \includegraphics[width=\linewidth]{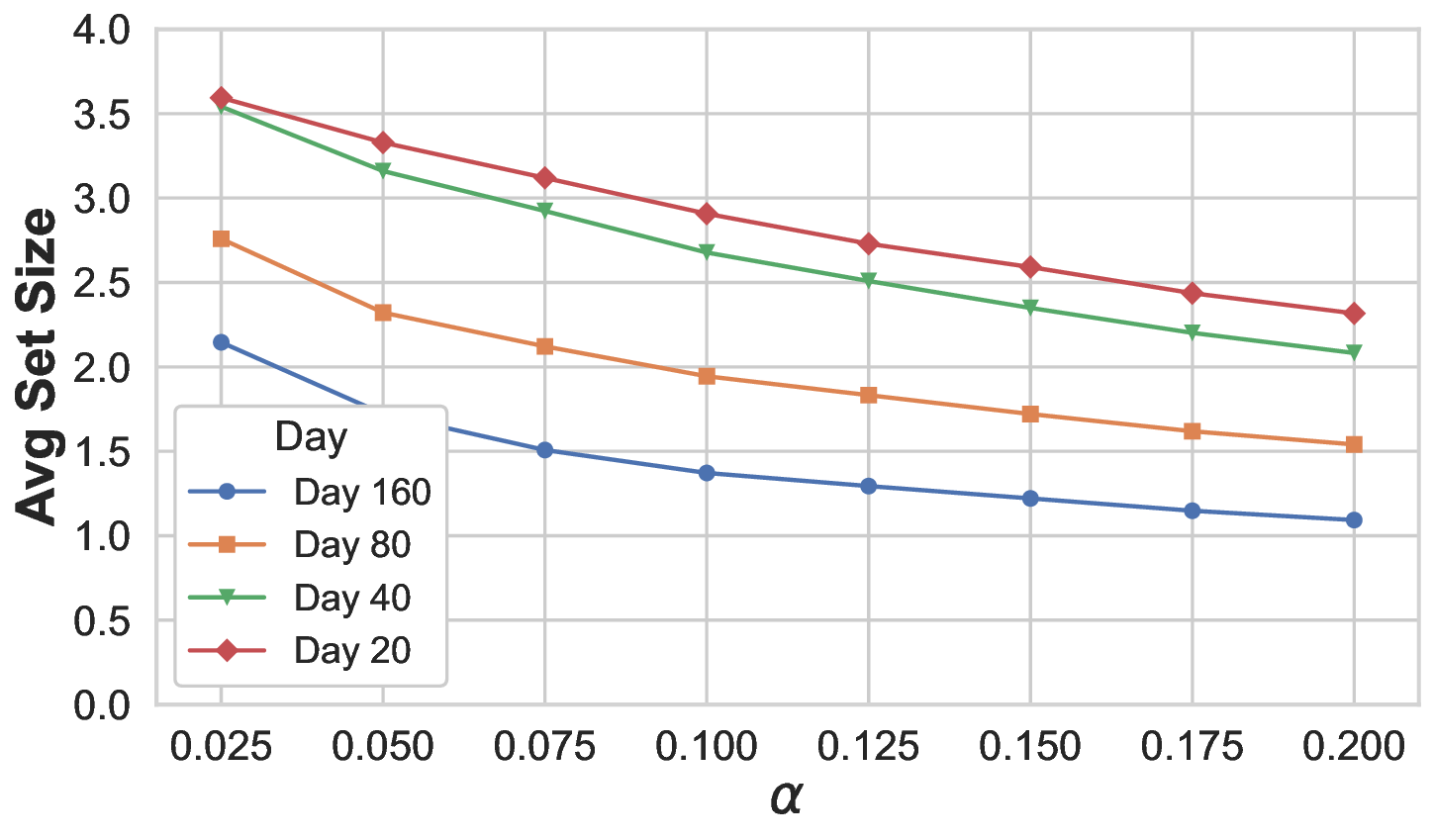}
        \\ \small (a) LR: Avg. Set Size
    \end{minipage}\hfill
    \begin{minipage}{0.48\textwidth}
        \centering
        \includegraphics[width=\linewidth]{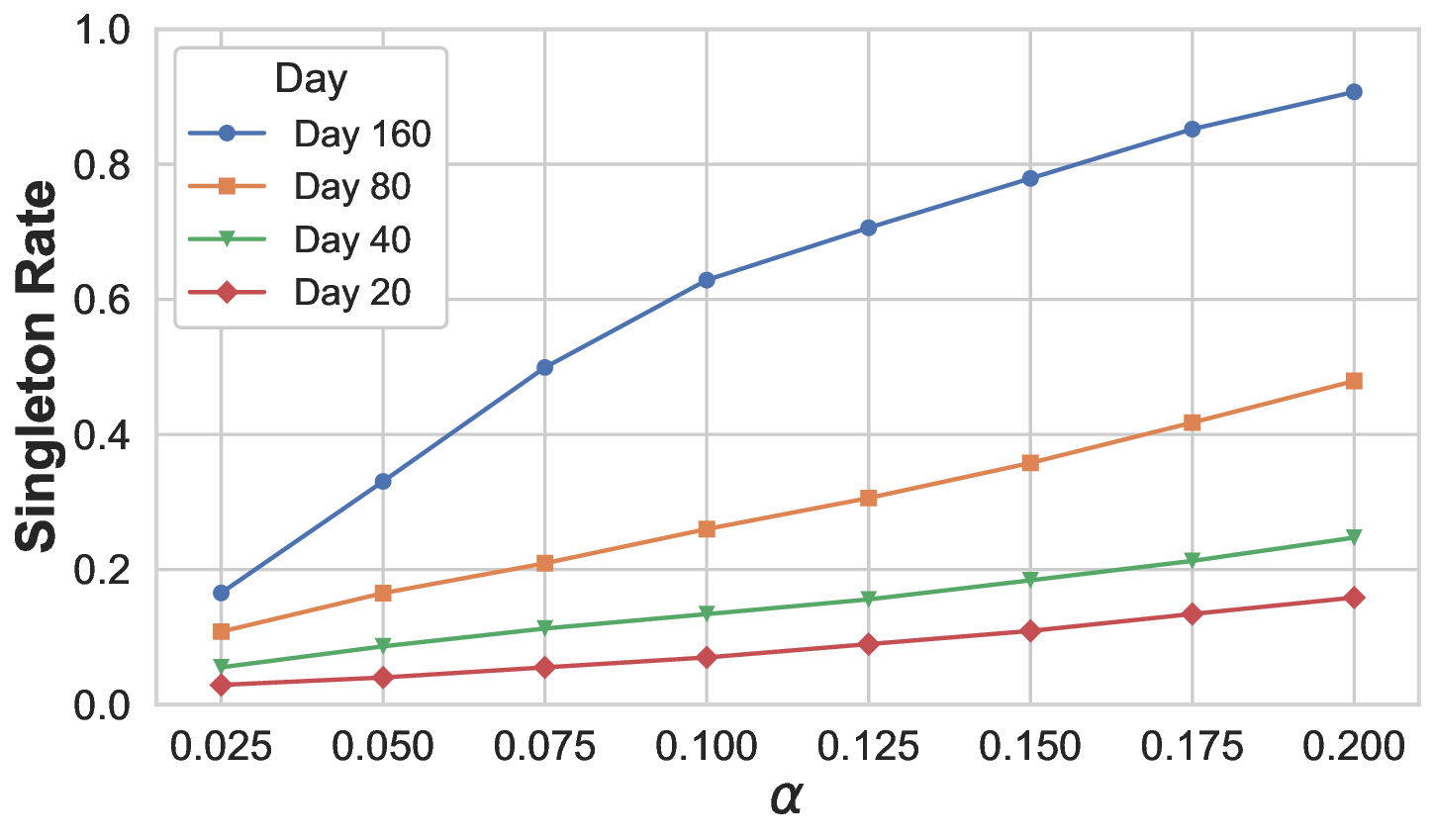}
        \\ \small (b) LR: Singleton Rate
    \end{minipage}

    \medskip

    \begin{minipage}{0.48\textwidth}
        \centering
        \includegraphics[width=\linewidth]{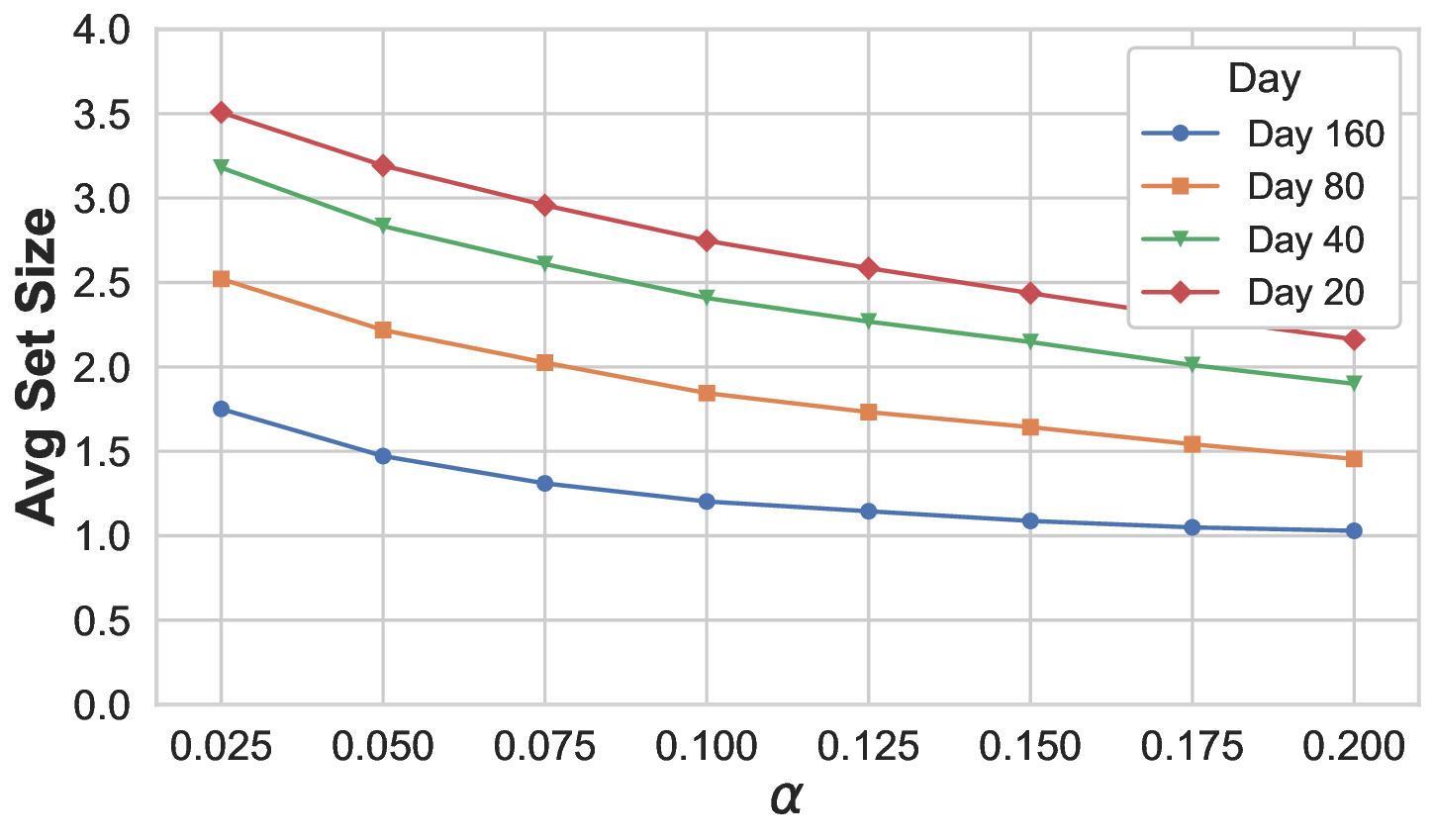}
        \\ \small (c) RF: Avg. Set Size
    \end{minipage}\hfill
    \begin{minipage}{0.48\textwidth}
        \centering
        \includegraphics[width=\linewidth]{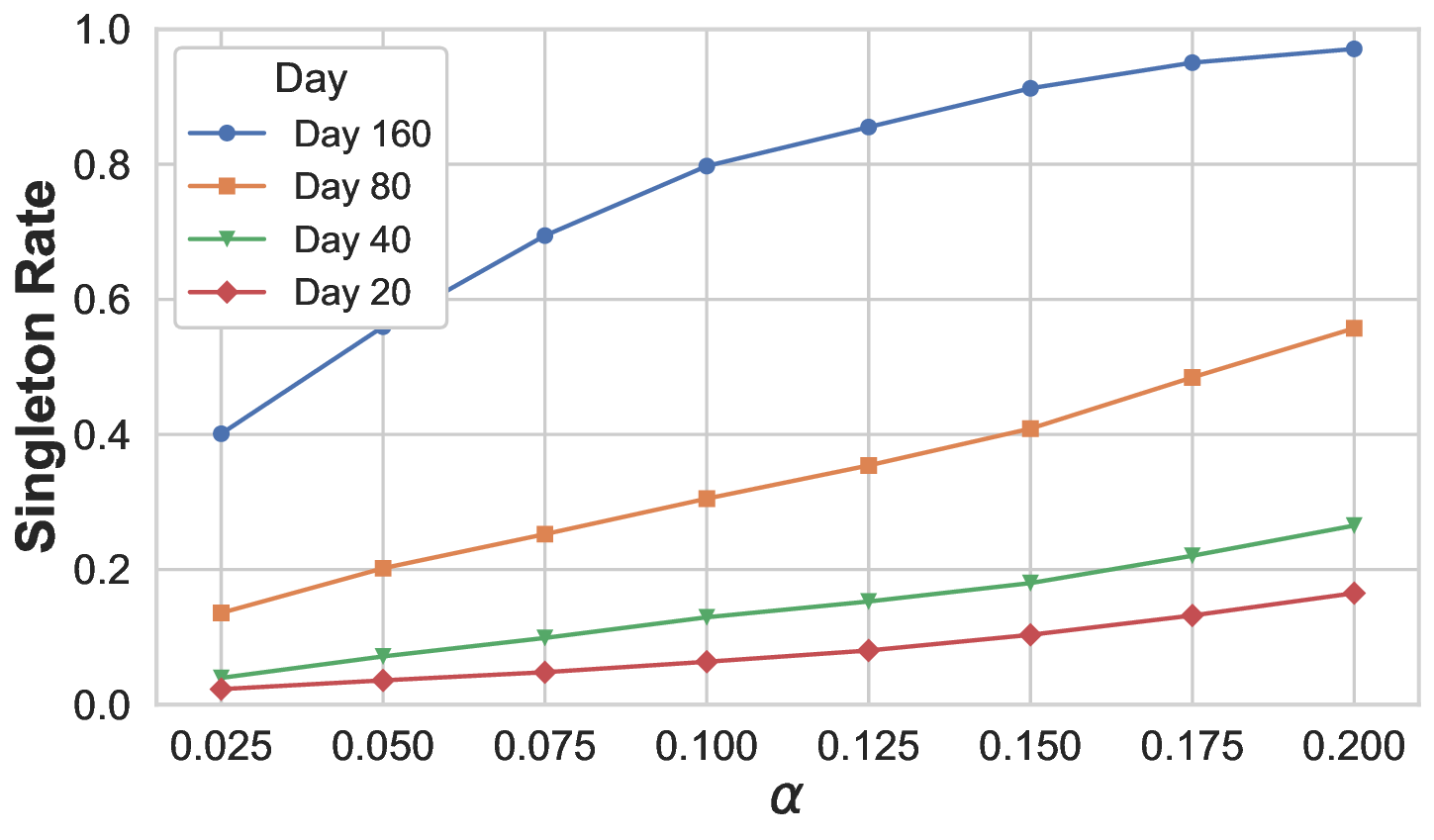}
        \\ \small (d) RF: Singleton Rate
    \end{minipage}

    \medskip

    \begin{minipage}{0.48\textwidth}
        \centering
        \includegraphics[width=\linewidth]{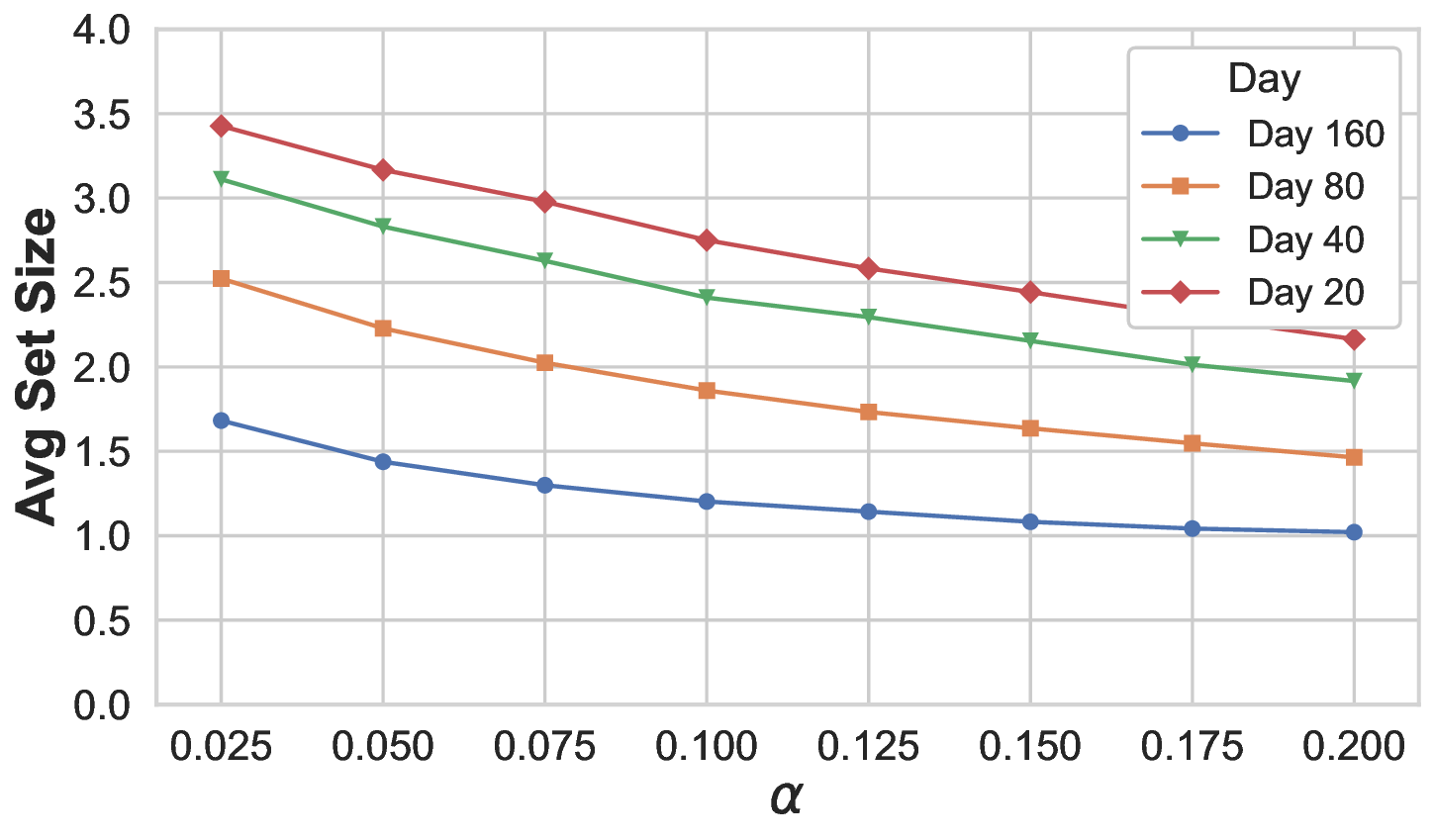}
        \\ \small (e) XGBoost: Avg. Set Size
    \end{minipage}\hfill
    \begin{minipage}{0.48\textwidth}
        \centering
        \includegraphics[width=\linewidth]{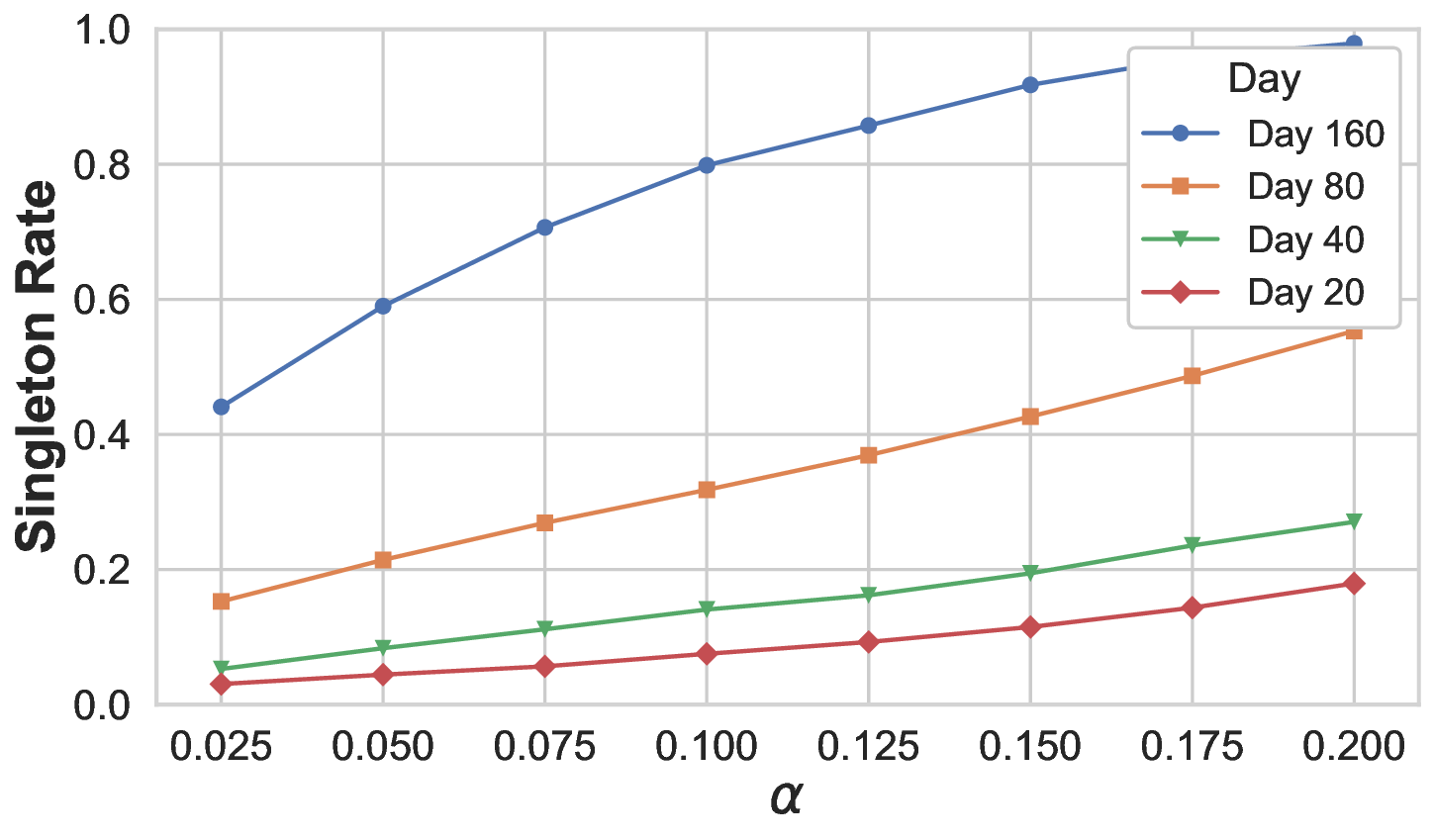}
        \\ \small (f) XGBoost: Singleton Rate
    \end{minipage}

    \caption{\centering Average prediction set size and singleton rate under class-conditional conformal prediction.}
    \label{fig:avg_and_singleton_models}
\end{figure*}

As illustrated in Figure \ref{fig:lineplots_calibration_lr_xgb}, the average set size shows limited variation across the three calibration methods, starting at 2.93 at the beginning of the semester and converging to 1.16 toward the end.
The XGB model achieves an empirical coverage between 89.1\% and 91.9\%, with singleton rates exceeding 98.7\% at later checkpoints (days 240 and 260). By day 260, the average set size for LR is 1.17, whereas XGB produces a slightly more efficient average set size of 1.01. At the initial checkpoint (day 20), both models generate larger sets, with LR averaging 2.93 compared to 2.78 for XGB.

\begin{table}[htbp]
\centering
\scriptsize  
\caption{\textbf{Average Set Size by Class vs. Significance Level ($\alpha$) for Class-Conditional CP without Post-hoc Calibration (RF and XGB)}}
\label{tab:avg_set_size_vs_alpha}
\setlength{\tabcolsep}{3pt}

\begin{tabular}{|l|*{8}{c|}}
\hline \textbf{Class} 
& \multicolumn{8}{c|}{\textbf{\boldmath $\alpha$}} \\ \cline{1-9}
\textbf{Days/Model} & 0.025 & 0.050 & 0.075 & 0.100 & 0.125 & 0.150 & 0.175 & 0.200 \\
\hline

\textbf{Inadequate} &  &  &  &  &  &  &  &  \\
20 days/XGB & 3.129 & 2.862 & 2.678 & 2.484 & 2.345 & 2.221 & 2.098 & 1.976 \\
20 days/RF & 3.221 & 2.891 & 2.646 & 2.458 & 2.312 & 2.183 & 2.053 & 1.935 \\
40 days/XGB & 2.661 & 2.381 & 2.203 & 2.033 & 1.946 & 1.838 & 1.734 & 1.661 \\
40 days/RF & 2.784 & 2.418 & 2.229 & 2.069 & 1.953 & 1.856 & 1.740 & 1.648 \\
80 days/XGB & 1.844 & 1.629 & 1.503 & 1.401 & 1.324 & 1.267 & 1.212 & 1.163 \\
80 days/RF & 1.900 & 1.677 & 1.541 & 1.422 & 1.348 & 1.285 & 1.213 & 1.151 \\
160 days/XGB & 1.269 & 1.153 & 1.084 & 1.037 & 1.017 & 1.009 & 1.005 & 1.003 \\
160 days/RF & 1.385 & 1.203 & 1.110 & 1.046 & 1.019 & 1.007 & 1.005 & 1.003 \\
\hline

\textbf{Deficient} &  &  &  &  &  &  &  &  \\
20 days/XGB & 3.482 & 3.230 & 3.050 & 2.823 & 2.646 & 2.500 & 2.350 & 2.212 \\
20 days/RF & 3.601 & 3.303 & 3.076 & 2.858 & 2.684 & 2.529 & 2.376 & 2.238 \\
40 days/XGB & 3.197 & 2.941 & 2.744 & 2.524 & 2.408 & 2.270 & 2.121 & 2.022 \\
40 days/RF & 3.302 & 2.965 & 2.746 & 2.547 & 2.408 & 2.284 & 2.144 & 2.027 \\
80 days/XGB & 2.517 & 2.247 & 2.077 & 1.932 & 1.809 & 1.715 & 1.628 & 1.549 \\
80 days/RF & 2.563 & 2.278 & 2.106 & 1.946 & 1.847 & 1.757 & 1.657 & 1.565 \\
160 days/XGB & 1.633 & 1.432 & 1.316 & 1.229 & 1.170 & 1.110 & 1.066 & 1.037 \\
160 days/RF & 1.742 & 1.492 & 1.333 & 1.229 & 1.172 & 1.116 & 1.073 & 1.047 \\
\hline

\textbf{Satisfactory} &  &  &  &  &  &  &  &  \\
20 days/XGB & 3.561 & 3.297 & 3.102 & 2.852 & 2.673 & 2.527 & 2.374 & 2.235 \\
20 days/RF & 3.642 & 3.318 & 3.066 & 2.842 & 2.669 & 2.514 & 2.369 & 2.246 \\
40 days/XGB & 3.342 & 3.054 & 2.846 & 2.597 & 2.469 & 2.310 & 2.150 & 2.036 \\
40 days/RF & 3.381 & 3.032 & 2.792 & 2.570 & 2.422 & 2.292 & 2.147 & 2.032 \\
80 days/XGB & 2.844 & 2.535 & 2.319 & 2.123 & 1.977 & 1.862 & 1.753 & 1.649 \\
80 days/RF & 2.807 & 2.505 & 2.313 & 2.105 & 1.972 & 1.872 & 1.748 & 1.644 \\
160 days/XGB & 1.932 & 1.598 & 1.437 & 1.303 & 1.221 & 1.128 & 1.069 & 1.035 \\
160 days/RF & 2.000 & 1.626 & 1.435 & 1.297 & 1.220 & 1.138 & 1.082 & 1.052 \\

\hline

\textbf{Excellent} &  &  &  &  &  &  &  &  \\
20 days/XGB & 3.478 & 3.219 & 3.024 & 2.793 & 2.626 & 2.484 & 2.333 & 2.202 \\
20 days/RF & 3.500 & 3.193 & 2.985 & 2.779 & 2.629 & 2.480 & 2.333 & 2.192 \\
40 days/XGB & 3.139 & 2.840 & 2.613 & 2.393 & 2.268 & 2.117 & 1.973 & 1.880 \\
40 days/RF & 3.153 & 2.822 & 2.573 & 2.358 & 2.205 & 2.076 & 1.934 & 1.819 \\
80 days/XGB & 2.767 & 2.378 & 2.073 & 1.865 & 1.708 & 1.594 & 1.499 & 1.405 \\
80 days/RF & 2.699 & 2.288 & 2.012 & 1.779 & 1.642 & 1.545 & 1.446 & 1.361 \\
160 days/XGB & 1.802 & 1.507 & 1.301 & 1.198 & 1.128 & 1.062 & 1.015 & 1.002 \\
160 days/RF & 1.775 & 1.501 & 1.308 & 1.198 & 1.134 & 1.065 & 1.022 & 1.004 \\

\hline

\end{tabular}

\end{table}

In our experiments, Dirichlet calibration resulted in only marginal changes relative to temperature scaling and the uncalibrated baseline ("None"). This suggests that the underlying probability estimates produced by the LR and XGB models are already reasonably well-calibrated, which may be related to the relatively balanced class distribution depicted in Figure \ref{fig:ClassDistribution}. Only negligible improvements were observed across all metrics (Figures \ref{fig:ECE} and \ref{fig:lineplots_calibration_lr_xgb}), including ECE, Brier Score, Average Set Size, Coverage, and Singleton Rate. The lowest ECE values are achieved when the uncalibrated baseline ("None") is used, indicating that the baseline models are already well-calibrated. 

These findings indicate that, for the OULA dataset, the uncertainty-aware decision framework can achieve reliable conformal prediction sets without requiring additional post-hoc probability calibration, thereby simplifying deployment while maintaining strong empirical coverage.

\subsection{Experiment 4: Variation of the significance level in CP}
\label{exp4}

In this experiment, we evaluate the impact of varying the significance level (error rate) $\alpha$ from 0.025 to 0.200, in increments of 0.025, using class-conditional Conformal Prediction (CP) without post-hoc calibration ("None"). 

The objective is to assess how the choice of $\alpha$ influences the informativeness of the resulting prediction sets, as measured by the average set size and the singleton rate shown in Figure \ref{fig:avg_and_singleton_models}. By analyzing four checkpoints throughout the semester (days 20, 40, 80, and 160), we observe that increasing $\alpha$ leads to higher singleton rates and smaller average set sizes, reflecting the fundamental trade-off between predictive decisiveness and statistical uncertainty. For example, at the 160-day checkpoint, the LR model exhibits singleton rates ranging from approximately 0.17 at $\alpha=0.025$ to 0.91 at $\alpha=0.2$, with average set sizes decreasing from 2.15 to 1.09. The RF model demonstrates a similar but more efficient trend, achieving higher singleton rates from 0.40 to 0.97 and smaller set sizes from 1.75 to 1.03. XGBoost (XGB) performs comparably to RF, with singleton rates increasing from 0.44 to 0.98 and set sizes decreasing from 1.68 to 1.02. 
Conversely, at the 20-day checkpoint, prediction sets are larger and less decisive due to limited data. At this stage, LR exhibits singleton rates ranging from 0.03 to 0.16 and average set sizes from 3.59 to 2.32 across the specified $\alpha$ values. 
RF and XGB achieve comparable performance in terms of singleton rates (0.02 to 0.16 for RF and 0.03 to 0.18 for XGB) and average set sizes (3.50 to 2.16 for RF and 3.42 to 2.16 for XGB).

Tables \ref{tab:avg_set_size_vs_alpha} and \ref{tab:singleton_rate_vs_alpha} present the class-wise average prediction set sizes and singleton rates for the top-performing XGB and RF models. These results are reported for class-conditional CP without post-hoc calibration ("None") across four checkpoints (days 20, 40, 80, and 160) and a range of significance levels $\alpha \in \{0.025, 0.050, \dots, 0.200\}$. Given that students in the Inadequate and Deficient classes are at an elevated risk of academic failure and require timely intervention, the classification of these categories is particularly challenging and central to this study.

\begin{table}[htbp]
\centering
 \scriptsize   
\caption{\textbf{Singleton Rate by Class vs. Significance Level ($\alpha$) for Class-Conditional CP without Post-hoc Calibration (RF and XGB)}}
\label{tab:singleton_rate_vs_alpha}
\setlength{\tabcolsep}{3pt}

\begin{tabular}{|l|*{8}{c|}}
\hline \textbf{Class}
& \multicolumn{8}{c|}{\textbf{\boldmath $\alpha$}} \\ \cline{1-9}
\textbf{Days/Model} & 0.025 & 0.050 & 0.075 & 0.100 & 0.125 & 0.150 & 0.175 & 0.200 \\
\hline

\textbf{Inadequate} &  &  &  &  &  &  &  &  \\
20 days/XGB & 0.117 & 0.147 & 0.165 & 0.190 & 0.210 & 0.234 & 0.260 & 0.297 \\
20 days/RF & 0.094 & 0.134 & 0.159 & 0.184 & 0.210 & 0.240 & 0.272 & 0.309 \\
40 days/XGB & 0.201 & 0.265 & 0.306 & 0.337 & 0.359 & 0.392 & 0.426 & 0.455 \\
40 days/RF & 0.150 & 0.213 & 0.256 & 0.303 & 0.330 & 0.362 & 0.404 & 0.448 \\
80 days/XGB & 0.506 & 0.589 & 0.641 & 0.679 & 0.713 & 0.749 & 0.793 & 0.839 \\
80 days/RF & 0.454 & 0.544 & 0.599 & 0.644 & 0.682 & 0.724 & 0.789 & 0.850 \\
160 days/XGB & 0.816 & 0.874 & 0.920 & 0.964 & 0.984 & 0.992 & 0.996 & 0.998 \\
160 days/RF & 0.736 & 0.832 & 0.895 & 0.955 & 0.982 & 0.994 & 0.996 & 0.998 \\
\hline

\textbf{Deficient} &  &  &  &  &  &  &  &  \\
20 days/XGB & 0.007 & 0.014 & 0.022 & 0.035 & 0.050 & 0.071 & 0.097 & 0.135 \\
20 days/RF & 0.004 & 0.009 & 0.016 & 0.027 & 0.039 & 0.056 & 0.081 & 0.110 \\
40 days/XGB & 0.009 & 0.022 & 0.038 & 0.059 & 0.076 & 0.104 & 0.145 & 0.180 \\
40 days/RF & 0.005 & 0.016 & 0.029 & 0.044 & 0.058 & 0.078 & 0.111 & 0.152 \\
80 days/XGB & 0.096 & 0.150 & 0.193 & 0.233 & 0.281 & 0.338 & 0.402 & 0.469 \\
80 days/RF & 0.043 & 0.105 & 0.152 & 0.198 & 0.237 & 0.294 & 0.371 & 0.448 \\
160 days/XGB & 0.497 & 0.595 & 0.688 & 0.772 & 0.831 & 0.891 & 0.935 & 0.964 \\
160 days/RF & 0.423 & 0.538 & 0.670 & 0.772 & 0.829 & 0.885 & 0.928 & 0.954 \\
\hline

\textbf{Satisfactory} &  &  &  &  &  &  &  &  \\
20 days/XGB & 0.005 & 0.014 & 0.024 & 0.040 & 0.053 & 0.072 & 0.100 & 0.133 \\
20 days/RF & 0.003 & 0.007 & 0.014 & 0.026 & 0.038 & 0.058 & 0.082 & 0.110 \\
40 days/XGB & 0.005 & 0.017 & 0.034 & 0.056 & 0.074 & 0.103 & 0.143 & 0.182 \\
40 days/RF & 0.004 & 0.013 & 0.030 & 0.050 & 0.067 & 0.088 & 0.124 & 0.167 \\
80 days/XGB & 0.010 & 0.033 & 0.066 & 0.113 & 0.166 & 0.230 & 0.298 & 0.377 \\
80 days/RF & 0.010 & 0.027 & 0.051 & 0.092 & 0.145 & 0.202 & 0.291 & 0.373 \\
160 days/XGB & 0.228 & 0.435 & 0.572 & 0.700 & 0.781 & 0.873 & 0.932 & 0.966 \\
160 days/RF & 0.192 & 0.413 & 0.572 & 0.704 & 0.781 & 0.863 & 0.919 & 0.949 \\
\hline

\textbf{Excellent} &  &  &  &  &  &  &  &  \\
20 days/XGB & 0.007 & 0.020 & 0.034 & 0.058 & 0.082 & 0.108 & 0.142 & 0.179 \\
20 days/RF & 0.002 & 0.010 & 0.022 & 0.039 & 0.058 & 0.086 & 0.123 & 0.164 \\
40 days/XGB & 0.022 & 0.068 & 0.113 & 0.160 & 0.192 & 0.234 & 0.284 & 0.321 \\
40 days/RF & 0.021 & 0.078 & 0.122 & 0.171 & 0.210 & 0.249 & 0.304 & 0.357 \\
80 days/XGB & 0.064 & 0.171 & 0.275 & 0.350 & 0.421 & 0.490 & 0.550 & 0.620 \\
80 days/RF & 0.101 & 0.221 & 0.311 & 0.397 & 0.463 & 0.525 & 0.592 & 0.657 \\
160 days/XGB & 0.301 & 0.521 & 0.707 & 0.805 & 0.873 & 0.939 & 0.986 & 0.999 \\
160 days/RF & 0.339 & 0.521 & 0.698 & 0.803 & 0.867 & 0.936 & 0.979 & 0.997 \\

\hline

\end{tabular}

\end{table}

At the 20-day checkpoint, the largest average set sizes are observed with the LR model, averaging 3.59 at $\alpha=0.025$, compared to 3.42 for XGB and 3.50 for RF. As $\alpha$ increases to 0.200, these set sizes decrease to 2.31 for LR and 2.16 for both XGB and RF. For a longer observation window (160 days), the prediction sets are substantially smaller. At $\alpha=0.025$, XGB achieves 1.68, RF 1.75, and LR 2.02, with all three models converging toward nearly singleton sets (between 1.02 and 1.09) at $\alpha=0.200$. Across all checkpoints, XGB and RF consistently produce smaller average set sizes than LR, indicating higher efficiency in the generated conformal sets. 
This reduction in set size as $\alpha$ increases becomes more pronounced as the semester progresses, since models benefit from cumulative information to generate more confident predictions.

The observed increase in the singleton rate and the corresponding contraction of the average set size are critical indicators of the framework's operational utility. While a singleton set indicates high predictive certainty, the presence of multi-label sets, predominant at the early 20 and 40-day checkpoints, quantifies the predictive uncertainty inherent in sparse academic data. As the semester progresses and assessment data accumulates, the model's ability to refine these sets into singletons enables a transition from a broad monitoring stance to a highly decisive intervention strategy, all while maintaining the statistical coverage guarantees established in previous experiments.

From a practical standpoint, this transition supports a tiered, human-in-the-loop instructional strategy. 
Singleton sets for the Inadequate or Deficient classes provide high-confidence evidence that may trigger predefined intervention actions, such as targeted resource suggestions or invitations to mandatory tutoring. Conversely, multi-label sets signal instances where the available data is insufficient for a deterministic conclusion. In these cases, the framework prompts a manual review by academic advisors, who can investigate qualitative factors such as a student's personal circumstances or well-being. This ensures that expert-led human resources are prioritized for the most ambiguous cases, while high-confidence cases are managed through standardized, proactive support.

\section{Conclusions}\label{sec6}

This study presents an uncertainty-aware decision framework for early academic performance prediction, moving beyond the limitations of overconfident deterministic models. 
By integrating Conformal Prediction with post-hoc probability calibration, we formulated a temporal multiclass classification system capable of distinguishing between four distinct performance levels: Inadequate, Deficient, Satisfactory, and Excellent.

Our empirical evaluation on the OULA dataset demonstrates that reliable identification of at-risk students is possible as early as 8\% into the semester. While initial point-estimates are naturally constrained by sparse early-semester data, with F1-scores for the Inadequate category starting at 0.573 and scaling to 0.91 by mid-semester, our CP framework maintains a statistically valid class-conditional coverage of at least 88\% throughout the entire timeline for $\alpha=0.1$. This ensures that even when the model cannot produce a single precise label, the true outcome remains captured within a narrowed prediction set, providing a safety net for instructional decision-making.

The transition of the model's output from broad sets to high-confidence singletons serves as a vital indicator for tiered interventions. For the most vulnerable students (Inadequate), the average prediction set size decreased from 2.4 at day 20 to a near-singleton 1.01 at day 160, with the singleton rate increasing from 19\% to 96.4\%. This progression creates a natural human-in-the-loop trigger: larger prediction sets signal the need for qualitative advisor review, while singleton sets for at-risk categories enable standardized intervention procedures.

This work implements a statistical safety net through CP. Unlike traditional machine learning models that provide a single, often overconfident point-prediction, our framework generates calibrated prediction sets. The mathematical foundation of CP ensures that, at a user-defined confidence level $1-\alpha$, the student's true final academic outcome is guaranteed, under the assumptions of Conformal Prediction, to be contained within the predicted set. This property is particularly critical during early-semester checkpoints where data is sparse and predictive uncertainty is high. By providing a set of plausible outcomes rather than a single guess, the framework remains robust under ambiguity, offering a trustworthy boundary for educational decision-making. This approach minimizes the risk of overlooking at-risk students while providing a transparent measure of model certainty that helps administrators mitigate intervention fatigue.

While Conformal Prediction provides valid finite-sample coverage guarantees, these guarantees assume that calibration and test data are exchangeable. In practice, distribution shifts across different semesters, academic departments, or educational institutions may violate this assumption. Evaluating adaptive conformal prediction frameworks designed for non-stationary or shifted environments remains a promising direction for future work.

This work highlights that Conformal Prediction is not merely an additional metric, but a necessary mechanism for enabling confidence-aware decision making in educational AI systems. Rather than replacing academic advisors, the proposed framework supports confidence-aware decision making by distinguishing between high-confidence predictions suitable for standardized intervention workflows and ambiguous cases that benefit from human review.
By quantifying predictive uncertainty and providing statistical coverage guarantees, this framework transforms predictive modeling from a black-box prediction into a confidence-aware decision-support system for proactive student support.

\bibliographystyle{cas-model2-names}

\bibliography{cas-refs}

\end{document}